\documentclass[10pt,twocolumn,letterpaper]{article}
\usepackage[T1,OT1]{fontenc}
\PassOptionsToPackage{table}{xcolor}
\usepackage[pagenumbers]{cvpr}
\usepackage{amssymb,array,tabularx,multirow,microtype,float,placeins,stfloats,flushend}
\DeclareCaptionJustification{balanced}{%
  \parfillskip=0pt plus 0.33\linewidth\tolerance=1500\emergencystretch=1.5em}

\newcommand{\softplus}{\operatorname{softplus}}
\newcommand{\model}{M2GTE}

\definecolor{cvprblue}{rgb}{0.21,0.49,0.74}
\usepackage[breaklinks,colorlinks,allcolors=cvprblue]{hyperref}
\input{glyphtounicode}
\hypersetup{
  pdftitle={M2Gaze: Multi-Occupant 3D Gaze Target Estimation Across Cabin and Road Views},
  pdfauthor={Zixin Ma, Chengqing Bu, Mengxue Qu, Yan Fang, Yuyao Huang, Shijun Li, Yixin Yang, Yao Zhao, Yunchao Wei},
  pdfdisplaydoctitle=true
}

\makeatletter
\patchcmd{\@maketitle}{\vspace*{24pt}}{\vspace*{17pt}}{}{}
\patchcmd{\@maketitle}{\vspace*{12pt}}{\vspace*{2pt}}{}{}
\makeatother

\title{M2Gaze: Multi-Occupant 3D Gaze Target Estimation\\Across Cabin and Road Views}
\author{%
  Zixin Ma\quad Chengqing Bu\quad Mengxue Qu\quad Yan Fang\quad Yuyao Huang\\[2pt]
  Shijun Li\quad Yixin Yang\quad
  Yao Zhao\textsuperscript{*}\quad Yunchao Wei\textsuperscript{*}\\[4pt]
  Beijing Jiaotong University, Beijing, China\\[2pt]
  {\normalsize\hypersetup{urlcolor=black}\texttt{%
    \{\href{mailto:zixin.ma@bjtu.edu.cn}{zixin.ma},
    \href{mailto:yunchao.wei@bjtu.edu.cn}{yunchao.wei}\}@bjtu.edu.cn}}\\\noalign{\vskip 3pt}
  {\normalsize\url{https://zixin-ma.github.io/M2Gaze/}}%
}

\begin{document}
\maketitle
\pdfbookmark[0]{Main Paper}{main-paper}
\begin{abstract}
Cross-view gaze target estimation requires linking occupants to nearby cabin objects and distant road targets in a shared 3D space. However, existing driving datasets focus mainly on drivers and offer limited synchronized cabin--road observations paired with direct 3D gaze target annotations for multiple occupants. We therefore introduce M2Gaze, a synthetic dataset providing ten synchronized views, directly recorded gaze and 3D target positions for each occupant, and corresponding 2D projections. These paired annotations support an identity-disjoint benchmark that jointly evaluates 2D projection and 3D localization, revealing differences in spatial accuracy that similar projection errors can conceal. To assess the value of 3D annotations for cross-view localization, we introduce a reference baseline. It uses estimated gaze to generate scene-surface candidates and learns to select 3D targets using geometry and appearance. Controlled experiments on M2Gaze show that direct 3D supervision improves spatial localization over multi-view 2D supervision. On the real-scene Multi-View Gaze Target (MVGT) dataset, the baseline achieves a mean normalized 2D localization error of 0.162, compared with 0.180 for the Crossview-fine-tuned MVGT model. Experiments on Look Both Ways (LBW) further demonstrate M2Gaze's value as additional training data for adapting gaze target estimation to real driving.
\end{abstract}

\section{Introduction}
Estimating the 3D gaze targets of drivers and passengers supports driving assistance and cabin interaction~\cite{Cheng2024,Kasahara2022}. For example, a driver's gaze can indicate attention to pedestrians~\cite{Govil2026DriverGaze360}, while a passenger's gaze can help identify a referenced cabin component or exterior object~\cite{Qu2026CabinSI,Schramm2025AugmentedJourneys}. Since occupants and targets may appear in different views, both applications require their association in a common 3D frame.

\begin{figure}[t]
\centering
\captionsetup{justification=centering}
\includegraphics[width=\linewidth]{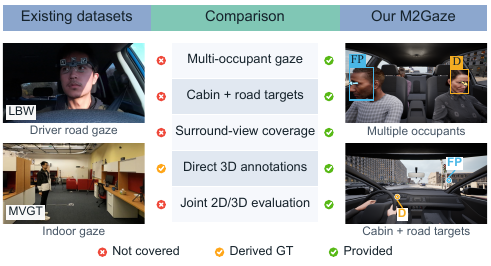}
\caption{Direct multi-occupant 3D gaze annotations across cabin and road views. D: driver, FP: front passenger.}
\label{fig:teaser}
\end{figure}

However, conventional gaze-following datasets mainly provide 2D target annotations~\cite{Recasens2015}, while available 3D datasets focus on indoor scenes~\cite{Hu2023GFIE,Miao2025} or driver-centered settings~\cite{Cheng2024,Kasahara2022}. Cross-view 3D annotations linking occupants to cabin and road targets in a common frame remain limited. Targets range from nearby cabin components to distant road objects, where similar 2D projection errors can conceal substantially different 3D localization errors. Direct spatial supervision and evaluation therefore require consistent 3D references across views.

\begingroup
\clubpenalty=10000
Filling this gap requires reliable, synchronized 3D gaze annotations during real driving. Multi-View Gaze Target (MVGT) participants indicate a target and maintain their gaze between paired laser-on/off captures~\cite{Miao2025}. This controlled protocol is difficult to apply to natural driving with moving vehicles and road targets. Look Both Ways (LBW) obtains real-driving 3D targets through eye tracking, cross-camera registration, and depth measurements~\cite{Kasahara2022}. However, extending this to multiple occupants requires simultaneous gaze measurements and cross-view target associations.
\par\endgroup

Virtual driving environments address this challenge through direct access to occupant and target positions. We therefore introduce M2Gaze (\cref{fig:teaser}), a synthetic dataset providing these cross-view 3D annotations. It records synchronized images, binocular gaze origins, gaze directions, and 3D target positions in a common frame from the same simulation state, with each 3D target defining its 2D projections across views. The dataset contains 19,800 gaze events across 24 virtual identities, covering drivers and front- and rear-seat passengers. Four cabin and six exterior cameras cover 11 categories at eye-to-target distances of 0.53--85.02\,m.

Using these paired annotations, we benchmark 3D gaze target estimation for each occupant, with synchronized RGB views and camera calibration as inputs. \mbox{With identity-disjoint splits,} the benchmark jointly evaluates 2D projection, 3D localization, and output availability on the same events. It also provides a common evaluation setting for comparing 2D and 3D position supervision.

We introduce Multi-view Multi-Occupant Gaze Target Estimation (\model{}) as a reference baseline for this benchmark. \model{} selects 3D targets from scene-surface candidates using estimated gaze, geometry, and appearance. Joint evaluation on M2Gaze reveals differences in 3D localization among methods with similar 2D projection errors. Controlled experiments with \model{} further show that direct 3D position supervision improves spatial accuracy over multi-view 2D supervision. In real driving, additional training on M2Gaze driver data improves LBW 2D projection and angular accuracy over continued LBW training under matched budgets, with comparable relative 3D error.

In summary, our main contributions are as follows:
\begin{itemize}[label=\textbullet,leftmargin=2em,labelsep=.5em,itemsep=2pt,topsep=3pt,parsep=0pt]
\item We introduce M2Gaze, a synthetic dataset for multi-occupant cross-view 3D gaze target estimation covering cabin and road targets. It links synchronized views to directly recorded 3D targets in a common frame for spatial supervision and evaluation.
\item We establish a joint 2D/3D benchmark with identity-disjoint splits to evaluate 2D projection accuracy, 3D localization accuracy, and output availability. It reveals differences in 3D localization accuracy that comparable 2D projection errors can conceal.
\item We introduce \model{}, a reference pipeline for multi-occupant 3D gaze target estimation, and use it in controlled studies of position supervision. It learns to select targets from scene surfaces under gaze constraints using geometric and visual information.
\end{itemize}

\section{Related work}
\noindent\textbf{Appearance-based gaze estimation.}
Appearance-based methods predict gaze from eye or face images. MPIIGaze and GazeCapture advanced learning under natural usage conditions~\cite{Zhang2015MPII,Krafka2016}. Gaze360 and ETH-XGaze broadened the range of observation distances, head poses, and gaze angles~\cite{Kellnhofer2019,Zhang2020XGaze}. GazeOnce unifies detection and direction estimation in a single-stage framework, while GazeOnce360 fuses global and local features for omnidirectional fisheye images, extending gaze estimation to multiple people~\cite{Zhang2022Once,Cai2026}.

Synthetic data complement these efforts by reducing the need for real gaze annotations. SynthesEyes and UnityEyes use controllable eye rendering to extend appearance and pose variation~\cite{Wood2015,Wood2016}. GazeGene provides large-scale synthetic images and detailed 3D eyeball annotations~\cite{Bao2025}. These datasets primarily support learning eye geometry and gaze direction. Localizing specific targets further requires associating gaze with scene structure and target positions.

\noindent\textbf{Gaze target estimation.}
Gaze target estimation combines person and scene information to locate attended positions. GazeFollow established head-conditioned localization, Lian et al. constrained target search with direction fields, and Gaze-LLE uses large pretrained representations~\cite{Recasens2015,Lian2018,Ryan2025}. ESCNet models visible surfaces along gaze, GFIE estimates 3D targets from RGB-D observations, and GaTector and semantic gaze detection extend predictions to objects and categories~\cite{Bao2022ESCNet,Hu2023GFIE,Wang2022GaTector,Tafasca2024Semantic}. Despite these spatial and semantic advances, a single view provides limited evidence for occluded or out-of-frame targets, especially when people and targets appear in different views.

Multi-view methods address this limitation through complementary observations of faces and targets. MVGT combines cross-view head information and epipolar constraints to predict 2D target positions, even when the person is absent from the target view~\cite{Miao2025}. Self-MVGTE extends localization to 3D by sampling query points along rays within a gaze cone. It combines depth and cross-view visual features to predict a spatial target distribution whose expectation gives the 3D target. Its supervision distribution combines depth and 2D pseudo-labels while accounting for their uncertainty~\cite{Chen2026SelfMVGTE}.

\noindent\textbf{Driving and in-cabin attention.}
Driving-attention models infer attention from road scenes. DR(eye)VE, BDD-A, and DADA-2000 cover natural driving, critical situations, and accidents~\cite{Palazzi2019,Xia2018,Fang2019}. However, road saliency does not directly describe each occupant's gaze. LBW uses geometric consistency between driver gaze and road saliency for self-supervised learning~\cite{Kasahara2022}. GazeDPTR combines normalized and original face images for gaze estimation and uses gaze projections onto three planes for gaze zone classification~\cite{Cheng2024}. DriverGaze360 adds panoramic road views and object-level semantics, while TransGaze-Object predicts gaze objects from driver appearance and traffic scenes~\cite{Govil2026DriverGaze360,Sharma2026TransGaze}.

These studies extend direction and region prediction to panoramic or object-level association, but focus primarily on a single driver. Extending 3D gaze target estimation to multiple occupants further requires identity association, near--far target coverage, and cross-view correspondence linking people to cabin objects, occupants, and road targets.

\section{M2Gaze}\label{sec:main-dataset}
\begin{figure*}[t]
\centering
\includegraphics[width=0.93\textwidth]{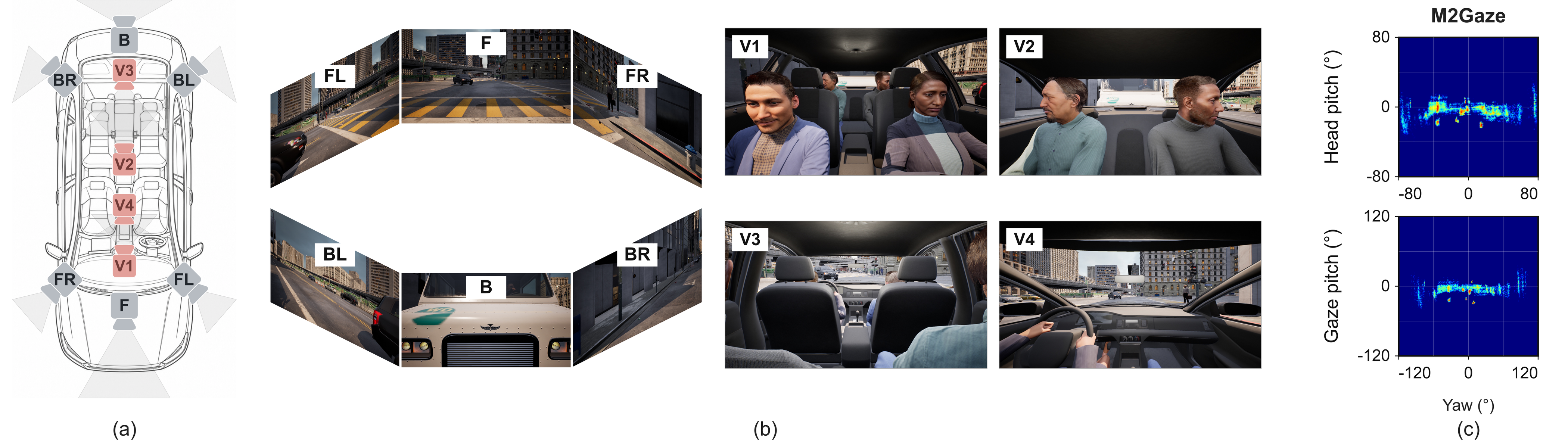}
\caption{M2Gaze overview. (a) Camera placements and fields of view. (b) Ten synchronized images. (c) Head pose (top) and gaze direction (bottom) of normalized face samples within the shown ranges. Warmer colors indicate higher sample density (log scale).}
\label{fig:dataset}
\end{figure*}

M2Gaze records synchronized images, eye geometry, and a 3D target reference point from the same simulation state. This point links each occupant to their target across views for joint 2D/3D supervision and evaluation.

\noindent\textbf{Scene setup and collection.}
We simulate urban driving with Unreal Engine 5.8, City Sample, and MetaHuman characters. Direct access to scene, eye, and target geometry provides 3D annotations consistent with the captured views. Sequences share the city map, cabin, and cameras, but vary in vehicle starting positions, occupants, lighting, and weather. Settings remain fixed per sequence. Lighting spans early morning to dusk under clear, overcast, hazy, or lightly foggy conditions.

The dataset covers 24 identities across 60 sequences of 100 synchronized time steps, yielding 60,000 RGB images at $1920\times1080$ resolution. One occupant at one time step defines a gaze event, giving 19,800 events. The driver is always present, with four, three, and two occupants in 30, 18, and 12 sequences, respectively. The four cabin and six exterior cameras in \cref{fig:dataset} have calibrated intrinsics and extrinsics. V1/V2 capture front/rear faces, V3/V4 the cabin and forward scene, and exterior cameras the surroundings.

\noindent\textbf{Target references and gaze generation.}
For consistent 2D/3D supervision and evaluation, the same 3D reference point generates gaze, defines 2D projections, and serves as the 3D localization reference. These references include both surface points and designated spatial locations, with moving-target references following their targets. Pedestrian, traffic-light, and occupant-face references lie at the chest, signal head, and nose, respectively. Mirror targets refer to physical mirrors. For landscapes, we take the first exterior hit along a predefined ray or the ray's distant endpoint if it misses. See Supplementary Sec.~\ref{sec:target_references} for details.

We sample targets according to occupant role, driving context, visibility, and pose feasibility, prioritizing eligible categories below their prescribed proportions. Head, eye, and limited torso rotations then orient each occupant toward the selected target. Once poses settle and both optical axes align within $1.5^\circ$ of the target direction, we freeze the simulation to capture all views and annotations without motion disrupting cross-view correspondences.

\noindent\textbf{Annotations and quality control.}
Each event records identity, seat, head pose, binocular eye origins and gaze directions, target category, and 3D target position. Each view also includes face boxes, landmarks, target projections, and validity flags. Positions use meters in a vehicle frame with $+X$ forward, $+Y$ left, and $+Z$ up. Event-level gaze points from the binocular midpoint to the target. For 2D supervision, an in-frame target has positive camera depth and projects inside the image. Visibility further requires that the target be unoccluded and not hidden in the scene. Its projection then provides pixel-level supervision. Finally, we check identity, geometry, and image completeness through target and landmark reprojection, full image decoding, and visual inspection across identity groups.

\begin{figure}[t]
\centering
\includegraphics[width=0.94\columnwidth]{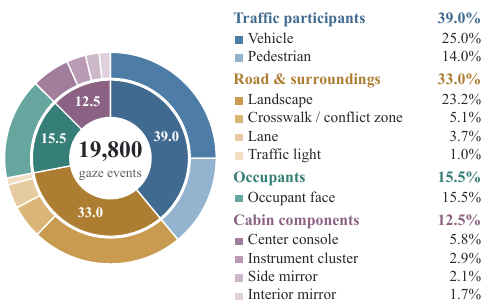}
\caption{Gaze target distribution in M2Gaze across four semantic groups (inner ring) and 11 target categories (outer ring). Percentages refer to all 19,800 gaze events.}
\label{fig:categories}
\end{figure}
\begin{figure}[!b]

\centering
\includegraphics[width=\columnwidth]{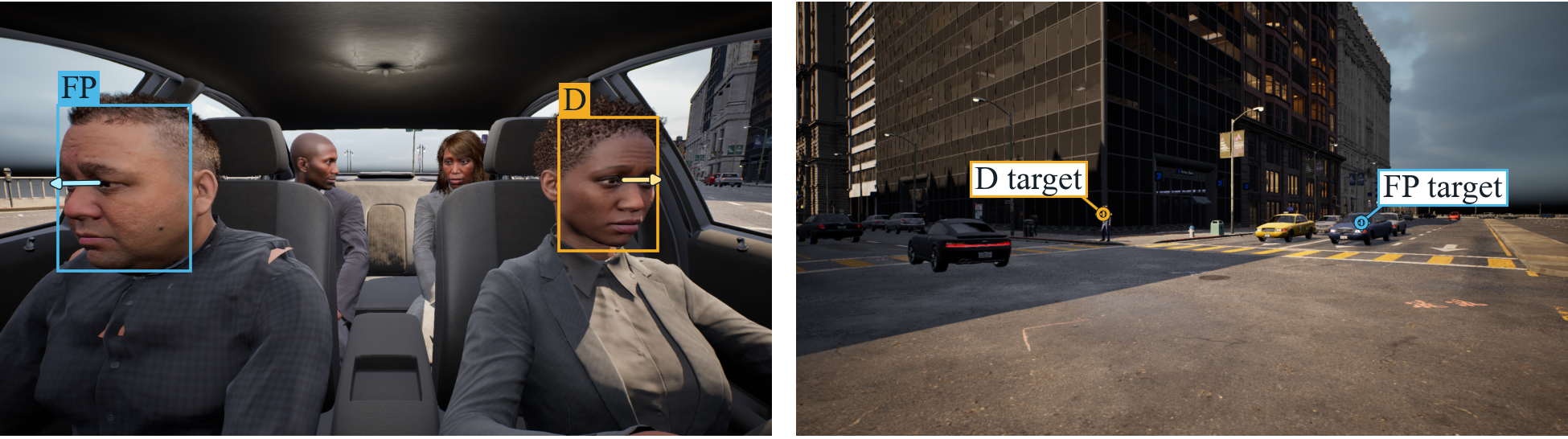}
\caption{Cross-view annotations for the front passenger (blue) and driver (orange). Left: face boxes and projected binocular gaze directions. Right: projected 3D targets.}
\label{fig:crossview}
\end{figure}

\begin{figure*}[!t]
\centering
\includegraphics[width=\textwidth,trim=0 8 0 11,clip]{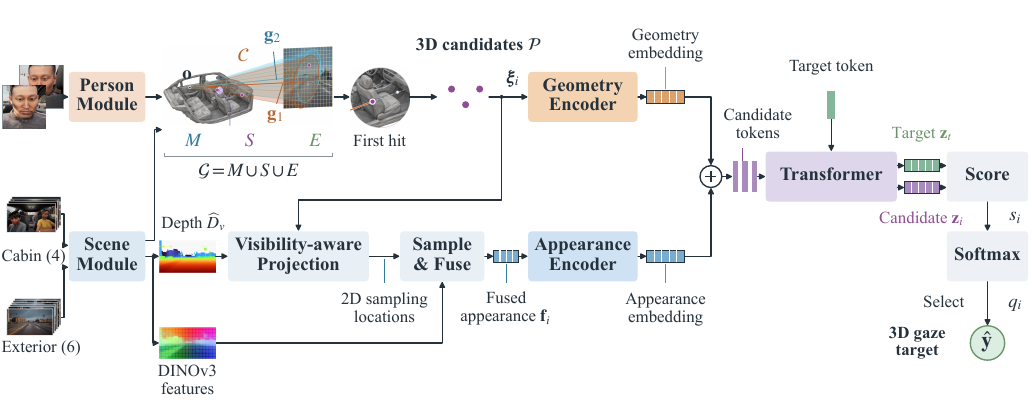}
\caption{M2GTE overview. Person estimates constrain surface candidate search. The selector combines candidate geometry and visible-view features to produce a 3D target and its cross-view projections.}
\label{fig:framework}
\end{figure*}

\noindent\textbf{Coverage and evaluation splits.}
\Cref{fig:categories} groups the 11 target categories into traffic participants, road and surroundings, occupants, and cabin components. Eye-to-target distances span 0.53--85.02\,m, with a median of 23.82\,m. The driver contributes 6,000 events and each passenger seat 4,600. Every seat includes near ($<5$\,m) and distant ($\geq40$\,m) targets, but categories vary by role. For example, lane, instrument-cluster, and mirror targets are sampled for the driver.

In 16,731 events (84.50\%), the target is outside both primary face views V1/V2 and not an \emph{Occupant Face}. Cross-view association is therefore central to M2Gaze (\cref{fig:crossview}).

We form three identity-disjoint groups of eight identities and 20 sequences, training on two and testing on the third. All time steps, views, and derived samples from each sequence remain in the same partition. On held-out identities, we jointly assess 3D localization, 2D projection, and output availability given RGB images and calibration.

\section{M2GTE baseline}\label{sec:main-method}
\subsection{Overview}
Given synchronized RGB views and calibration, M2GTE estimates each occupant's 3D gaze target. To distinguish targets at different depths along similar gaze directions, we select among scene-surface candidates under 3D supervision. The person module estimates eye origins and gaze, while the scene module constructs shared surfaces (\cref{fig:framework}). Together, they constrain each occupant's candidate space. The selection module then combines relative candidate geometry and multi-view appearance under position and angular supervision. Occupants share scene geometry and image features in a common 3D coordinate frame.

\subsection{Person module}
\begin{figure}[!ht]
\centering
\includegraphics[width=\linewidth,trim=0 30 0 5,clip]{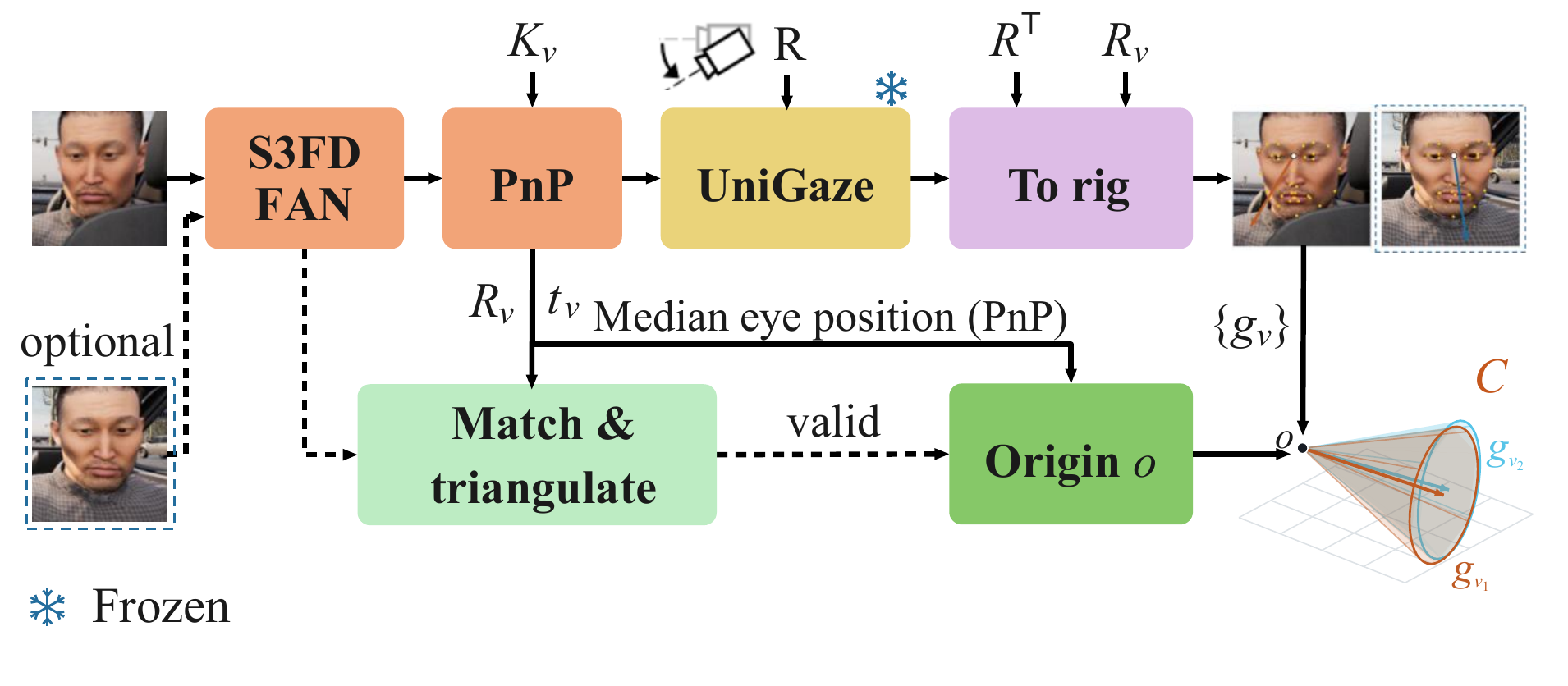}
\caption{Person module. Normalized faces provide gaze directions, while PnP and cross-view triangulation recover a shared eye origin.}
\label{fig:person}
\end{figure}

As shown in \cref{fig:person}, the Single Shot Scale-invariant Face Detector (S3FD)~\cite{Zhang2017SFD} and Face Alignment Network (FAN)~\cite{Bulat2017FAN} detect faces and landmarks. PnP~\cite{Hartley2004} fits a generic 3D face template to the landmarks, estimating head pose for face normalization~\cite{Zhang2018Norm}. Pretrained UniGaze~\cite{Qin2026UniGaze} predicts gaze from the normalized face. Inverse normalization and camera extrinsics then yield the common-frame unit direction $\mathbf g_v$.

To combine these gaze constraints, we associate occupants across views using eye reprojection and 3D position consistency. We then triangulate a shared eye origin $\mathbf o$ or use the associated PnP estimates if triangulation fails. Each valid gaze direction defines a cone with apex $\mathbf o$ and half angle $20^\circ$. Their union $\mathcal C$ retains directions supported by any valid view, allowing for per-view estimation errors.

\subsection{Scene module}
\begin{figure}[!ht]
\centering
\includegraphics[width=\linewidth,trim=0 0 0 20,clip]{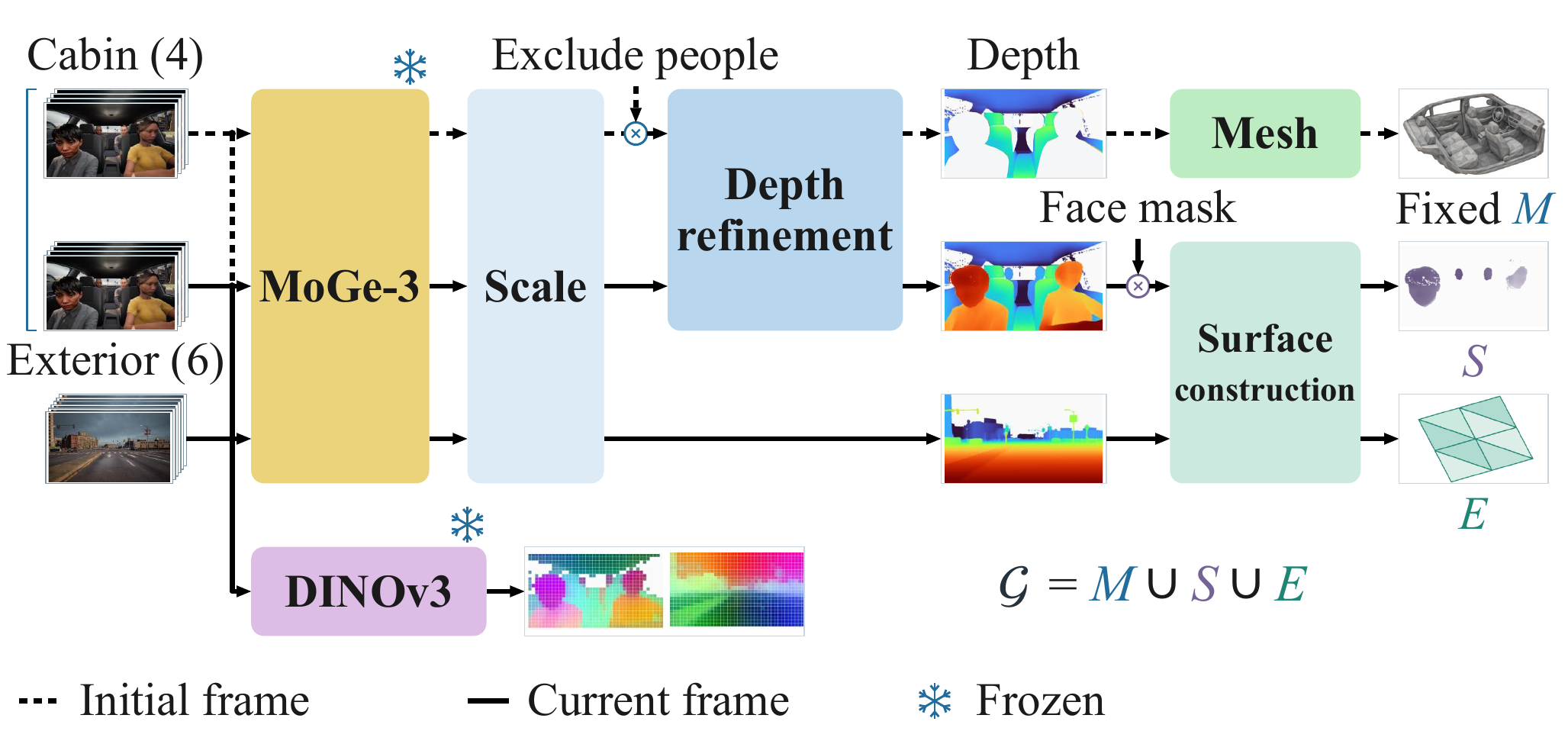}
\caption{Scene module. Fixed cabin geometry and current face/exterior surfaces support intersections and visibility checks.}
\label{fig:scene}
\end{figure}

The scene module reconstructs fixed cabin geometry from each sequence's initial synchronized images and updates face/exterior surfaces from current images (\cref{fig:scene}). To align surfaces and eye positions in metric space, we calibrate MoGe-3~\cite{Kong2026MoGe3} depth predictions $D_v$ using triangulated SIFT~\cite{Lowe2004} correspondences across calibrated views. Ratios between triangulated and predicted depths determine scale $s_v$ to reduce global bias, giving
\begin{equation}
\widehat D_v(\mathbf x)=s_vD_v(\mathbf x)\exp\!\bigl(\delta_v(\mathbf x)\bigr),
\label{eq:depth_correction}
\end{equation}
where $D_v(\mathbf x)$ is pixel depth and $\delta_v$ corrects residual cross-view cabin misalignment through coarse-grid log-depth adjustments. Triangulated depths and a depth prior constrain surfaces, with smoothness weakened across color and depth boundaries. Plane sweeping and the Local Feature Transformer (LoFTR)~\cite{Sun2021LoFTR} match initial images, with separate current-image cabin constraints. Extrinsics remain fixed, and exterior depth uses scale correction alone ($\delta_v=0$).

\begingroup
\clubpenalty=10000
We then use SAM2 region masks~\cite{Ravi2024SAM2} to separate cabin, faces, and exterior, excluding windows and people from initial cabin reconstruction. Triangular elements connect adjacent pixels' 3D points, excluding invalid depths and depth discontinuities. Cabin elements form a fixed mesh $M$, while current face/exterior surfaces $S$/$E$ use hierarchical query indices. Search and visibility queries share $\mathcal G=M\cup S\cup E$ for consistent occlusion.
\par\endgroup

\subsection{Selection module}
\noindent\textbf{Candidate construction.}
Angular sampling concentrates rays around gaze axes while covering cone boundaries. Surface guidance additionally covers valid face and exterior triangle centers within the cones, using finer angular bins for faces. Both strategies share a ray budget, weight valid person views equally, and query first intersections from $\mathbf o$ with $\mathcal G$ under consistent occlusion.

We then retain intersections inside $\mathcal C$ and the forward half-space of mean gaze. Exterior points require depth support from at least one view. Other views reject points only if they lie in front of the observed surface beyond a depth tolerance, allowing occlusion. Finally, distance filtering, spatial deduplication, and retention by surface type and angle yield $\mathcal P=\{\mathbf p_i\}_{i=1}^{N}$, with $N\leq2{,}048$. We obtain near and far target depths from reconstructed cabin/exterior surfaces, whereas Self-MVGTE samples along rays~\cite{Chen2026SelfMVGTE}.

\noindent\textbf{Representation and selection.}
For consistent geometry across occupants, $\mathbf Q$ rotates the common frame into an eye-centered frame with normalized mean gaze as its forward axis. With $r_i=\|\mathbf p_i-\mathbf o\|_2$, candidate geometry encodes direction and log distance as
\begin{equation}
\boldsymbol{\xi}_i=
\begin{bmatrix}
\mathbf Q(\mathbf p_i-\mathbf o)/r_i\\
\log(1+r_i/r_0)
\end{bmatrix},
\qquad r_0=1\,\mathrm m.
\label{eq:candidate_geometry}
\end{equation}
Log distance compresses the range while distinguishing near and far candidates with similar directions.

To complement geometry, frozen DINOv3~\cite{Simeoni2025DINOv3} ViT-S/16 extracts cabin features from initial images and face/exterior features from current images. To avoid sampling occluders, we use features from a view only if the candidate has positive depth, projects inside the image, and agrees with observed depth. Interpolated features are $L_2$-normalized, summed across valid views, and normalized to obtain $\mathbf f_i$. We set $\mathbf f_i=\mathbf 0$ when no valid features are available.

A linear projection encodes appearance, and an MLP with GELU~\cite{Hendrycks2016GELU} encodes geometry. LayerNorm~\cite{Ba2016LN} and addition form candidate tokens, which join a learnable target token in a pre-layer-normalization (Pre-LN) Transformer~\cite{Vaswani2017,Xiong2020} to model candidate relationships. The resulting target and candidate vectors, \mbox{$\mathbf z_t,\mathbf z_i\in\mathbb R^d$}, give scores and probabilities
\begin{equation}
s_i=\frac{(\mathbf W_q\mathbf z_t)^\top(\mathbf W_k\mathbf z_i)}{\sqrt d},
\qquad q_i=\frac{\exp(s_i)}{\sum_{j=1}^{N}\exp(s_j)},
\label{eq:candidate_score}
\end{equation}
with learnable $\mathbf W_q,\mathbf W_k\in\mathbb R^{d\times d}$. Given valid person estimates and candidates, inference returns $\hat{\mathbf y}=\mathbf p_{\arg\max_i q_i}$ and projects it into each calibrated view where defined.

\begin{table*}[!t]
\centering
\caption{Joint 2D and 3D evaluation on M2Gaze. MVGT and M2GTE have similar relative 2D errors, while M2GTE gives lower mean and median relative 3D errors. Best and second-best results are shown in bold and underlined, respectively. Oracle is excluded from ranking.}
\label{tab:main}
{\small\setlength{\tabcolsep}{3pt}\renewcommand{\arraystretch}{1.03}\begin{tabular*}{\linewidth}{@{\extracolsep{\fill}}lrrcrrcrr@{}}
\toprule
\multirow{2}{*}{Method} & \multicolumn{2}{c}{Rel. 2D $\downarrow$} & \multirow{2}{*}{IFR (\%) $\uparrow$} & \multicolumn{2}{c}{Rel. 3D $\downarrow$} & \multirow{2}{*}{OR (\%) $\uparrow$} & \multicolumn{2}{c}{Ang. ($^\circ$) $\downarrow$} \\
\cmidrule(lr){2-3}\cmidrule(lr){5-6}\cmidrule(lr){8-9}
 & Mean & Med. & & Mean & Med. & & Mean & Med. \\
\midrule
        GazeTR~\cite{Cheng2022GazeTR} & 0.252 & 0.257 & 25.8 & 1.038 & 0.961 & 68.9 & 24.003 & 21.054 \\
        GaT~\cite{Vuillecard2025} & 0.184 & 0.155 & 51.4 & 2.133 & 0.805 & 67.9 & 14.915 & 12.798 \\
        3DGazeNet~\cite{Ververas2024} & 0.206 & 0.182 & 53.1 & 1.205 & 0.863 & 79.4 & 14.803 & 12.807 \\
        UG-X~\cite{Qin2026UniGaze} & 0.264 & 0.257 & 43.4 & \underline{0.982} & 0.921 & 81.8 & 17.403 & 15.973 \\
        UG-J~\cite{Qin2026UniGaze} & 0.186 & 0.164 & 64.4 & 1.182 & 0.787 & \underline{82.9} & 11.613 & 9.901 \\
        UG-J + MinAng & 0.191 & 0.164 & \underline{77.9} & 1.590 & 0.795 & \textbf{99.9} & 12.049 & 10.007 \\
        MVGT~\cite{Miao2025} & \underline{0.064} & \textbf{0.037} & --- & 1.116 & \underline{0.435} & --- & \underline{7.632} & \underline{3.749} \\
        Ours & \textbf{0.061} & \underline{0.040} & \textbf{95.1} & \textbf{0.837} & \textbf{0.197} & \textbf{99.9} & \textbf{6.148} & \textbf{3.654} \\
        \midrule
        \textit{Oracle} & 0.046 & 0.026 & 97.2 & 0.120 & 0.064 & 99.9 & 4.729 & 2.347 \\
        \bottomrule
    \end{tabular*}
}
\end{table*}

\begin{table}[!b]
\centering
\caption{M2GTE localization by seat on M2Gaze. Mean/median errors are reported for the driver (D), front passenger (FP), and rear left/right (RL/RR) seats.}
\label{tab:seat}
{\small\setlength{\tabcolsep}{2pt}\renewcommand{\arraystretch}{1.10}\begin{tabular*}{\linewidth}{@{\extracolsep{\fill}}lccc@{}}
        \toprule
        Seat
        & Rel. 2D $\downarrow$
        & Rel. 3D $\downarrow$
        & Ang. ($^\circ$) $\downarrow$ \\
        \midrule
        D          & 0.062 / 0.037 & 0.943 / 0.265 & 5.801 / 3.567 \\
        FP & 0.053 / 0.045 & 0.802 / 0.219 & 6.182 / 3.745 \\
        RL       & 0.070 / 0.045 & 0.875 / 0.155 & 7.008 / 4.091 \\
        RR      & 0.058 / 0.036 & 0.694 / 0.144 & 5.707 / 3.285 \\
        \bottomrule
    \end{tabular*}
}
\end{table}

\begin{table*}[!tb]
\centering
\caption{Ablations on M2Gaze: DINOv3 features, self-attention (Attn.), geometric processing (G), and surface-guided sampling (S).}
\label{tab:ablation}
{\small\setlength{\tabcolsep}{3pt}\renewcommand{\arraystretch}{1.03}\begin{tabular*}{\linewidth}{@{\extracolsep{\fill}}cccc rrrrrrc@{}}
\toprule
\multirow{2}{*}{DINOv3} & \multirow{2}{*}{Attn.} & \multirow{2}{*}{G} & \multirow{2}{*}{S} & \multicolumn{2}{c}{Rel. 2D $\downarrow$} & \multicolumn{2}{c}{Rel. 3D $\downarrow$} & \multicolumn{2}{c}{Ang. ($^\circ$) $\downarrow$} & \multirow{2}{*}{IFR (\%) $\uparrow$} \\
\cmidrule(lr){5-6}\cmidrule(lr){7-8}\cmidrule(lr){9-10}
 & & & & Mean & Med. & Mean & Med. & Mean & Med. & \\
\midrule
 &  & $\checkmark$ & $\checkmark$ & 0.110 & 0.083 & 0.979 & 0.562 & 9.598 & 7.355 & 82.7 \\
$\checkmark$ &  & $\checkmark$ & $\checkmark$ & 0.069 & 0.047 & 1.027 & 0.248 & 7.277 & 4.490 & 92.1 \\
 & $\checkmark$ & $\checkmark$ & $\checkmark$ & 0.068 & 0.049 & \underline{0.848} & 0.261 & 6.696 & 4.218 & 92.4 \\
$\checkmark$ & $\checkmark$ &  &  & 0.067 & 0.048 & \textbf{0.838} & 0.259 & 6.816 & 4.125 & \textbf{95.1} \\
$\checkmark$ & $\checkmark$ & $\checkmark$ &  & \underline{0.063} & \underline{0.041} & 0.904 & \underline{0.205} & \underline{6.292} & \underline{3.806} & \underline{94.9} \\
$\checkmark$ & $\checkmark$ & $\checkmark$ & $\checkmark$ & \textbf{0.062} & \textbf{0.040} & 0.957 & \textbf{0.203} & \textbf{6.198} & \textbf{3.696} & \textbf{95.1} \\
\bottomrule
\end{tabular*}
}
\end{table*}

\subsection{Training and losses}
Training updates candidate encoders and the scoring network while keeping pretrained perception frozen. Training requires an annotated occupant association, nonempty candidates, and valid inputs and supervision. We construct candidates before attaching labels, reserving eye and target annotations for supervision and evaluation. We assess candidate quality directly using 3D annotations, whereas Self-MVGTE~\cite{Chen2026SelfMVGTE} constructs a supervision distribution from 2D pseudo-labels and depth. Since candidates need not coincide with the target $\mathbf y$, we use the continuous cost
\begin{equation}
c_i=\frac{\|\mathbf p_i-\mathbf y\|_2}{\|\mathbf y-\mathbf o^{\mathrm{gt}}\|_2}
+0.2\frac{\theta_i}{10^\circ},
\label{eq:geometric_cost}
\end{equation}
where $\mathbf o^{\mathrm{gt}}$ is the annotated binocular midpoint and $\theta_i$ is the angle between $\mathbf p_i-\mathbf o$ and $\mathbf y-\mathbf o^{\mathrm{gt}}$. Expected risk $\mathcal L_{\mathrm{risk}}=\sum_iq_ic_i$ penalizes normalized position and angular errors, including incorrect distances along similar directions.

To align scores with geometric quality, a pairwise ranking loss compares anchors near the minimum cost with higher-cost candidates, including high-scoring candidates and samples across cost ranges. Let $\mathcal B_a$ contain anchor $a$'s comparisons and $\mathcal A^+$ the anchors with nonempty comparison sets. We extend RankNet's pairwise logistic loss~\cite{Burges2005RankNet} with margins determined by geometric cost differences, $m_{aj}=\min((c_j-c_a)/0.05,4)$, giving
\begin{equation}
\mathcal L_{\mathrm{rank}}=
\sum_{a\in\mathcal A^+}\sum_{j\in\mathcal B_a}
\frac{\softplus(m_{aj}+s_j-s_a)}{|\mathcal A^+|\,|\mathcal B_a|}.
\label{eq:rank}
\end{equation}
Comparisons are weighted equally within anchors and anchors equally within events. The combined objective is
\begin{equation}
\mathcal L=\mathcal L_{\mathrm{risk}}+0.1\mathcal L_{\mathrm{rank}}.
\label{eq:training_loss}
\end{equation}
Batch losses average over eligible events. Events without ranking pairs have zero ranking loss but retain expected risk. Events with invalid person estimates or empty candidates are excluded from training but retained in output-availability and overall success-rate denominators. The supplement details implementation and sampling.

\section{Experiments}
\subsection{Experimental setup}\label{sec:main-experimental-setup}
\noindent\textbf{Splits and comparisons.}
We train only the selector in three identity-disjoint folds on M2Gaze and driver-disjoint folds on LBW, pooling final-epoch predictions across test folds. Main comparisons use one run. For ablations, we pool folds per seed and average results over three seeds.

Frozen GazeTR~\cite{Cheng2022GazeTR}, Gaze Transformer (GaT)~\cite{Vuillecard2025}, 3DGazeNet~\cite{Ververas2024}, and UniGaze~\cite{Qin2026UniGaze} share a pipeline returning the first gaze-ray intersection with the scene. UG-X and UG-J denote UniGaze ETH-XGaze H14 and Joint weights. Ray uses UG-J, while MinAng selects the smallest-angle candidate from M2GTE's candidate set using the same eye origin. For MVGT~\cite{Miao2025}, we initialize from GazeFollow weights and fine-tune on the same M2Gaze splits.

\noindent\textbf{Joint evaluation.}
On M2Gaze and LBW, we jointly evaluate projection error, spatial error, and output availability. For predicted/annotated pixels $\widehat u,u$, 3D positions $\widehat y,y$, and annotated eye position $o^{\mathrm{gt}}$, relative errors are
\begin{equation}
\textstyle d_{\mathrm{2D}}=\sqrt{\bigl(\frac{\widehat u_x-u_x}{W}\bigr)^2+\bigl(\frac{\widehat u_y-u_y}{H}\bigr)^2},\quad d_{\mathrm{3D}}=\frac{\|\widehat y-y\|_2}{\|y-o^{\mathrm{gt}}\|_2},
\label{eq:joint_metrics}
\end{equation}
where $W,H$ are image dimensions. Angular error compares annotated gaze with the valid direction from the estimated eye to the predicted target. For event-level means and medians, we use fixed views, choosing one per M2Gaze event by annotated visibility and image bounds. 2D errors average valid in-frame prediction errors within events, excluding events without such predictions. Valid 3D predictions are evaluated regardless of image bounds.

Output availability comprises the in-frame prediction rate (IFR) and valid 3D output rate (OR). IFR averages each event's fraction of evaluation views with valid in-frame predictions. OR is the fraction of test events with valid 3D outputs. The fixed evaluation sets include failures for both rates. The supplement details training, validity checks, aggregation, and output availability.

\subsection{Evaluation on M2Gaze}
We first compare projection and spatial accuracy. To obtain MVGT's spatial output, we back-project its prediction in the fixed evaluation view using calibrated MoGe-3 depth. As shown in \cref{tab:main}, MVGT and M2GTE have similar relative 2D errors, with a slightly lower median for MVGT. However, MVGT's back-projected targets have higher mean and median relative 3D errors. Thus, 3D annotations reveal spatial differences that similar projection errors can obscure.

We further compare candidate search and learned selection. MinAng increases the valid 3D output rate over UG-J's first intersection. With the same candidates, eye origin, and output rate, M2GTE further lowers mean and median relative 3D errors. Oracle selects the candidate nearest the annotated target, indicating attainable accuracy within this set. \Cref{tab:seat} reports the corresponding seat-level results.

\begin{table}[!t]
\centering
\caption{Position supervision: single-view 2D (SV-2D), multi-view 2D (MV-2D), and 3D, with the remaining configuration fixed.}
\label{tab:position_supervision}
{\small\setlength{\tabcolsep}{2pt}\renewcommand{\arraystretch}{1.10}\begin{tabular*}{\linewidth}{@{\extracolsep{\fill}}lccc@{}}
\toprule
\shortstack[l]{Position\\sup.} &
\shortstack{Rel. 2D $\downarrow$\\Mean / Med.} &
\shortstack{Rel. 3D $\downarrow$\\Mean / Med.} &
\shortstack{Ang. ($^\circ$) $\downarrow$\\Mean / Med.} \\
\midrule
SV-2D & \textbf{0.058 / 0.036} & 1.869 / 0.251 & \textbf{5.518 / 3.211} \\
MV-2D & 0.059 / 0.037 & 1.620 / 0.254 & 5.575 / 3.251 \\
3D & 0.062 / 0.040 & \textbf{0.957 / 0.203} & 6.198 / 3.696 \\
\bottomrule
\end{tabular*}
}
\end{table}

\subsection{Component ablations and position supervision}\label{sec:main-supervision}
\cref{tab:ablation} reports ablations of DINOv3 features, self-attention (Attn.), geometric processing (G), and surface-guided sampling (S). Configurations share splits, candidate cap, and training protocol, with candidates and visual features regenerated per setting. Disabling G removes initial-image RGB constraints, current cabin depth correction, and cross-view exterior intersection verification. Scale correction, scene surfaces, and first-intersection constraints remain active in this setting. Without S, angular sampling retains the same per-person ray budget. With G and S fixed, combining DINOv3 and Attn. gives lower median relative 3D error than either alone. With DINOv3 and Attn. fixed, adding G and then S lowers 2D and angular errors and median relative 3D error. The full configuration minimizes these metrics, although mean relative 3D error increases.

We next assess the training value of M2Gaze's 3D annotations by comparing position supervision in \cref{tab:position_supervision}, keeping the full configuration and candidates fixed. Single-view 2D uses normalized projection error in the fixed evaluation view, while multi-view 2D averages it over views with valid, in-frame target annotations. In contrast, 3D uses normalized spatial distance. Only position costs in the risk and ranking losses change, while angular supervision and all default loss weights remain fixed across settings.

\begin{figure}[!t]
\centering
\includegraphics[width=\columnwidth]{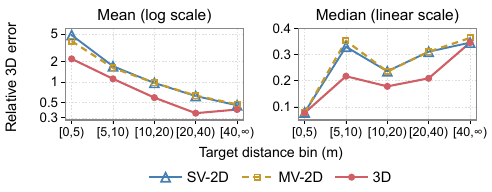}
\caption{Relative 3D error by target distance and position supervision, averaged over three seeds. Means use a log scale.}
\label{fig:distance_supervision}
\end{figure}

3D supervision lowers mean and median relative 3D errors over both 2D objectives, reducing the mean by about 41\% over MV-2D. However, lower projection and angular errors under 2D supervision need not imply better spatial localization. Since candidates in similar directions can differ in distance, the 3D cost directly penalizes normalized spatial distance to the target. \Cref{fig:distance_supervision} further shows lower mean errors across all groups and lower medians at 5--40\,m. Below 5\,m, mean errors improve while medians remain similar.

\begingroup
\widowpenalty=10000
\brokenpenalty=10000
To control for cost scale, we compare MV-2D and 3D on a separate reconstructed candidate cache, matching position-cost medians with training-fold 3D annotations. With matched budgets, 3D lowers mean relative 3D error at every position multiplier. Mean and median relative 3D error gains also persist without ranking loss or added position reweighting (Supplementary Sec.~\ref{sec:position_scale_sensitivity}, Tab.~\ref{tab:position_scale_sensitivity}).
\par\endgroup

\subsection{Cross-view localization on MVGT}\label{sec:main-mvgt}
\begin{figure*}[!t]
\centering
\input{paper/floats/mvgt_examples}\hfill%
\input{paper/floats/lbw_examples}

\end{figure*}

\begin{table}[!b]
\centering
\caption{MVGT cross-view results averaged over four scenes.}
\label{tab:mvgt}
{\small\setlength{\tabcolsep}{3pt}\renewcommand{\arraystretch}{1.10}\begin{tabular*}{0.74\linewidth}{@{\extracolsep{\fill}}lccc@{}}
\toprule
\multirow{2}{*}{Method} & \multicolumn{2}{c}{Dist.$\downarrow$} & \multirow{2}{*}{AP$\uparrow$} \\
\cmidrule(lr){2-3}
 & Mean & Med. & \\
\midrule
MVGT-C & 0.180 & 0.160 & 0.8178 \\
Ray & 0.169 & 0.140 & \textbf{0.8184} \\
Ours & \textbf{0.162} & \textbf{0.138} & \textbf{0.8184} \\
\bottomrule
\end{tabular*}

}
\end{table}

For real cross-view localization, we compare M2GTE with Ray and the authors' Crossview-fine-tuned model, MVGT-C, on MVGT~\cite{Miao2025}. M2GTE trains on Multiview pairs from three scenes using released triangulated targets and eye positions, then tests on Crossview pairs from the fourth. Each scene is held out in turn. We evaluate after 30 training epochs with batch size 1 and a fixed learning rate of $3\times10^{-4}$.

MVGT pairs a primary evaluation view with a reference view. We use normalized $L_2$ distance (Dist.) for target position and AP for in/out status. Dist. uses $64\times64$ heatmap peaks on the common visible-target subset with valid in-frame predictions from every method. In/out AP uses all pairs, treating visible and occluded targets as positive and out-of-frame targets as negative. For in/out status, M2GTE sums selection probabilities for candidates that project inside the primary view at positive depth. We average Dist. over pairs sharing a primary view, then report means and medians across primary views. AP follows official primary-view aggregation. Both metrics weight scenes equally.

M2GTE lowers mean and median Dist. versus both baselines (\cref{tab:mvgt}). Its mean Dist. is about 10\% below MVGT-C's, and its in/out AP matches Ray's. Commons and Shop examples illustrate these gains (\cref{fig:mvgt}). The supplement gives per-scene results and success rates for all visible-target pairs.

\subsection{Driving localization and adaptation on LBW}
\begin{table}[!ht]
\centering
\caption{Localization and adaptation: LBW-only training (L), its continuation (L$\to$L), and M2Gaze Driver fine-tuning (L$\to$D).}
\label{tab:lbw}
{\fontsize{8.5}{10}\selectfont\setlength{\tabcolsep}{1.3pt}\renewcommand{\arraystretch}{1.10}
\begin{tabular*}{\linewidth}{@{\extracolsep{\fill}}lccc@{}}
\toprule
\raisebox{0.7ex}{Method} & \shortstack{Rel. 2D $\downarrow$\\Mean/Med.} & \shortstack{Rel. 3D $\downarrow$\\Mean/Med.} & \shortstack{Ang. ($^\circ$) $\downarrow$\\Mean/Med.} \\
\midrule
Ray & 0.089/0.071 & 2.684/1.493 & 6.119/4.737 \\
MinAng & \textbf{0.087/0.069} & 3.376/1.887 & \textbf{6.019/4.647} \\
\midrule
Ours (L) & 0.128/0.119 & 0.398/0.317 & 7.714/6.773 \\
Ours (L$\to$L) & 0.128/0.119 & 0.399/\textbf{0.316} & 7.704/6.761 \\
Ours (L$\to$D) & 0.098/0.083 & \textbf{0.397}/0.317 & 6.510/5.233 \\
\bottomrule
\end{tabular*}
}
\end{table}

\noindent LBW~\cite{Kasahara2022} provides 3D references by mapping eye-tracker fixations to the road camera using RAFT-Stereo~\cite{Lipson2021RAFTStereo} depth scaled by the measured baseline. We express references in a common frame and independently construct candidates on one exterior surface using RGB images and MoGe-3 depth.

With the same scene-surface candidates, LBW-trained M2GTE lowers relative 3D error, while MinAng gives lower 2D and angular errors. Thus, lower 2D or angular errors need not imply lower 3D error.

To test M2Gaze's training value, we start both runs from the same fold-specific LBW model at epoch 30. L$\to$D fine-tunes on M2Gaze Driver for 30 epochs, while L$\to$L continues on the original LBW training drivers with matched updates. We keep architecture, loss, batch size, and held-out drivers fixed and reset AdamW~\cite{Loshchilov2019AdamW} with cosine scheduling and an initial learning rate of $3\times10^{-6}$.

Under matched budgets, L$\to$D reduces mean 2D and angular errors by about 23.4\% and 15.5\%, respectively, relative to L$\to$L, with similar relative 3D error (\cref{tab:lbw}). These gains support adaptation with M2Gaze Driver (\cref{fig:lbw}).

\subsection{Gaze-assisted disambiguation}
\begin{figure}[!ht]
\centering
\includegraphics[width=\columnwidth]{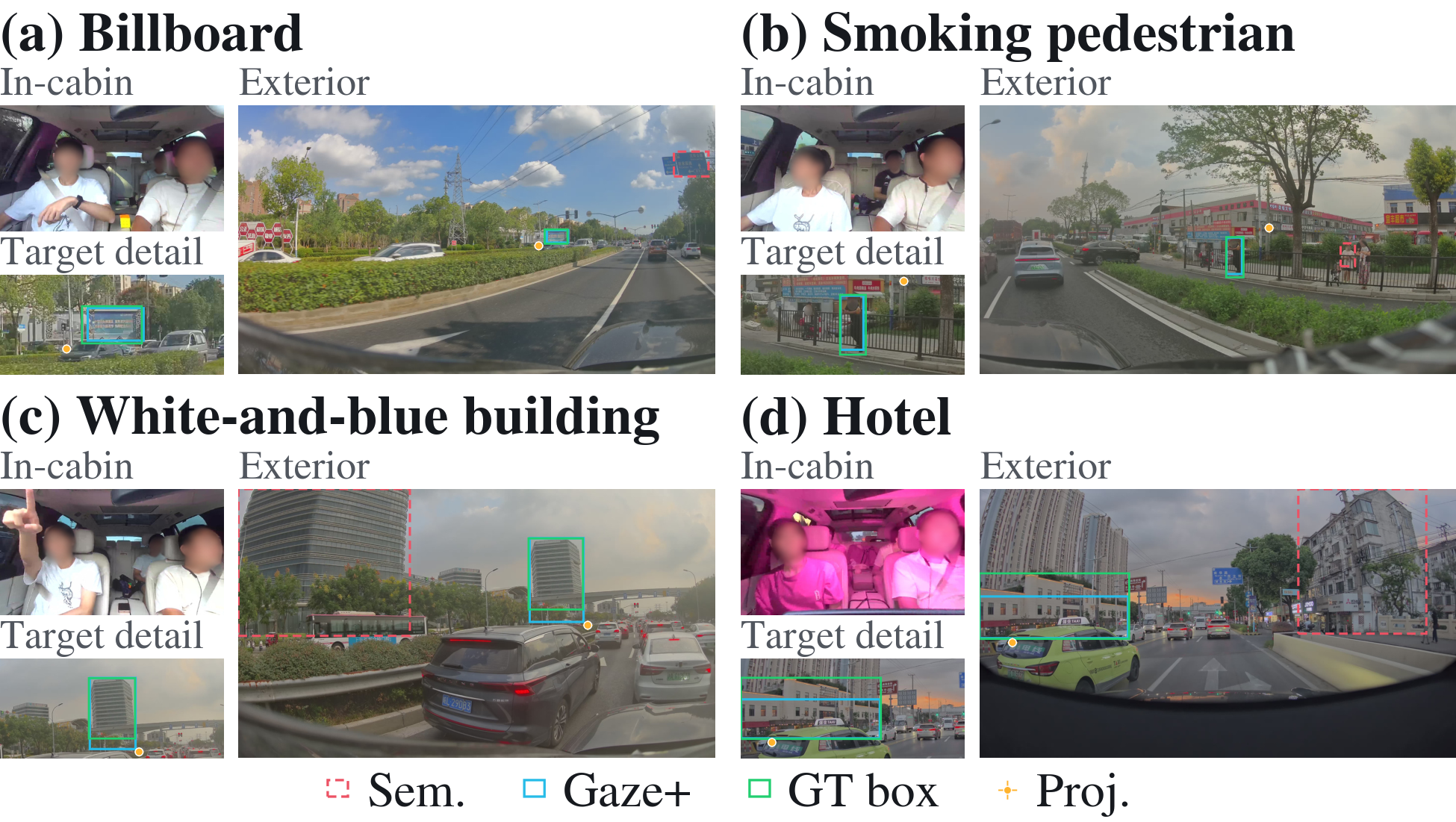}
\caption{Semantic-only (Sem.) and gaze-assisted (Gaze+) selection, ground-truth boxes (GT box), and target projections (Proj.).}
\label{fig:cabinsi}
\end{figure}

Finally, comparing semantic-only and gaze-assisted selection on CabinSI~\cite{Qu2026CabinSI} shows that gaze distinguishes objects matching the same language description (\cref{fig:cabinsi}). Gaze-assisted boxes better match annotations for billboards, pedestrians, buildings, and hotels. Combining spatial and language cues improves box selection even when gaze falls outside the ground-truth bounding boxes.

\section{Conclusion}
We presented M2Gaze and its benchmark for multi-occupant 3D gaze target estimation across cabin and road views. M2GTE experiments reveal spatial differences despite similar projection errors and show the gains from direct 3D supervision. Real-data results further support M2Gaze's value as additional training data for adaptation to real driving.

\phantomsection
\pdfbookmark[1]{LLM Usage Statement}{main-llm}
\section*{LLM Usage Statement}
We used OpenAI Codex, including GPT-6.1 Sol, to assist with research code development and experiment execution. All generated code was manually reviewed by the authors. For manuscript preparation, the tool assisted with English translation and language polishing of text written by the authors and with organizing content from existing technical material. In the CabinSI experiment, frozen Qwen3.5-4B (Q4\_K\_M) supplied semantic object scores. The authors take full responsibility for the final code, manuscript, experimental results, and scientific conclusions.
{
    \fontsize{9}{9.55}\selectfont
    \setlength{\bibsep}{0pt}
    \phantomsection
    \pdfbookmark[0]{References}{shared-references}

}

\renewcommand{\encodingdefault}{T1}
\normalfont
\setcounter{section}{0}
\setcounter{figure}{0}
\setcounter{table}{0}
\setcounter{equation}{0}
\definecolor{oursrow}{gray}{0.94}
\newcommand{\std}[1]{{\footnotesize\textcolor{black!75}{\ensuremath{\,\mathord{\pm}\,#1}}}}
\newcommand{\meanSD}[2]{{\renewcommand{\arraystretch}{1.0}\begin{tabular}[t]{@{}c@{}}#1\\[-1pt]{\footnotesize\textcolor{black!75}{\ensuremath{\pm\,#2}}}\end{tabular}}}
\newcommand{\meanSDlimit}[2]{{\renewcommand{\arraystretch}{1.0}\begin{tabular}[t]{@{}c@{}}#1\\[-1pt]{\footnotesize\textcolor{black!75}{\ensuremath{(<#2)}}}\end{tabular}}}
\newcommand{\rangeCell}[2]{{\renewcommand{\arraystretch}{1.0}\begin{tabular}[t]{@{}c@{}}#1\\[-1pt]{\footnotesize#2}\end{tabular}}}
\newcommand{\statLabel}[1]{{\renewcommand{\arraystretch}{1.0}\begin{tabular}[t]{@{}l@{}}#1\end{tabular}}}
\newcommand{\oracle}{\color{black!55}}
\renewcommand{\thesection}{S\arabic{section}}
\renewcommand{\thesubsection}{\thesection.\arabic{subsection}}
\renewcommand{\thefigure}{S\arabic{figure}}
\renewcommand{\thetable}{S\arabic{table}}
\renewcommand{\theequation}{S\arabic{equation}}
\renewcommand{\theHsection}{S\arabic{section}}
\renewcommand{\theHfigure}{S\arabic{figure}}
\renewcommand{\theHtable}{S\arabic{table}}
\renewcommand{\theHequation}{S\arabic{equation}}
\makeatletter
\setlength{\@fptop}{0pt}
\setlength{\@fpsep}{12pt}
\setlength{\@fpbot}{0pt plus 1fil}
\setlength{\@dblfptop}{0pt}
\setlength{\@dblfpsep}{12pt}
\setlength{\@dblfpbot}{0pt plus 1fil}
\makeatother
\renewcommand{\topfraction}{0.92}
\renewcommand{\dbltopfraction}{0.92}
\renewcommand{\textfraction}{0.08}
\renewcommand{\floatpagefraction}{0.65}
\renewcommand{\dblfloatpagefraction}{0.82}
\newcommand{\suppTable}[4][!tb]{\par\begin{table*}[#1]\centering\caption{#3}\label{#2}{\small\setlength{\tabcolsep}{4pt}\renewcommand{\arraystretch}{1.12}#4}\end{table*}\par}
\newcommand{\suppSmall}[4][!htbp]{\par\begin{table}[#1]\centering\caption{#3}\label{#2}{\small\setlength{\tabcolsep}{3pt}\renewcommand{\arraystretch}{1.12}#4}\end{table}\par}
\setlength{\textfloatsep}{8pt plus 2pt minus 2pt}
\setlength{\dbltextfloatsep}{8pt plus 2pt minus 2pt}
\setlength{\floatsep}{8pt plus 2pt minus 2pt}
\setlength{\dblfloatsep}{8pt plus 2pt minus 2pt}
\setlength{\intextsep}{5pt plus 2pt minus 1pt}
\setcounter{dbltopnumber}{2}
\makeatletter
\patchcmd{\cvprsection}{\large\bf}{\large\bf\parfillskip=0pt plus 1fil\finalhyphendemerits=0\tolerance=2000}{}{}
\patchcmd{\cvprsubsection}{\elvbf}{\elvbf\parfillskip=0pt plus 1fil\finalhyphendemerits=0\tolerance=2000}{}{}
\patchcmd{\cvprsubsubsection}{\tenbf}{\tenbf\parfillskip=0pt plus 1fil\finalhyphendemerits=0\tolerance=2000}{}{}
\makeatother
\widowpenalty=10000
\clubpenalty=10000
\emergencystretch=1.5em
\maketitlesupplementary
\pdfbookmark[0]{Supplementary Material}{supplement}
\raggedbottom

\captionsetup{hypcap=false,justification=balanced}
\captionsetup[table]{skip=6pt}
\parfillskip=0pt plus 0.33\columnwidth
\tolerance=1500
\finalhyphendemerits=10000
\noindent\textbf{Overview and roadmap.}
This supplementary document provides complete technical details and extended analyses supporting the three core contributions of the main paper: the M2Gaze multi-occupant cross-view 3D dataset, the joint 2D/3D benchmark protocol, and the M2GTE reference pipeline. Specifically, Sections \ref{sec:annotation_protocol} and \ref{sec:coverage_checks} detail how M2Gaze constructs geometrically consistent 3D references across synchronized cabin and exterior cameras, verifies annotation precision, and establishes identity-disjoint benchmark splits that generalize across driving routes. Section~\ref{sec:implementation} documents the full M2GTE architecture, training protocol, and cross-dataset metric adaptation. Section~\ref{sec:position_supervision} rigorously validates that the spatial gains from direct 3D supervision persist across calibrated cost scales, matched event populations, and multi-view triangulation geometries, while separating reconstructed surface coverage from selector headroom and expanding the benchmark comparisons. Section~\ref{sec:real_data} extends our real-scene evaluation on MVGT and demonstrates consistent 2D, angular, and 3D driving transfer on LBW across multiple seeds. Finally, Section~\ref{sec:input_controls} isolates the value of complementary-view appearance and exposes the viewpoint sensitivity of 2D-only metrics. Section~\ref{sec:cabinsi_details} details the zero-shot gaze-assisted referring disambiguation study on CabinSI, and Section~\ref{sec:m2gte_runtime} reports the stage-wise computational cost of M2GTE.

\section{M2Gaze Annotations and Quality Control}\label{sec:annotation_protocol}

A central requirement of cross-view 3D gaze target estimation is that every occupant's gaze ray, 3D target position, and multi-camera 2D projections derive from the exact same physical state. In support of main-paper Section~\ref{sec:main-dataset}, this section specifies how M2Gaze defines 3D target references across cabin and road categories, establishes shared coordinate and visibility conventions, and verifies geometric consistency across all captured sequences in Unreal Engine 5.8 using City Sample and MetaHuman characters~\cite{EpicCitySample,EpicMetaHuman,EpicUnreal58}.

\subsection{Target References and Synchronized Capture}\label{sec:target_references}

To guarantee consistent supervision and evaluation across both near-range cabin targets and distant road objects, each semantic category follows an explicit anchor or surface-search rule summarized in Table~\ref{tab:reference_rules}. Object-bound references track the live transform of their parent entity, whereas occupant-face references track the finalized facial bone pose. Before recording an event, each candidate target must satisfy occupant-role eligibility, visibility, and anatomically plausible head--eye pose constraints. Once the occupant pose settles and both binocular optical axes align within $1.5^\circ$ of their respective target directions, the simulation freezes so that all ten cameras and annotations capture an identical instantaneous state free of cross-view motion artifacts.

\suppTable{tab:reference_rules}{Target-reference construction across M2Gaze categories. Each category defines a deterministic 3D anchor or ray-search rule with world offsets (in meters along engine axes) or vehicle-local cabin fallbacks, ensuring that gaze synthesis, multi-view projections, and metric evaluation share the exact same 3D reference.}{\setlength{\tabcolsep}{7pt}
\renewcommand{\arraystretch}{1.10}
\begin{tabularx}{\linewidth}{@{}
  >{\raggedright\arraybackslash}p{0.23\textwidth}
  >{\raggedright\arraybackslash}p{0.34\textwidth}
  >{\raggedright\arraybackslash}X@{}}
\toprule
Target & Anchor or search rule & Offset, fallback, or validity rule \\
\midrule
\multicolumn{3}{@{}l}{\textit{Traffic participants}} \\
\hspace{0.8em}Vehicle & \multirow{2}{=}{Entity origin, bound to the entity} & World offset $(0.00,0.00,1.00)$ \\
\hspace{0.8em}Pedestrian & & World offset $(0.00,0.00,1.40)$ \\
\midrule
\multicolumn{3}{@{}l}{\textit{Road \& surroundings}} \\
\hspace{0.8em}Traffic light & Authored instance position & World offset $(0.00,0.00,3.50)$ \\
\hspace{0.8em}Lane & Lane point 30\,m ahead along the route, capped at the lane end & World offset $(0.00,0.00,0.35)$ \\
\addlinespace[3pt]
\multirow{3}{=}{\hspace{0.8em}Crosswalk / conflict zone}
  & Crosswalk lane midpoint & $+0.25$\,m along lane up \\
  & Intersection entrance & $+0.35$\,m along lane up \\
  & Route/traffic segment crossing ($\geq15^\circ$) & World offset $(0.00,0.00,0.35)$ \\
\addlinespace[3pt]
\hspace{0.8em}Landscape & First opaque exterior hit along a seat ray & Reject hits $<10$\,m or on the ego vehicle. Use the configured endpoint if the ray is clear \\
\midrule
\multicolumn{3}{@{}l}{\textit{Occupants}} \\
\hspace{0.8em}Occupant face & Nose landmark in the finalized pose & Fallback: nose tip, then upper-nose landmark \\
\midrule
\multicolumn{3}{@{}l}{\textit{Cabin components}} \\
\hspace{0.8em}Center console & \multirow{4}{=}{Component bounds center (or component location for non-primitives)} & Local fallback $(0.60,0.00,0.84)$ \\
\hspace{0.8em}Instrument cluster & & Local fallback $(0.54,-0.31,0.90)$ \\
\hspace{0.8em}Side mirror & & Local fallback L $(0.50,-1.00,1.00)$\newline\phantom{Local fallback }R $(0.50,1.00,1.00)$ \\
\hspace{0.8em}Interior mirror & & Local fallback $(0.38,0.00,1.20)$ \\
\bottomrule
\end{tabularx}
}

For exterior landscape events, we query the first opaque exterior hit along a predefined seat-specific ray and retain its configured endpoint (default maximum range 80\,m) when the ray is unobstructed. At a vehicle-relative pitch of $4^\circ$, the predefined yaw sets are $\{-14, -5, 5, 14\}^\circ$ for the driver, $\{-24, -10, 10, 24\}^\circ$ for the front passenger, and $\{-60, -55, -48, -40, -32, -24, -18\}^\circ$ for the rear-left passenger, with symmetric positive counterparts for the rear-right passenger. For cabin components, a ray cast from camera V4 through the nominal anchor extends 0.75\,m past it, and an ego-mesh hit within 0.35\,m refines the surface position. Mirror references correspond directly to the physical mirror assemblies. Across the full dataset, these rules yield 9,668 object-relative or road-defined points, 3,069 occupant noses, 2,477 cabin points, and 4,586 landscape points. Importantly, all ground-truth references are defined strictly at capture time, independent of M2GTE's scene reconstruction, enabling an analysis of surface support and selector headroom in Section~\ref{sec:candidate_diagnostics}.

\subsection{Coordinate Conventions and Visibility Rules}

To unify occupant geometry and multi-camera observations in a standard metric frame, engine coordinates are converted to meters, transformed into the ego-vehicle frame via the inverse vehicle pose at each time step, and mapped to a right-handed convention using $B=\operatorname{diag}(1,-1,1)$. Vehicle axes point forward (+X), left (+Y ), and up (+Z), whereas camera axes point right, down, and forward. Eye origins undergo the full rigid point transform, while gaze directions apply only the rotational and axis-mapping components. Given binocular optical-ray origins $o_L,o_R\in\mathbb R^3$ and 3D target $y\in\mathbb R^3$, the event-level eye origin and unit gaze direction are defined as

\begin{equation}
o^{\mathrm{gt}}=\tfrac12(o_L+o_R),\qquad
g^{\rm gt}=\frac{y-o^{\mathrm{gt}}}{\|y-o^{\mathrm{gt}}\|_2}.
\end{equation}

Although both optical axes are verified individually at capture time, event-level evaluation uses the binocular midpoint $o^{\mathrm{gt}}$, which is defined directly from eye geometry rather than image landmarks.

Let $T_{\rm raw}$ denote the metadata vehicle-to-camera transform in engine vehicle axes. In benchmark vehicle coordinates, the extrinsic transform is $T_{c\leftarrow v}=T_{\rm raw}\operatorname{diag}(1,-1,1,1)$, and a 3D vehicle point $\mathbf x_v\in\mathbb R^3$ projects into camera coordinates $\mathbf x_c\in\mathbb R^3$ and pixel coordinates $(u_x,u_y)$ via

\begin{equation}
\begin{aligned}
(\mathbf x_c^\top,1)^\top &= T_{c\leftarrow v}(\mathbf x_v^\top,1)^\top,\\
(u_x,u_y,1)^\top &= K\mathbf x_c/x_{c,z},\quad x_{c,z}\ne 0.
\end{aligned}
\end{equation}

Furthermore, M2Gaze decouples geometric image inclusion from line-of-sight visibility. A target is labeled in-frame whenever it lies at positive camera depth and projects inside the image bounds, whereas visible additionally requires passing occlusion and hidden-state ray checks.

Recording both flags allows models to be evaluated on visible-only subsets as well as full geometric projections. Visibility traces bypass transparent glazing and test opaque geometry including seats and occupant bodies: hits on the target actor are accepted (with a 0.25\,m tolerance for faces and 0.02\,m for other geometry), and cabin traces extend 0.20\,m past the anchor requiring an ego-mesh hit within 0.02\,m for resolved surfaces or 0.35\,m otherwise. Clear exterior rays pass visibility, whereas clear cabin rays fail.

\subsection{Export Verification and Quality Control}

Every exported sequence undergoes automated verification covering identity associations, numerical finiteness, rigid coordinate transforms, unit direction norms, and 3D-to-2D geometric reprojections. As summarized in Table~\ref{tab:annotation_quality}, all 60 sequences (19,800 gaze events and 198,000 event--camera rows) satisfy their prescribed tolerances by wide margins, with maximum target reprojection residual on the order of $10^{-5}$\,px. In addition, all 60,000 rendered $1920 \times  1080$ RGB images pass complete decoding checks, and we conducted manual visual inspection on 38 sequences spanning all three identity groups. Across all 198,000 event--camera rows, 51,333 project inside the image frame and 36,527 are visually unobstructed. The remaining rows correspond to occluded (14,782), out-of-frame (29,555), behind-camera (117,036), and hidden (100) states, providing comprehensive per-view visibility bookkeeping.

\suppSmall{tab:annotation_quality}{Automated annotation consistency checks. Observed maxima use four significant digits. Maximum residuals across all 19,800 gaze events and 198,000 event--camera rows remain well within their prescribed angular, \mbox{reprojection, and numerical tolerances.}}{\begin{tabular}{lcc}\toprule
Check & Threshold & \shortstack{Observed\\maximum\,$\downarrow$}\\\midrule
Eye-axis target angle & $1.5^\circ$ & $1.493^\circ$\\
Target reprojection (px) & $0.05$ & $1.131\!\times\!10^{-5}$\\
Face landmarks (px) & $0.05$ & $1.333\!\times\!10^{-3}$\\
Direction norm residual & $10^{-5}$ & $2.220\!\times\!10^{-16}$\\\bottomrule
\end{tabular}
}

\section{Dataset Coverage and Benchmark Protocol}\label{sec:coverage_checks}

While main-paper Figure~\ref{fig:categories} summarizes overall semantic proportions and Table~\ref{tab:seat} reports seat-level performance, assessing the diversity and fairness of a multi-occupant benchmark requires examining seat-specific target mixes, near-to-far range distributions, cross-view visibility patterns, and route generalization on the shared city map. This section documents these properties and formalizes the full-population evaluation protocol used throughout our experiments.

\subsection{Seat, Target, and Cross-View Coverage}
\begin{figure*}[!t]
\centering
\begin{minipage}[t]{0.485\textwidth}
\centering
{\small\bfseries (a) Four occupants at one synchronized time step}\par\vspace{4pt}
\includegraphics[width=\linewidth]{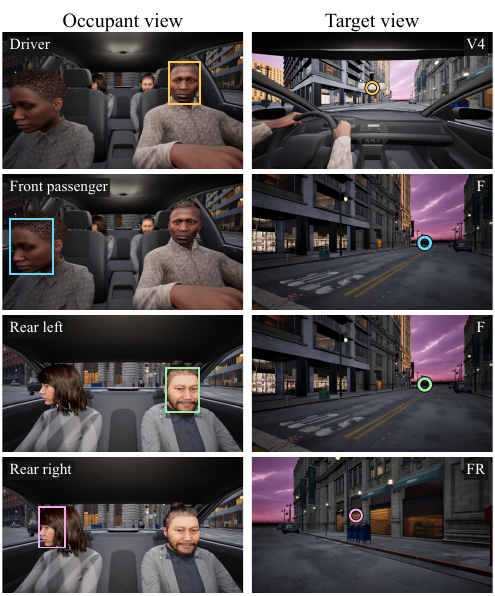}
\end{minipage}\hfill
\begin{minipage}[t]{0.485\textwidth}
\centering
{\small\bfseries (b) Lighting across sequences}\par\vspace{4pt}
\includegraphics[width=\linewidth]{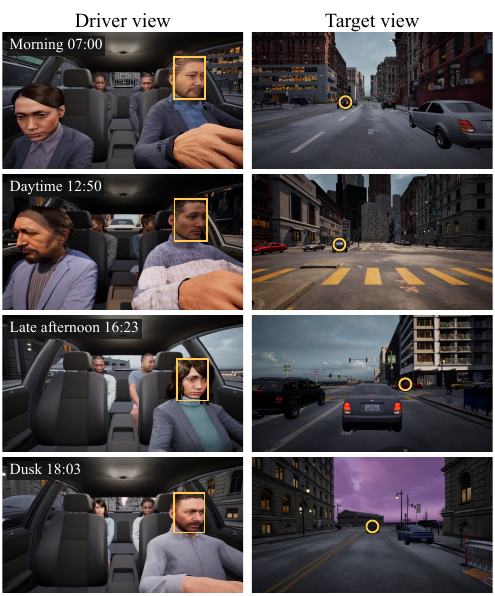}
\end{minipage}
\caption{Synchronized multi-occupant targets and lighting diversity in M2Gaze. (a) Color-coded boxes and rings link four simultaneous occupants in V1/V2 to an interior mirror, two road vehicles, and a distant landscape reference spanning 0.6\,m to over 76\,m. (b) Overcast captures from morning to dusk link drivers in V1 to vehicle targets in F, illustrating illumination variation across sequences.}
\label{fig:qualitative_dataset}
\end{figure*}

M2Gaze spans 60 sequences comprising 30 four-occupant, 18 three-occupant, and 12 two-occupant configurations on a shared urban map, cabin interior, and ten-camera rig. Within each sequence, identities, seating assignments, clothing, and environmental conditions remain fixed, while across sequences lighting spans early morning to dusk under clear (14), overcast (18), hazy (18), and lightly foggy (10) weather. Figure~\ref{fig:qualitative_dataset} illustrates simultaneous multi-occupant gaze annotations and lighting diversity across captures.

Tables~\ref{tab:seat_category_coverage} and~\ref{tab:seat_distance_coverage} disaggregate target categories and eye-to-target distances by seating position. Category frequencies reflect natural occupant roles: vehicles dominate driver attention (31.5\%), whereas exterior landscapes and fellow occupants account for large shares among rear passengers. Crucially, however, every seat spans all five distance bands from close cabin interactions ([0, 5) m) to distant road scenes ($\geq 40$\,m, totaling 6,596 events), ensuring that spatial depth reasoning is challenged across every occupant position.

\suppTable{tab:seat_category_coverage}{Target-category coverage by seating position. Event counts and within-seat shares follow the four semantic groups of main-paper Figure~\ref{fig:categories}, with pooled totals on the right. A bare 0 denotes an unsampled seat--category combination. Target mixes naturally reflect occupant roles: vehicles dominate driver attention, whereas exterior landscapes and fellow occupants account for large shares among rear passengers.}{\begingroup
\definecolor{seatCoverageTeal}{HTML}{176E75}
\newcommand{\seatCoverageNumbers}[2]{%
  \makebox[24pt][r]{#1}\makebox[36pt][r]{#2}%
}
\newcommand{\seatCoverageCell}[2]{%
  \begingroup
  \edef\seatCoverageTint{\fpeval{round(min(28,0.78*(#2)),0)}}%
  \setlength{\fboxsep}{1.3pt}%
  \colorbox{seatCoverageTeal!\seatCoverageTint}{%
    \rule[-1.8pt]{0pt}{8.2pt}%
    \ifdim#2pt=0pt
      \seatCoverageNumbers{#1}{}%
    \else
      \seatCoverageNumbers{#1}{\footnotesize\textcolor{black!80}{(#2\%)}}%
    \fi

  }%
  \endgroup
}
\begin{tabular*}{0.94\linewidth}{@{}l@{\extracolsep{\fill}}ccccc@{}}\toprule
Category & Driver & Front passenger & Rear left & Rear right & All seats\\\midrule
\multicolumn{6}{l}{\textit{Traffic participants}}\\
Vehicle & \seatCoverageCell{1,890}{31.50} & \seatCoverageCell{1,230}{26.74} & \seatCoverageCell{913}{19.85} & \seatCoverageCell{920}{20.00} & 4,953\\
Pedestrian & \seatCoverageCell{739}{12.32} & \seatCoverageCell{882}{19.17} & \seatCoverageCell{575}{12.50} & \seatCoverageCell{573}{12.46} & 2,769\\
\addlinespace[2pt]
\multicolumn{6}{l}{\textit{Road \& surroundings}}\\
Traffic light & \seatCoverageCell{107}{1.78} & \seatCoverageCell{100}{2.17} & \seatCoverageCell{0}{0.00} & \seatCoverageCell{0}{0.00} & 207\\
Landscape & \seatCoverageCell{22}{0.37} & \seatCoverageCell{1,347}{29.28} & \seatCoverageCell{1,608}{34.96} & \seatCoverageCell{1,609}{34.98} & 4,586\\
Lane & \seatCoverageCell{733}{12.22} & \seatCoverageCell{0}{0.00} & \seatCoverageCell{0}{0.00} & \seatCoverageCell{0}{0.00} & 733\\
Crosswalk / conflict zone & \seatCoverageCell{593}{9.88} & \seatCoverageCell{187}{4.07} & \seatCoverageCell{112}{2.43} & \seatCoverageCell{114}{2.48} & 1,006\\
\addlinespace[2pt]
\multicolumn{6}{l}{\textit{Occupants}}\\
Occupant face & \seatCoverageCell{293}{4.88} & \seatCoverageCell{0}{0.00} & \seatCoverageCell{1,392}{30.26} & \seatCoverageCell{1,384}{30.09} & 3,069\\
\addlinespace[2pt]
\multicolumn{6}{l}{\textit{Cabin components}}\\
Center console & \seatCoverageCell{294}{4.90} & \seatCoverageCell{854}{18.57} & \seatCoverageCell{0}{0.00} & \seatCoverageCell{0}{0.00} & 1,148\\
Instrument cluster & \seatCoverageCell{579}{9.65} & \seatCoverageCell{0}{0.00} & \seatCoverageCell{0}{0.00} & \seatCoverageCell{0}{0.00} & 579\\
Side mirror & \seatCoverageCell{414}{6.90} & \seatCoverageCell{0}{0.00} & \seatCoverageCell{0}{0.00} & \seatCoverageCell{0}{0.00} & 414\\
Interior mirror & \seatCoverageCell{336}{5.60} & \seatCoverageCell{0}{0.00} & \seatCoverageCell{0}{0.00} & \seatCoverageCell{0}{0.00} & 336\\
\midrule
\textbf{Total} & \textbf{6,000} & \textbf{4,600} &
\textbf{4,600} & \textbf{4,600} & \textbf{19,800}\\\bottomrule
\end{tabular*}
\endgroup
}

\suppTable{tab:seat_distance_coverage}{Eye-to-target distance distribution by seating position. Event counts are binned by metric distance from the annotated binocular midpoint $o^{\mathrm{gt}}$ in lower-inclusive, upper-exclusive intervals. Every seat spans all five bands \mbox{from near-range cabin targets ($< 5$\,m) to distant road scenes ($\geq 40$\,m).}}{\fontsize{10}{11.5}\selectfont
\setlength{\extrarowheight}{2pt}
\renewcommand{\arraystretch}{1.35}
\begin{tabular*}{0.84\linewidth}{@{\extracolsep{\fill}}lcccccc@{}}\toprule
Seat & $[0,5)$\,m & $[5,10)$\,m & $[10,20)$\,m & $[20,40)$\,m & $[40,\infty)$\,m & Total\\\midrule
Driver & 1,922 & 444 & 678 & 1,496 & 1,460 & 6,000 \\
Front passenger & 854 & 254 & 297 & 924 & 2,271 & 4,600 \\
Rear left & 1,461 & 94 & 771 & 967 & 1,307 & 4,600 \\
Rear right & 1,398 & 158 & 728 & 758 & 1,558 & 4,600 \\
\midrule \textbf{Total} & \textbf{5,635} & \textbf{950} & \textbf{2,474} & \textbf{4,145} & \textbf{6,596} & \textbf{19,800}\\\bottomrule
\end{tabular*}
}

\begin{figure}[!htbp]
\centering
\includegraphics[width=\columnwidth]{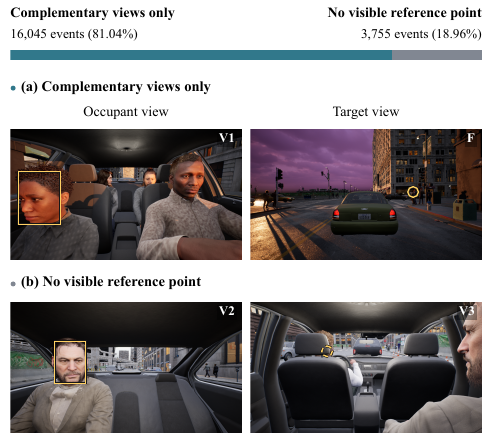}
\caption{Cross-view visibility of designated 3D target references. Across all 19,800 events, 81.04\% (16,045) are visible solely in complementary cabin or exterior cameras, highlighting the need for cross-view association beyond face views V1/V2. (a) A pedestrian reference visible in F. (b) An occupant-face reference occluded by a front seat in V3 and unseen in all ten views. Solid/dashed rings denote visible/occluded reference points.}
\label{fig:qualitative_visibility}
\end{figure}

\paragraph{Cross-view target visibility.}
As shown in Figure~\ref{fig:qualitative_visibility}, 16,045 of the 19,800 events (81.04\%) have a 3D reference outside the primary face views (V1/V2) that is directly visible only in a complementary cabin or exterior camera. The remaining 3,755 events (18.96\%) have no visible view of the designated reference point (though surrounding object context often remains visible). This complements the 84.50\% figure reported in the main paper, which counts all non-occupant-face targets outside V1/V2 regardless of occlusion. Section~\ref{sec:complementary_features} leverages this visibility partition to quantify the direct benefit of complementary-camera appearance features.

\subsection{Identity-Disjoint Splits and Generalization Across Routes}

To prevent identity or temporal leakage, the 24 MetaHuman identities are partitioned into three disjoint groups of eight, each spanning 20 sequences, 2,000 synchronized time steps, and 6,600 gaze events with identical occupant-count mixtures. Each cross-validation fold trains on two groups (retaining 13,190 / 13,188 / 13,190 eligible training events when holding out Groups 1 / 2 / 3) and evaluates on the held-out group, keeping every frame, camera view, and derived sample of a sequence strictly within one split.

Table~\ref{tab:location_stratified} groups held-out frames by distance $d_{\rm route}$ to the nearest training vehicle position. Median relative 3D errors remain consistent across distance bands for Oracle and M2GTE. M2GTE's mean error does not increase on road segments far from training trajectories ($d_{\rm route}\geq25$\,m). The routes share the same cabin and ten-camera rig. Eye-centered direction and range encoding expresses candidate geometry relative to each occupant, reducing dependence on absolute vehicle coordinates (Section~\ref{sec:implementation}). CabinSI illustrates zero-shot use in a real cabin (Section~\ref{sec:cabinsi_details}), while MVGT and LBW evaluate real-scene geometry and dataset-specific training (Section~\ref{sec:real_data}).

\suppTable{tab:location_stratified}{Spatial localization error by distance to training routes. Test events are grouped by $d_{\rm route}$, the distance to the nearest training ego-vehicle position, reporting mean / median relative 3D error on shared valid outputs. Accuracy does not degrade away from training trajectories, indicating generalization across unseen segments of the shared city map.}{\fontsize{10}{11.5}\selectfont
\setlength{\extrarowheight}{2pt}
\renewcommand{\arraystretch}{1.35}
\begin{tabular*}{0.88\linewidth}{@{\extracolsep{\fill}}lcc cccc@{}}
\toprule
\multirow{2}{*}{$d_{\rm route}$ (m)} & \multirow{2}{*}{$N$} & \multirow{2}{*}{$n$}
 & \multicolumn{2}{c}{Oracle Rel. 3D\,$\downarrow$} & \multicolumn{2}{c}{M2GTE Rel. 3D\,$\downarrow$} \\
\cmidrule(lr){4-5}\cmidrule(l){6-7}
 & & & Mean & Median & Mean & Median \\
\midrule
$[0,5)$ & 4,440 & 4,437 & 0.121 & 0.064 & 0.915 & 0.194 \\
$[5,25)$ & 9,167 & 9,159 & 0.120 & 0.065 & 0.873 & 0.195 \\
$[25,\infty)$ & 6,193 & 6,189 & 0.119 & 0.064 & 0.726 & 0.202 \\
\bottomrule\end{tabular*}
}

\subsection{Dataset Organization and Release Plan}

Each sequence links synchronized multi-view RGB frames, camera calibrations, capture metadata, occupant gaze geometry, 3D targets, and per-camera 2D projections via unified run, frame, seat, target, and camera identifiers. We plan to release the M2Gaze benchmark (all 60,000 rendered RGB frames, calibration files, linked annotations, schema documentation, data readers, and integrity checks) and the M2GTE reference implementation for non-commercial academic research under a research-use agreement. Original annotations, documentation, and code are licensed under CC BY-NC 4.0. No raw 3D source assets or engine files are redistributed, and rendered images generated with Unreal Engine, City Sample (including its built-in vehicles), and MetaHuman remain subject to their respective upstream terms.

\subsection{Fixed Evaluation Views and Output Availability}\label{sec:evaluation}

Complementing the relative 2D and 3D metrics defined in main-paper Section~\ref{sec:main-experimental-setup}, we also evaluate absolute 3D localization error $d_{\rm abs}=\|\hat y-y\|_2$ in meters, measuring reference range from the annotated binocular midpoint $o^{\mathrm{gt}}$ and predicted gaze direction from the estimated eye origin $o$.

For consistent 2D benchmarking across methods, each M2Gaze event is assigned a deterministic fixed evaluation view prior to scoring. Selection excludes V1/V2 initially, prioritizes visually unobstructed targets over occluded ones and exterior cameras over cabin cameras, and breaks remaining ties by maximum normalized clearance from image borders (followed by camera ID). If no such view exists, selection falls back to the first valid in-frame, positive-depth annotation in camera order (including V1/V2).

The resulting fixed evaluation populations contain $|\mathcal T_{\rm 3D}|=19{,}800$ events for 3D localization and $|\mathcal T_{\rm 2D}|=19{,}797$ events for 2D projection. A valid 3D output requires a finite spatial prediction (and nonempty candidates for selection-based methods). Angular error additionally requires valid gaze/eye estimates and a predicted-direction norm exceeding $10^{-12}$, while remaining well-defined even outside image bounds. Conditional 2D error averages over valid in-frame projections per event. To prevent methods from inflating conditional accuracy by abstaining on hard samples, we report output availability and full-population spatial success alongside conditional errors:

\begin{equation}\begin{aligned}
\mathrm{IFR}&=\frac{1}{|\mathcal T_{\rm 2D}|}\sum_{i\in\mathcal T_{\rm 2D}}\frac{|\mathcal V_i^{\rm in}|}{|\mathcal V_i^{\rm gt}|},\\
\mathrm{OR}&=\frac{1}{|\mathcal T_{\rm 3D}|}\sum_{i\in\mathcal T_{\rm 3D}}v_i,\\
S_{\mathrm{3D}}(\tau)&=\frac{1}{|\mathcal T_{\rm 3D}|}\sum_{\substack{i\in\mathcal T_{\rm 3D}\\v_i=1}}\mathbf1\{d_{{\rm 3D},i}\leq\tau\}.
\end{aligned}\label{eq:success}\end{equation}

where $\mathcal V_i^{\rm gt}$ and $\mathcal V_i^{\rm in}$ denote the ground-truth evaluation views and valid in-frame predictions for event $i$, and $v_i\in\{0,1\}$ indicates a valid 3D output. All rates are reported as percentages with every unavailable output strictly penalized in the denominator. Under this protocol, the primary M2GTE benchmark run produces 19,785 valid 3D outputs (OR $=99.9\%$), with only 4 unmatched person tracks and 11 events lacking candidate inputs counted as failures. Native 2D heatmap methods require an explicit back-projected 3D point to qualify as a valid spatial output.

\section{M2GTE Reference Baseline}\label{sec:implementation}

To ensure full reproducibility of main-paper Section~\ref{sec:main-method} and to establish a clean, fixed-input testbed for the supervision and cross-dataset studies in Sections \ref{sec:position_supervision} and \ref{sec:real_data}, this section specifies every component of the M2GTE reference pipeline: person estimation, metric scene reconstruction, surface-supported candidate construction, selector architecture, training details, and cross-dataset geometry adaptation.

\subsection{Person Estimation and Metric Scene Construction}

\paragraph{Eye origin and gaze estimation.}
For each cabin view, S3FD~\cite{Zhang2017SFD} and FAN~\cite{Bulat2017FAN} extract face bounding boxes and facial landmarks. PnP~\cite{Hartley2004} fits a generic 3D face template to four eye corners and two nose landmarks to recover head pose for face normalization~\cite{Zhang2018Norm}, after which frozen UniGaze~\cite{Qin2026UniGaze} predicts normalized gaze. Inverse normalization and calibrated camera extrinsics transform each gaze direction $g_v$ and eye-corner midpoint into the common vehicle frame, weighting valid gaze views equally.

At each synchronized time step, detections are associated across views purely from geometry and face boxes. Two view detections form an eligible link when triangulation yields positive depth, a ray intersection angle $\geq 1^\circ$, reprojection error $e_{\rm px}\leq8$\,px, and maximum PnP-origin discrepancy $d_{\rm m}\leq0.45$\,m. Eligible links are ordered by $e_{\rm px}+10d_{\rm m}$, and clusters merge only when their camera sets are disjoint and all cross-cluster pairs satisfy eligibility. The fused eye origin $o$ uses multi-view triangulation under the same reprojection gate, falling back to the coordinate-wise median PnP origin when needed. For supervision and evaluation, inferred clusters are matched to annotated occupants via maximum-total-IoU bipartite matching over shared annotated views (rejecting matches with mean face-box IoU $<0.15$).

\paragraph{Scene depth calibration and mesh construction.}
Frozen MoGe-3~\cite{Kong2026MoGe3} predicts per-view camera-$Z$ depth $D$. We estimate per-view metric scales $s$ from triangulated SIFT~\cite{Lowe2004} anchors under the acceptance criteria in Table~\ref{tab:geometry_acceptance_rules}. Initial synchronized images build the fixed cabin mesh $\mathcal M$ with depth constrained by plane sweeping~\cite{Collins1996SpaceSweep} and LoFTR~\cite{Sun2021LoFTR}, whereas current frames supply dynamic face surfaces $\mathcal S$, exterior surfaces $\mathcal E$, and separate cabin constraints (exterior depth applies scale correction alone). Writing $\bar D=sD$ and $\widehat D=\bar D\exp(Az)$, where $A$ bilinearly interpolates log-depth offsets $z$ on a $\sim 64$-px grid, residual cabin misalignment is refined by minimizing $\sum_r(\sqrt{1+r^2}-1)$ over three residual families:

\begin{equation}\begin{aligned}
r_{\rm anchor}&=\bigl(Az-\log(D_{\rm tri}/\bar D)\bigr)/0.035,\\
r_{\rm prior}&=0.25z,\qquad
r_{pq}=w_{pq}(z_p-z_q),
\end{aligned}\end{equation}

with edge-aware smoothness weights $w_{pq}=3\exp[-(\|I_p-I_q\|^2/70^2+\log^2(\bar D_p/\bar D_q)/0.15^2)/2]$ for 8-bit RGB intensities $I$. Weights below 0.02 are discarded, and optimization starts from $z=0$ subject to $|z|\leq\log8$, at most 160 evaluations, and tolerance $10^{-7}$ whenever at least four fitting matches exist per active view. Initial-image corrections apply within 48\,px of accepted anchors. Insufficient matches trigger a fallback to scaled depth $\bar D$ (or $s=1$ if scale fitting is unavailable).

Frozen SAM2~\cite{Ravi2024SAM2} uses static cabin foreground prompts and frame-specific S3FD face prompts. We mark static prompts and window outlines once per vehicle rig, alongside extrinsic calibration, and reuse them across frames and sequences. A new cabin layout or camera placement requires a one-time update of the affected setup inputs. SV-2D, MV-2D, and 3D in main-paper Table~\ref{tab:position_supervision} use identical masks and candidate points (Section~\ref{sec:position_supervision}). The fixed cabin mesh $\mathcal M$ excludes window pixels outside the protected foreground and occupants detected in the initial frame. Adjacent valid pixels without depth discontinuities form triangles, and the shared index over $\mathcal M\cup\mathcal S\cup\mathcal E$ supports first-hit queries across surfaces.

\subsection{Candidate Construction and Selector Architecture}\label{sec:candidate_architecture}

Within each valid $20^\circ$ gaze cone, angular ray sampling follows the center-weighted density $\rho(\theta)=0.5+3\exp[-\frac12(\theta/10^\circ)^2]$ , complemented by surface-guided rays toward valid face and exterior triangle centers (with finer angular resolution for faces). Table~\ref{tab:configuration} summarizes all candidate-construction \mbox{and selector hyperparameters.}

\suppSmall{tab:configuration}{M2GTE candidate construction and selector hyperparameters. Settings cover gaze-cone ray sampling, first-hit filtering (capped at 2,048 candidates per event), and the compact 3-layer Pre-LN Transformer scorer.}{\begin{tabular}{@{}
  >{\raggedright\arraybackslash}p{0.56\columnwidth}
  >{\raggedright\arraybackslash}p{0.41\columnwidth}@{}}
\toprule
Parameter & Setting \\
\midrule
\multicolumn{2}{@{}l}{\textbf{Candidate construction}} \\
Cone half-angle / first-hit range & $20^\circ$ / 0.2--200\,m \\
Sampling step (angular / face) & $2^\circ$ / $0.5^\circ$ \\
Surface stride / screening block & 2 / 16 pixels \\
Depth-edge gate (rel. / abs.) & 0.05 / 0.08\,m \\
Deduplication distance / point cap & 0.001\,m / 2,048 \\
Reduction bins (radial / azimuth) & $4^\circ$ / 16 \\
\midrule
\multicolumn{2}{@{}l}{\textbf{Selector}} \\
Visual backbone & ViT-S/16, 384D \\
Geometric coordinates & Unit direction and $\log(1+r/(1\,\mathrm m))$ \\
Visual projection & $384\to128$ \\
Geometric MLP & $4\to128\to128$ (GELU) \\
Token width / target tokens & 128 / 1 \\
Transformer layers / heads / feed-forward width & 3 / 4 / 256 \\
Normalization / activation / dropout & Pre-LN / GELU / 0.1 \\
Query and key projection & $128\to128$, no bias \\
\bottomrule
\end{tabular}
}

\paragraph{Shared ray budget and reduction.}
Let $\mathcal R_{2^\circ}$, $\mathcal U_{2^\circ}$, and $\mathcal F_{0.5^\circ}$ denote regular cone rays, uniform-bin surface directions, and fine face directions, respectively. Each event allocates a deterministic shared ray budget

\begin{equation}
B=\left|\operatorname{unique}\left(\mathcal R_{2^\circ}\cup\mathcal U_{2^\circ}\cup\mathcal F_{0.5^\circ}\right)\right|.
\end{equation}

Triangle centers are screened at 2-pixel stride with conservative 16-pixel blocks before cone, forward-half-space, and 0.2--200\,m range gating. Fine face directions receive priority (while always reserving at least one angular ray), and remaining slots follow the solid-angle radial CDF of $\rho(\theta)$ with Fibonacci azimuths and balanced per-view quotas. Duplicate directions are removed and replaced to fill the budget $B$. First intersections passing cone, range, forward-half-space, and exterior depth-support checks are retained. When counts exceed 2,048, largest-remainder allocation distributes the cap proportionally across surface types and layers, sampling uniformly without replacement within strata defined by nearest gaze axis, radial bin, and azimuth. First-hit surface queries anchor every candidate directly on reconstructed scene geometry while accounting for intervening occluders. Table~\ref{tab:matched_ray_budget} compares surface placement and along-ray depth sampling~\cite{Chen2026SelfMVGTE} at matched point budgets with shared appearance and depth cues.

\paragraph{Eye-centered geometry and multi-view appearance.}
To normalize candidate geometry across seats and gaze directions, we define the local forward axis $a$ as the normalized mean gaze (or the single valid gaze direction) and construct an orthonormal rotation $Q=[b,a\times b,a]^\top$, where $b=(a\times u)/\|a\times u\|_2$ with $u=(0,0,1)^\top$ (switching to $u=(0,1,0)^\top$ if $|a^\top u|>0.99$). Each candidate encodes local unit direction and $\log(1+r_i/(1\,\mathrm m))$ as in main-paper Eq.~\eqref{eq:candidate_geometry}. For appearance, frozen DINOv3~\cite{Simeoni2025DINOv3} descriptors are bilinearly interpolated (on the patch grid, with weights renormalized over valid neighbors) from views where the candidate has positive depth, projects in frame, and agrees with observed depth within $\max(0.025,0.005z)$\,m inside the cabin or $\max(0.08,0.01z)$\,m outside. Per-view features are $L_2$-normalized, summed across valid views, and $L_2$-normalized again (falling back to zero vectors when no view is valid). The visual branch applies learnable LayerNorm~\cite{Ba2016LN} before projection and the geometric branch uses a two-layer GELU~\cite{Hendrycks2016GELU} MLP. Both branches end with non-affine LayerNorm, combine via addition and LayerNorm, and pass alongside a learnable target token through a 3-layer Pre-LN Transformer~\cite{Vaswani2017,Xiong2020} \mbox{with masked padding prior to softmax scoring.}

\subsection{Training Protocol and Baseline Configurations}\label{sec:training_protocol}

Unless otherwise noted, all selectors train for 30 epochs with AdamW~\cite{Loshchilov2019AdamW}, batch size 64, initial learning rate $3\times 10^{-4}$, weight decay 0.01, and cosine decay, evaluating the final checkpoint. Main-paper Table~\ref{tab:main} uses a single FP32/TF32 run (fold seeds 17, 18, 19), whereas ablations use mixed-precision forward passes with float32 geometric losses and evaluation, pooling held-out folds per seed across seeds 17, 29, and 43 and reporting means and sample standard deviations (SD). Training requires an annotated occupant match, finite nonempty candidates, positive reference range, and valid gaze supervision (zero visual descriptors remain valid). Labels attach strictly after candidate construction.

\par\noindent\textbf{Table conventions.} Evaluation errors and costs use three decimals, percentages use two, and in/out AP uses four. Counts remain integers and configured thresholds retain their precision. Two-line multi-seed cells give the across-seed mean above $\pm$ sample SD (seeds 17, 29, 43, denominator $3-1$). Medians are computed per seed before summarization. Positive SDs rounding to zero use parenthesized upper bounds, $(<0.001)$ or $(<0.01)$ for percentages. Single-run scores have no seed SD. Percentile ranges and 95\% confidence intervals are labeled separately. Multi-seed rankings use unrounded values.

In main-paper Table~\ref{tab:ablation}, disabling geometric processing (G) removes initial-image RGB depth constraints, current cabin log-depth refinement, and cross-view exterior verification while retaining scale calibration, scene surfaces, first-hit rays, and feature visibility checks. Disabling surface-guided sampling (S) replaces surface-directed rays with pure angular sampling at the identical event-specific budget $B$. Both controls regenerate candidates and features under identical eligible events, caps, and schedules. For external baselines, frozen GazeTR~\cite{Cheng2022GazeTR}, GaT~\cite{Vuillecard2025}, and 3DGazeNet~\cite{Ververas2024} use ETH-XGaze~\cite{Zhang2020XGaze}, Gaze360~\cite{Kellnhofer2019}+GazeFollow~\cite{Recasens2015}, and ALL weights, respectively. UG-X and UG-J use UniGaze ETH-XGaze H14 and Joint weights in the shared first-intersection pipeline. MVGT~\cite{Miao2025} initializes from GazeFollow weights and fine-tunes for 30 epochs on the identical M2Gaze splits, using its native heatmap peak for 2D error and calibrated MoGe-3 depth back-projection for 3D and angular metrics.

\paragraph{Baseline selection scope.}
Cross-view multi-occupant 3D gaze target estimation remains an emerging setting with few directly applicable public baselines. Main-paper Table~\ref{tab:main} therefore evaluates the two publicly available families that directly produce multi-occupant 3D targets across calibrated views: appearance-based 3D gaze estimators paired with shared scene first-hit queries (GazeTR, GaT, 3DGazeNet, and UniGaze) and the cross-view multi-camera model MVGT lifted via calibrated depth. Other related paradigms do not transfer to this benchmark without task-level redesign. Single-view 3D or RGB-D gaze-following methods (e.g., ESCNet~\cite{Bao2022ESCNet} and GFIE~\cite{Hu2023GFIE}) assume that the observer and target co-occur in the same camera view, whereas $84.50\%$ of M2Gaze events have non-face targets outside primary face views V1/V2 ($81.04\%$ have targets visible solely in complementary cameras). Existing driving-attention models (e.g., GazeDPTR~\cite{Cheng2024}, DriverGaze360~\cite{Govil2026DriverGaze360}, and TransGaze-Object~\cite{Sharma2026TransGaze}) focus on a single driver and predict 3D gaze directions, discrete gaze zones, 2D saliency, or object labels rather than continuous multi-occupant 3D positions across cabin and road views. Finally, the recent preprint Self-MVGTE~\cite{Chen2026SelfMVGTE} addresses multi-view 3D localization via self-supervised probabilistic ray marching, but no official implementation or weights were publicly available at the time of evaluation. We instead isolate its core design choices---along-ray depth sampling, soft depth guidance, and expectation readout---under matched inputs and point budgets in Section~\ref{sec:candidate_diagnostics} (Table~\ref{tab:matched_ray_budget}).

\subsection{Cross-Dataset Geometry Adaptation}\label{sec:geometry_adaptation}

Because M2GTE operates on metric 3D candidates in a shared calibrated coordinate frame, adapting the same selector across indoor (MVGT) and real-driving (LBW) datasets requires only dataset-appropriate scene geometry and camera registration (Tables~\ref{tab:dataset_geometry} and~\ref{tab:geometry_acceptance_rules}).

\suppTable{tab:dataset_geometry}{Cross-dataset input and metric-frame configuration for M2GTE. Each benchmark maps observer gaze and scene geometry into a unified metric coordinate frame while sharing the same candidate-selection interface. On LBW, MoGe-3 \mbox{candidate depth is kept strictly separate from RAFT-Stereo evaluation targets.}}{\setlength{\tabcolsep}{7pt}
\renewcommand{\arraystretch}{1.10}
\begin{tabularx}{\linewidth}{@{}l*{3}{>{\raggedright\arraybackslash}X}@{}}
\toprule
Component & M2Gaze & MVGT & LBW \\
\midrule
RGB \& observer & Ten calibrated RGB views & Primary and reference RGB, head boxes & Inward face RGB (PnP, gaze), outward road RGB \\
\addlinespace[5pt]
Scene geometry & Fixed cabin mesh from initial images, face and exterior surfaces from current images & Frozen scene mesh with session registration & Single outward road surface triangulated from predicted depth \\
\addlinespace[5pt]
Metric depth & SIFT-scaled MoGe-3 with cabin log-depth refinement & Metric mesh with guarded observer-depth alignment & Candidates: native metric MoGe-3, GT: measured-baseline RAFT-Stereo \\
\addlinespace[5pt]
Candidate sampling & $20^\circ$ cones; $2^\circ/0.5^\circ$ steps (angular/face); 1\,mm dedup.; cap 2,048 (Table~\ref{tab:configuration}) & $20^\circ$ cones; $0.5^\circ$ lattice; 1\,mm dedup.; cap 2,048 & $20^\circ$ cone; first hits in 0.2--200\,m; 1\,mm dedup.; cap 2,048 \\
\addlinespace[5pt]
Common frame & Calibrated vehicle rig frame & Registered session frame & Fixed face--road extrinsics, road-camera forward/left/up axes \\
\bottomrule
\end{tabularx}
}

\suppTable{tab:geometry_acceptance_rules}{Metric depth calibration and geometric acceptance rules. For log-ratios $\ell$, $\mathrm{MAD}=$ $1.4826\,\mathrm{median}|\ell-\mathrm{median}(\ell)|$. Explicit outlier gates and fallbacks guard metric alignment against noisy correspondences across all three benchmarks.}{\begin{tabular}{@{}
  >{\raggedright\arraybackslash}p{0.145\textwidth}
  >{\raggedright\arraybackslash}p{0.18\textwidth}
  >{\raggedright\arraybackslash}p{0.365\textwidth}
  >{\raggedright\arraybackslash}p{0.255\textwidth}@{}}
\toprule
Stage & Check & Pass condition & Fallback or rejection \\
\midrule
\multirow[t]{3}{=}{M2Gaze scale anchors}
 & Match quality & Mutual SIFT match with ratio $<0.7$ & \multirow[t]{3}{=}{Exclude ineligible correspondences from the scale anchors.} \\
 & Triangulation & Reprojection error $\leq2.5$\,px and parallax $\geq1.5^\circ$ & \\
 & Depth patch & Valid $3\times3$ patch with SD $\leq0.1$ times its median & \\
\midrule
\multirow[t]{3}{=}{M2Gaze scale fit}
 & Anchor support & $\geq8$ anchors with depths $>0.05$\,m & \multirow[t]{3}{=}{If support is insufficient or the fit is rejected, retain the model's original metric depth ($s=1$).} \\
 & Outlier gate & Log-ratio residual $<\max(0.08,3\,\mathrm{MAD})$ & \\
 & Fit bounds & Scaled MAD $\leq0.5$ and scale in $[0.25,4]$ & \\
\midrule
\multirow[t]{5}{=}{MVGT background fit}
 & Background pixels & $\geq64$ fitting and $\geq24$ held-out & \multirow[t]{5}{=}{Prefer the median-ratio scale-only fit if its held-out error is within 10\% of the best. On rejection, retain the pair-local correction or raw depth.} \\
 & Affine parameters & Scale in $[0.25,4]$ and shift magnitude $\leq2$\,m & \\
 & Raw held-out error & Median relative error $>0.03$ & \\
 & Corrected held-out error & Error $\leq0.08$ and at least 20\% below raw-depth error & \\
 & Fit inlier fraction & $\geq0.5$ & \\
\midrule
\multirow[t]{4}{=}{MVGT head-depth guard}
 & Affine shift & Magnitude $\leq0.1$ times the median head depth & \multirow[t]{4}{=}{Unsafe shifts retain the pair-local correction or raw depth. A valid origin and gaze direction are required to return an observer.} \\
 & Head-depth ratio & Corrected/raw ratio in $[0.5,2]$ & \\
 & Corrected head depth & Median $>0.05$\,m & \\
 & Observer depth & In $(0.05,200)$\,m & \\
\midrule
LBW road depth & Valid input & MoGe-3 mask and finite camera-$Z$ depth in $(0.05,200)$\,m & Invalid or depth-discontinuous triangles are excluded. \\
\addlinespace[3pt]
LBW first hit & Source depth & Absolute depth residual $<\max(0.08,0.01z)$\,m at projected depth $z$ in meters & Source-depth support is required from the single outward view. \\
\bottomrule
\end{tabular}
}

\paragraph{MVGT indoor adaptation.}
We extract UniGaze directions whenever faces are visible, falling back to confirmed back-view head poses otherwise, and prioritize depth-lifted eye anchors over head centers with a 0.35\,m fusion gate. Guarded scale or affine fits align observer depth to the static scene mesh (Table~\ref{tab:geometry_acceptance_rules}), falling back to pair-local log-scale or raw depth if rejected. Feature visibility uses tolerance $\max(0.03,0.01d)$\,m, and ray--mesh intersections are certified to a $2 \times  10^{-4}$\,m barycentric residual.

\paragraph{LBW driving adaptation.}
Outward road images are resized to 640-pixel width with updated rectified intrinsics. MoGe-3 runs using the calibrated horizontal field of view, 1,200 tokens, and three refinement steps while retaining its native metric scale. Inward-camera intrinsics are fitted per session from released 2D/3D eye correspondences, and the fixed LBW face-to-road extrinsics (with rotation projected onto $\mathrm{SO}(3)$ via SVD) map estimated eye origins and gaze directions into the outward road frame (meters along forward, left, and up axes). Crucially, LBW ground-truth 3D references---derived from RAFT-Stereo~\cite{Lipson2021RAFTStereo} scaled by the measured stereo baseline~\cite{Kasahara2022}---are attached only after freezing candidates and features, preventing any depth leakage between candidate generation and evaluation.

Section~\ref{sec:m2gte_runtime} reports stage-wise wall time and GPU allocation for the ten-view M2GTE pipeline, whose learned Transformer selector averages 10\,ms \mbox{per frame across all inferred occupants.}

\section{Direct 3D Supervision, Candidate Analysis, and Expanded Benchmarking}\label{sec:position_supervision}

Main-paper Tables \ref{tab:main}, \ref{tab:ablation}, and \ref{tab:position_supervision} show that 2D projection metrics can mask large 3D localization differences and that direct 3D supervision markedly outperforms 2D supervision. To verify that these conclusions are structural rather than artifacts of loss scaling, ranking heuristics, or conditional evaluation subsets, this section conducts controlled calibration tests, isolates geometric surface support from learned selection, and presents full-population and stratified benchmark breakdowns.

\subsection{Position Objectives and Multi-Seed Supervision Stability}

In main-paper Table~\ref{tab:position_supervision}, candidate sets, visual/geometric representations, and the angular term $a_i=0.2\theta_i/10^\circ$ are held strictly identical while varying only the position cost. Direct 3D supervision uses $c_i^{\rm 3D}=\|p_i-y\|_2/\|y-o^{\rm gt}\|_2+a_i$. Single-view 2D (SV-2D) substitutes normalized projection error in the fixed evaluation view, whereas multi-view 2D (MV-2D) averages normalized projection error over all views containing a valid, positive-depth, in-frame target annotation, including occluded targets. Across M2Gaze, 3 / 382 / 8,502 / 9,705 / 1,208 events have 0 / 1 / 2 / 3 / 4 such views. Candidate directions originate at the estimated eye $o$, while reference range and gaze use $o^{\rm gt}$. Nonfinite or nonpositive-depth candidate projections incur a fixed penalty of 2, finite projection errors remain unclipped, and events without 2D labels retain angular cost alone.

Both expected risk ($\mathcal L_{\rm risk}$) and pairwise logistic ranking~\cite{Burges2005RankNet} ($\mathcal L_{\rm rank}$, weighted by $\lambda_{\rm rank} = 0.1$) operate on the total cost. Up to 16 anchors satisfy $c_a\leq c_{\min}+0.01$, compared against higher-cost candidates ($c_j>c_{\min}+0.01$ and $c_j-c_a>0.005$) drawn equally from the highest-scoring predictions and uniformly across cost order, capped at 2,048 pairs with margin $\min((c_j-c_a)/0.05,4)$.

\suppSmall{tab:cost_distributions}{Raw training cost scales across identity-disjoint folds. Entries give the median [P10, P90] of event-wise candidate cost medians in the training groups for each held-out fold. Because raw 3D position costs are roughly $4\times $ larger than MV-2D costs, Section~\ref{sec:position_scale_sensitivity} evaluates scale-matched controls.}{\begin{tabular}{@{}lccc@{}}
\toprule
Cost term & Fold 1 & Fold 2 & Fold 3 \\\midrule
SV-2D & \rangeCell{0.234}{[0.082, 2.000]} & \rangeCell{0.227}{[0.086, 2.000]} & \rangeCell{0.236}{[0.093, 2.000]} \\
\addlinespace[3pt]
MV-2D & \rangeCell{0.207}{[0.111, 1.114]} & \rangeCell{0.214}{[0.118, 1.122]} & \rangeCell{0.225}{[0.120, 1.115]} \\
\addlinespace[3pt]
3D & \rangeCell{0.848}{[0.251, 0.988]} & \rangeCell{0.853}{[0.262, 0.988]} & \rangeCell{0.843}{[0.285, 0.987]} \\
\addlinespace[3pt]
Weighted angle & \rangeCell{0.269}{[0.194, 0.375]} & \rangeCell{0.265}{[0.193, 0.372]} & \rangeCell{0.271}{[0.207, 0.381]} \\
\bottomrule
\end{tabular}
}

\suppSmall{tab:supervision_seed_summary}{Multi-seed position supervision stability on fixed candidates. Epoch-30 results pool held-out folds per seed (17, 29, 43) and report mean $\pm$ sample SD across seeds. Error rows label the per-seed statistic. Success rates cover all 19,800 events with unavailable outputs counted as failures. Bold marks the best result for each metric. Direct 3D supervision consistently lowers relative and meter-level 3D errors while improving spatial success at every tolerance.}{\setlength{\tabcolsep}{3pt}\renewcommand{\arraystretch}{1.12}
\begin{tabular*}{\columnwidth}{@{\extracolsep{\fill}}lccc@{}}
\toprule
Metric & SV-2D & MV-2D & \cellcolor{oursrow}3D \\ \midrule
Mean Rel. 2D\,$\downarrow$ & \meanSD{\textbf{0.058}}{0.001} & \meanSDlimit{0.059}{0.001} & \cellcolor{oursrow}\meanSD{0.062}{0.001} \\
\addlinespace[3pt]
Mean Rel. 3D\,$\downarrow$ & \meanSD{1.869}{0.129} & \meanSD{1.620}{0.074} & \cellcolor{oursrow}\meanSD{\textbf{0.957}}{0.079} \\
\addlinespace[3pt]
Median Rel. 3D\,$\downarrow$ & \meanSD{0.251}{0.007} & \meanSD{0.254}{0.002} & \cellcolor{oursrow}\meanSD{\textbf{0.203}}{0.004} \\
\addlinespace[3pt]
Mean Abs. 3D (m)\,$\downarrow$ & \meanSD{17.022}{0.407} & \meanSD{17.193}{0.193} & \cellcolor{oursrow}\meanSD{\textbf{12.886}}{0.181} \\
\midrule
\multicolumn{4}{l}{Spatial success and output rate (\%)}\\
$S_{\mathrm{3D}}(0.1)$\,$\uparrow$ & \meanSD{29.25}{0.29} & \meanSD{29.24}{0.06} & \cellcolor{oursrow}\meanSD{\textbf{31.81}}{0.50} \\
\addlinespace[3pt]
$S_{\mathrm{3D}}(0.2)$\,$\uparrow$ & \meanSD{44.79}{0.44} & \meanSD{44.66}{0.05} & \cellcolor{oursrow}\meanSD{\textbf{49.52}}{0.51} \\
\addlinespace[3pt]
$S_{\mathrm{3D}}(0.5)$\,$\uparrow$ & \meanSD{65.72}{0.63} & \meanSD{65.62}{0.07} & \cellcolor{oursrow}\meanSD{\textbf{72.51}}{0.51} \\
\addlinespace[3pt]
$S_{\mathrm{3D}}(1.0)$\,$\uparrow$ & \meanSD{84.27}{0.63} & \meanSD{84.61}{0.26} & \cellcolor{oursrow}\meanSD{\textbf{92.37}}{0.39} \\
\addlinespace[3pt]
OR\,$\uparrow$ & \meanSD{\textbf{99.92}}{0.00} & \meanSD{\textbf{99.92}}{0.00} & \cellcolor{oursrow}\meanSD{\textbf{99.92}}{0.00} \\
\bottomrule
\end{tabular*}
}

Table~\ref{tab:cost_distributions} summarizes the raw numerical scales of each cost term across folds, and Table~\ref{tab:supervision_seed_summary} expands main-paper Table~\ref{tab:position_supervision} with three-seed variability, absolute meter error, and full-population spatial success rates. Across seeds, direct 3D supervision lowers mean relative 3D error by approximately 41\% over MV-2D and trims mean absolute displacement by more than 4.1\,m. It also improves spatial success at every reported tolerance with small cross-seed standard deviations.

\subsection{Position-Cost Calibration and Ranking Ablation}\label{sec:position_scale_sensitivity}

Because Table~\ref{tab:cost_distributions} shows that median 3D position costs are roughly 3.75--$4.01\times $ larger than MV-2D costs under default weights, a critical control (referenced in main-paper Section~\ref{sec:main-supervision}) is to verify that direct 3D gains do not arise merely from a stronger effective position weight relative to the angular term or from the ranking loss. To isolate this effect cleanly, we compare MV-2D and 3D on a shared regenerated cache of 14.8 million candidates with identical folds, seeds, angular loss, optimizer, and epoch-30 evaluation. Using strictly training-fold annotations, we compute the fold-specific 3D-to-MV-2D cost-median ratio (3.749--4.012) to match the numerical scale of MV-2D to 3D, and then sweep common position multipliers ($0.5\times $, $1\times $, $2\times $) as well as a pure expected-risk variant with ranking disabled ($\lambda_{\rm rank} = 0$).

\suppTable{tab:position_scale_sensitivity}{Position-cost scale calibration and ranking ablation on regenerated candidates. ``Unscaled'' uses default weights, while $0.5\times $, $1\times $, and $2\times $ apply training-fold scale matching (unscaled and $1\times $ share identical 3D fits at $\lambda_{\rm rank} = 0.1$). Entries show mean $\pm$ sample SD across seeds 17, 29, and 43. Errors use 19,783 common valid outputs, and $S_{\mathrm{3D}}(0.2)$ covers all 19,800 events. Bold marks the better objective per metric. Reduction is computed from the across-seed mean errors. Direct 3D supervision reduces mean relative 3D error by 37.4--73.9\% across every scale and without ranking loss.}{\fontsize{10}{11.5}\selectfont
\setlength{\extrarowheight}{2pt}
\renewcommand{\meanSD}[2]{#1{\footnotesize\textcolor{black!75}{\ensuremath{\,\pm\,#2}}}}
\setlength{\tabcolsep}{3pt}
\begin{tabular*}{\textwidth}{@{\extracolsep{\fill}}lc cccc ccc@{}}
\toprule
\multirow{2}{*}{Position scale} & \multirow{2}{*}{$\lambda_{\rm rank}$}
 & \multicolumn{2}{c}{Mean Rel. 3D\,$\downarrow$} & \multicolumn{2}{c}{Median Rel. 3D\,$\downarrow$}
 & \multicolumn{2}{c}{$S_{\mathrm{3D}}(0.2)$ (\%)\,$\uparrow$} & \shortstack{Mean-error\\reduction (\%)\,$\uparrow$} \\
\cmidrule(lr){3-4}\cmidrule(lr){5-6}\cmidrule(lr){7-8}
 & & MV-2D & 3D & MV-2D & 3D & MV-2D & 3D & \\
\midrule
Unscaled & 0.1 & \meanSD{1.400}{0.003} & \meanSD{\textbf{0.745}}{0.013} & \meanSD{0.262}{0.004} & \meanSD{\textbf{0.209}}{0.001} & \meanSD{43.04}{0.41} & \meanSD{\textbf{48.69}}{0.18} & 46.79 \\
\addlinespace[4pt]
$0.5\times$ & 0.1 & \meanSD{1.341}{0.072} & \meanSD{\textbf{0.839}}{0.058} & \meanSD{0.258}{0.003} & \meanSD{\textbf{0.217}}{0.001} & \meanSD{43.34}{0.48} & \meanSD{\textbf{47.82}}{0.15} & 37.43 \\
\addlinespace[4pt]
$1\times$ & 0.1 & \meanSD{1.280}{0.033} & \meanSD{\textbf{0.745}}{0.013} & \meanSD{0.257}{0.001} & \meanSD{\textbf{0.209}}{0.001} & \meanSD{43.53}{0.15} & \meanSD{\textbf{48.69}}{0.18} & 41.82 \\
\addlinespace[4pt]
$2\times$ & 0.1 & \meanSD{1.329}{0.068} & \meanSD{\textbf{0.768}}{0.027} & \meanSD{0.258}{0.005} & \meanSD{\textbf{0.211}}{0.001} & \meanSD{43.36}{0.52} & \meanSD{\textbf{48.40}}{0.11} & 42.25 \\
\addlinespace[4pt]
$1\times$ & 0 & \meanSD{2.631}{0.075} & \meanSD{\textbf{0.688}}{0.017} & \meanSD{0.269}{0.003} & \meanSD{\textbf{0.222}}{0.001} & \meanSD{42.36}{0.05} & \meanSD{\textbf{47.01}}{0.19} & 73.86 \\
\bottomrule\end{tabular*}
}

Table~\ref{tab:position_scale_sensitivity} shows that direct 3D supervision lowers mean relative 3D error by 37.4\%--42.3\% across all calibrated multipliers, while improving median error and $S_{\mathrm{3D}}(0.2)$. Removing ranking widens the reduction to 73.9\%, and all nine paired seed--fold runs favor 3D in every configuration. Retaining $\lambda_{\rm rank}=0.1$ improves median error and strict-threshold success, whereas $\lambda_{\rm rank}=0$ gives a slightly lower arithmetic mean.

The original and regenerated caches show similar median errors and consistent 3D-over-MV-2D gains (41\% and 47\%, respectively). A 0.8-pp reduction in rare near-range depth overshoots (2.1\% vs. 1.3\% of valid outputs) accounts for 0.200 of the 0.212 mean-error shift.

\subsection{Matched-Event Consistency and Multi-View Geometry}\label{sec:matched_event_geometry}

To confirm that the divergence between 2D and 3D rankings does not stem from differing in-frame prediction subsets or sequence-level correlation, we perform three complementary checks. First, Table~\ref{tab:supervision_subsets} restricts evaluation to identical events---both the multi-view subset ($\geq 2$ valid target views) and the strict intersection where every objective yields valid 2D and 3D outputs. Even on identical events, MV-2D achieves slightly lower 2D projection error while direct 3D reduces mean relative 3D error by over 41\%, directly corroborating the main paper's central motivation for joint 2D/3D evaluation.

\suppSmall{tab:supervision_subsets}{Position supervision evaluated on matched event subsets. Entries show mean $\pm$ sample SD across seeds 17, 29, and 43 over events with at least two valid target views (19,407 common 3D outputs/seed) and over the intersection with valid 2D and 3D predictions across all three objectives (18,628 / 18,548 / 18,621 events by seed). Best values are in bold. Even on identical events, 2D objectives minimize image-plane error while direct 3D supervision achieves far stronger spatial accuracy.}{\fontsize{10}{11.5}\selectfont
\setlength{\extrarowheight}{2pt}
\begin{tabular*}{\columnwidth}{@{\extracolsep{\fill}}lcc>{\columncolor{oursrow}}c@{}}
\toprule
Metric\,$\downarrow$ & SV-2D & MV-2D & 3D \\
\midrule
\multicolumn{4}{@{}l}{\textit{At least two target views}} \\
Mean Rel. 3D & \meanSD{1.874}{0.134} & \meanSD{1.623}{0.078} & \meanSD{\textbf{0.948}}{0.080} \\
\addlinespace[3pt]
Median Rel. 3D & \meanSD{0.247}{0.007} & \meanSD{0.248}{0.002} & \meanSD{\textbf{0.200}}{0.004} \\
\midrule\multicolumn{4}{@{}l}{\textit{Common valid 2D/3D events}} \\
Mean Rel. 2D & \meanSD{\textbf{0.057}}{0.001} & \meanSDlimit{0.057}{0.001} & \meanSD{0.061}{0.001} \\
\addlinespace[3pt]
Mean Rel. 3D & \meanSD{1.801}{0.097} & \meanSD{1.545}{0.078} & \meanSD{\textbf{0.910}}{0.093} \\
\bottomrule\end{tabular*}
}

Second, to account for within-sequence correlation, we average paired differences across seeds and run 10,000 stratified sequence-level bootstrap resamples (resampling 20 sequences per held-out group weighted by shared event counts). Direct 3D supervision lowers mean relative 3D error in all nine seed--fold pairs and in 57 of 60 sequences over MV-2D (58 of 60 over SV-2D), yielding a mean reduction of $-0.664$ with a tight 95\% capture-resampling confidence interval of [$-0.826$, $-0.516$].

Third, one might hypothesize that MV-2D closes the gap when a target is observed from many cameras with wide triangulation baselines. Table~\ref{tab:supervision_support} groups events by valid target-view count and by maximum acute bearing intersection angle $\max_{i<j}\arccos(|d_i^\top d_j|)$, where $d_i$ is the unit vehicle-frame bearing of a training-eligible target pixel. Although direct multi-view triangulation $\min_x\sum_i\|(I-d_id_i^\top)(x-c_i)\|_2^2$ recovers the recorded 3D reference to numerical precision on all 19,415 multi-label events, averaging per-view 2D projection losses during learning still underperforms direct 3D supervision in every view-count stratum (1 to 4 views) and every ray-angle band---including the widest-baseline $[10^\circ, 90^\circ]$ regime. The spatial advantage of direct 3D supervision therefore persists even for well-conditioned multi-view geometry.

\suppTable[!tb]{tab:supervision_support}{Position supervision stratified by view support and triangulation ray angle. $N$ and $n$ count eligible events and shared valid 3D outputs across all three objectives (excluding the 3 events without 2D labels from the top block), with each metric reported as mean $\pm$ sample SD across seeds 17, 29, and 43 from main-paper Table~\ref{tab:position_supervision}. Bold marks the better objective per row. Direct 3D supervision lowers both relative and absolute 3D errors across every view-count level and ray-angle band.}{\fontsize{10}{11.5}\selectfont
\setlength{\tabcolsep}{3pt}
\begin{tabularx}{\linewidth}{@{}lcc*{6}{>{\centering\arraybackslash}X}@{}}
\toprule
\multirow{2}{*}{Evaluation group} & \multirow{2}{*}{$N$} & \multirow{2}{*}{$n$}
 & \multicolumn{2}{c}{Mean Rel. 3D\,$\downarrow$} & \multicolumn{2}{c}{Median Rel. 3D\,$\downarrow$}
 & \multicolumn{2}{c}{Mean Abs. 3D (m)\,$\downarrow$} \\
\cmidrule(lr){4-5}\cmidrule(lr){6-7}\cmidrule(l){8-9}
 & & & MV-2D & 3D & MV-2D & 3D & MV-2D & 3D \\
\midrule
\multicolumn{9}{@{}l}{\textit{Number of valid target labels}} \\
1 & 382 & 375 & \meanSD{1.483}{0.090} & \meanSD{\textbf{1.352}}{0.053} & \meanSD{0.535}{0.033} & \meanSD{\textbf{0.501}}{0.011} & \meanSD{18.324}{0.742} & \meanSD{\textbf{15.809}}{0.393} \\
\addlinespace[3pt]
2 & 8,502 & 8,495 & \meanSD{2.791}{0.210} & \meanSD{\textbf{1.599}}{0.192} & \meanSD{0.156}{0.005} & \meanSD{\textbf{0.144}}{0.006} & \meanSD{11.563}{0.236} & \meanSD{\textbf{9.265}}{0.304} \\
\addlinespace[3pt]
3 & 9,705 & 9,704 & \meanSD{0.732}{0.027} & \meanSD{\textbf{0.441}}{0.012} & \meanSD{0.313}{0.002} & \meanSD{\textbf{0.238}}{0.003} & \meanSD{21.579}{0.320} & \meanSD{\textbf{15.377}}{0.147} \\
\addlinespace[3pt]
4 & 1,208 & 1,208 & \meanSD{0.562}{0.045} & \meanSD{\textbf{0.443}}{0.033} & \meanSD{0.346}{0.036} & \meanSD{\textbf{0.281}}{0.006} & \meanSD{21.211}{1.038} & \meanSD{\textbf{17.400}}{0.487} \\
\midrule
\multicolumn{9}{@{}l}{\textit{Maximum acute ray intersection angle}} \\
$[0^\circ,1^\circ)$ & 6,534 & 6,533 & \meanSD{0.523}{0.010} & \meanSD{\textbf{0.386}}{0.004} & \meanSD{0.366}{0.004} & \meanSD{\textbf{0.324}}{0.007} & \meanSD{29.459}{0.521} & \meanSD{\textbf{23.837}}{0.276} \\
\addlinespace[3pt]
$[1^\circ,3^\circ)$ & 5,085 & 5,082 & \meanSD{0.709}{0.012} & \meanSD{\textbf{0.417}}{0.003} & \meanSD{0.305}{0.003} & \meanSD{\textbf{0.217}}{0.002} & \meanSD{18.886}{0.045} & \meanSD{\textbf{12.521}}{0.175} \\
\addlinespace[3pt]
$[3^\circ,10^\circ)$ & 2,112 & 2,109 & \meanSD{1.039}{0.020} & \meanSD{\textbf{0.713}}{0.029} & \meanSD{0.280}{0.015} & \meanSD{\textbf{0.193}}{0.002} & \meanSD{12.020}{0.262} & \meanSD{\textbf{8.289}}{0.340} \\
\addlinespace[3pt]
$[10^\circ,90^\circ]$ & 5,684 & 5,683 & \meanSD{3.921}{0.254} & \meanSD{\textbf{2.157}}{0.262} & \meanSD{0.079}{0.001} & \meanSD{\textbf{0.078}}{0.001} & \meanSD{3.426}{0.249} & \meanSD{\textbf{2.129}}{0.256} \\
\bottomrule\end{tabularx}
}

\subsection{Surface Support, Selector Headroom, and Range-Wise Error Behavior}\label{sec:candidate_diagnostics}

We separate scene-surface support from learned candidate selection to identify the sources of localization error and headroom for future models. Figure~\ref{fig:qualitative_predictions} illustrates accurate near-range cabin selection, small 2D residuals despite large road-depth errors, and accurate candidates retained at complex intersections even when selection errs.

\paragraph{Surface support vs. selector headroom.}
On a balanced 1,980-event subset (10 evenly spaced frames per sequence), Table~\ref{tab:candidate_attribution} compares reconstructed surfaces, an annotation-guided ray union, unmodified candidates, and learned selection. The guided union adds cone-gated queries on the same cabin, face, and exterior reconstruction. High surface and candidate coverage confirms geometric support, while the 36.01-percentage-point gap between candidate coverage and selection reveals substantial selector headroom (95\% sequence-resampling CI [33.85, 38.28]).

\suppSmall{tab:candidate_attribution}{Scene-surface support versus learned selection. Mean absolute error uses 1,978 shared valid outputs and $S_{\mathrm{3D}}(0.2)$ covers all 1,980 sampled events. High surface (94.85\%) and candidate (85.91\%) coverage confirm geometric reliability while showing substantial headroom for stronger selectors.}{\fontsize{10}{11.5}\selectfont
\begin{tabular*}{\columnwidth}{@{\extracolsep{\fill}}lcc@{}}
\toprule
Support / output & \shortstack{Mean Abs. 3D\\(m)\,$\downarrow$} & \shortstack{$S_{\mathrm{3D}}(0.2)$\\(\%)\,$\uparrow$} \\
\midrule
Reconstructed surface & 1.977 & 94.85 \\
Guided union & 3.638 & 88.43 \\
Original candidates & 4.324 & 85.91 \\
Selected point & 13.212 & 49.90 \\
\bottomrule
\end{tabular*}
}

\begin{figure*}[!t]
\input{supp/floats/qualitative_predictions}
\par\vspace{7pt}
\centering
\includegraphics[width=0.96\textwidth]{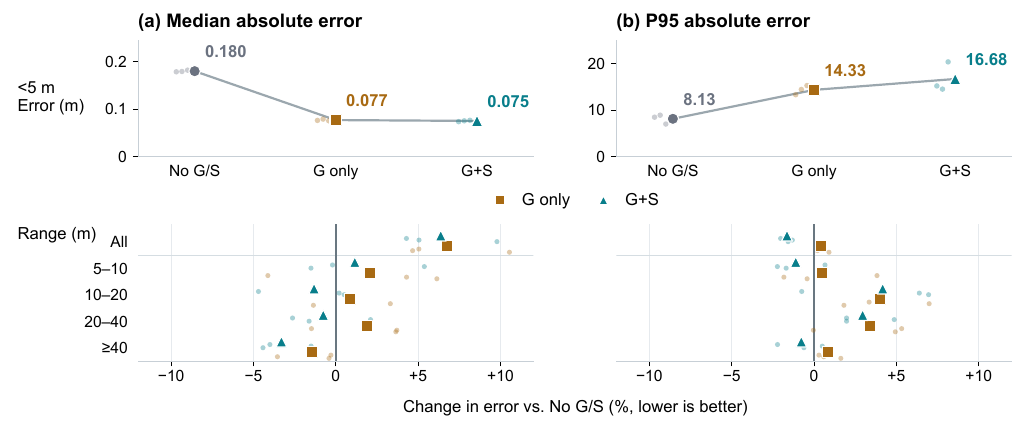}
\caption{Range-wise effects of geometric processing (G) and surface-guided sampling (S). Top: absolute 3D error below 5\,m for No G/S, G only, and G+S. Bottom: percentage change relative to No G/S across distance bands (three-seed means with individual seeds overlaid, 19,784 common valid events/seed). Enabling G+S cuts typical near-range error by 58\% and improves far-range ($\geq 40$\,m) quantiles, while the near-range tail accounts for most of the increase in mean relative error in main-paper Table~\ref{tab:ablation}.}
\label{fig:geometry_sampling_visual}
\end{figure*}

\paragraph{Explaining the near-range median-vs-mean trade-off.}
Main-paper Table~\ref{tab:ablation} shows that geometric processing (G) and surface-guided sampling (S) lower 2D, angular, and median relative 3D errors while slightly raising mean relative 3D error. Figure~\ref{fig:geometry_sampling_visual} and Table~\ref{tab:oracle_distance} trace this trade-off to the near-range distribution. Below 5\,m, G+S cuts median absolute error by 58\% and also improves median and P95 errors at $\geq40$\,m. Over half of the $<5$\,m events (3,168 of 5,635) lie within 1\,m of the eye inside the cabin. A prediction landing on a road surface through the windshield can miss such a target by 15\,m, yielding relative error above 15. This near-range band accounts for 0.1173 of the 0.1188 mean relative-error increase, despite having the lowest median relative error of any range band.

\suppTable[!tb]{tab:matched_ray_budget}{Surface first hits versus along-ray depth sampling with matched appearance and depth cues. All runs share per-event point counts, direct 3D supervision, three identity-disjoint folds, and three seeds (mean $\pm$ sample SD). Medians use 19,785 common valid outputs, and $S_{\mathrm{3D}}(0.2)$ covers all 19,800 events. Bold marks the better placement within each input setting. Surface first hits retain higher strict-threshold success under both readouts and lower expectation-readout medians as appearance and soft depth cues are added.}{\fontsize{10}{11.5}\selectfont
\setlength{\extrarowheight}{1.5pt}
\setlength{\tabcolsep}{3.2pt}
\begin{tabularx}{\textwidth}{ll*{4}{>{\centering\arraybackslash}X}}
\toprule
 & & \multicolumn{3}{c}{Expectation readout} & \shortstack{Top-score\\readout}\\
\cmidrule(lr){3-5}\cmidrule(l){6-6}
Selector input & Candidate placement & \shortstack{Median Rel.\\3D\,$\downarrow$} & \shortstack{Median Abs.\\3D (m)\,$\downarrow$} & \shortstack{$S_{\mathrm{3D}}(0.2)$\\(\%)\,$\uparrow$} & \shortstack{$S_{\mathrm{3D}}(0.2)$\\(\%)\,$\uparrow$}\\
\midrule
\multirow{2}{*}[-9pt]{Geometry} & Ray depth samples & \meanSD{0.883}{0.050} & \meanSD{19.611}{0.931} & \meanSD{18.43}{0.53} & \meanSD{18.34}{0.39}\\
 & \cellcolor{oursrow}Surface first hits & \cellcolor{oursrow}\meanSD{\textbf{0.262}}{0.002} & \cellcolor{oursrow}\meanSD{\textbf{5.871}}{0.061} & \cellcolor{oursrow}\meanSD{\textbf{43.22}}{0.35} & \cellcolor{oursrow}\meanSD{\textbf{43.58}}{0.50}\\
\midrule
\multirow{2}{*}[-9pt]{Geometry + DINOv3} & Ray depth samples & \meanSD{0.233}{0.001} & \meanSD{6.239}{0.038} & \meanSD{45.35}{0.03} & \meanSD{44.95}{0.07}\\
 & \cellcolor{oursrow}Surface first hits & \cellcolor{oursrow}\meanSD{\textbf{0.200}}{0.004} & \cellcolor{oursrow}\meanSD{\textbf{4.760}}{0.101} & \cellcolor{oursrow}\meanSD{\textbf{49.92}}{0.50} & \cellcolor{oursrow}\meanSD{\textbf{50.36}}{0.47}\\
\midrule
\multirow{2}{*}[-9pt]{Geometry + DINOv3 + soft depth} & Ray depth samples & \meanSD{0.225}{0.002} & \meanSD{6.167}{0.060} & \meanSD{46.46}{0.25} & \meanSD{46.09}{0.10}\\
 & \cellcolor{oursrow}Surface first hits & \cellcolor{oursrow}\meanSD{\textbf{0.202}}{0.002} & \cellcolor{oursrow}\meanSD{\textbf{4.705}}{0.005} & \cellcolor{oursrow}\meanSD{\textbf{49.61}}{0.27} & \cellcolor{oursrow}\meanSD{\textbf{50.08}}{0.60}\\
\bottomrule
\end{tabularx}
}

\paragraph{Surface-supported candidates vs. along-ray sampling.}
We compare candidate placement under matched per-event point counts, direct 3D supervision, a shared M2GTE selector, and identical training schedules. Inspired by Self-MVGTE~\cite{Chen2026SelfMVGTE}, the along-ray control samples up to eight log-stratified depths (0.2--200\,m) per direction drawn from the accepted first-hit pool. The point budget is matched, with different numbers of discrete directions. Surface coordinates already encode reconstructed scene depth. We progressively add shared cross-view DINOv3 appearance and soft depth guidance to evaluate both placements with these cues. Training uses the same 19,784 eligible events and identity folds as Table~\ref{tab:supervision_seed_summary}. To query off-surface ray samples on equal terms, both placements use the same camera projection, frustum checks, and bilinear descriptor pooling without hard depth gating. Table~\ref{tab:matched_ray_budget} thus compares sampling under shared appearance-query rules, whereas Table~\ref{tab:supervision_seed_summary} evaluates the complete visibility-aware pipeline of Section~\ref{sec:candidate_architecture}.

Soft depth guidance uses the per-view MoGe-3 camera-axis depth $D_v$ and candidate depth $z_v(\mathbf{p})$. The signed residual $d_v=(D_v-z_v(\mathbf{p}))/\bar r_{\mathrm{cam}}$, normalized by the mean camera-to-observer distance, weights view descriptors by $\operatorname{sigmoid}((d_v+0.02)/0.10)$. Residuals and validity flags also enter the selector, and missing depth \mbox{retains the appearance weight.}

Table~\ref{tab:matched_ray_budget} shows that shared appearance narrows the geometry-only surface advantage from 24.79 to 4.56 percentage points (pp, 95\% CI [3.30, 5.77]). With soft depth guidance, surface first hits retain gains of 3.15\,pp (CI [1.84, 4.42]) for expectation and 3.99\,pp for top-score readout. All three seeds agree in direction. These intervals resample 60 whole capture sequences within folds, conditional on the trained models. Under soft depth guidance, surface placement also lowers expectation median metric error by 1.46\,m, relative radial error (0.175 vs.\ 0.197), and gaze angle ($3.43^\circ$ vs.\ $3.96^\circ$). These gains support surface coordinates as a compact depth constraint.

As noted in Section~\ref{sec:training_protocol}, this controlled ablation isolates candidate sampling, soft depth guidance, and readout choices within M2GTE's shared selector rather than re-implementing Self-MVGTE's distinct backbone, feature fusion, and pseudo-label training pipeline.

\suppSmall[!t]{tab:oracle_distance}{Relative 3D error across target ranges (19,785 common outputs). M2GTE has its lowest median below 5\,m and medians of 0.173--0.214 at intermediate ranges.}{\fontsize{10}{11.5}\selectfont
\setlength{\extrarowheight}{1pt}
\begin{tabular}{@{}lccccc@{}}
\toprule
Range (m) & $n$ & \multicolumn{2}{c}{Oracle Rel. 3D\,$\downarrow$} & \multicolumn{2}{c}{M2GTE Rel. 3D\,$\downarrow$} \\
\cmidrule(lr){3-4}\cmidrule(lr){5-6}
 & & Mean & Median & Mean & Median \\
\midrule
$[0,5)$ & 5,634 & 0.113 & 0.045 & 1.780 & 0.076 \\
$[5,10)$ & 950 & 0.129 & 0.098 & 1.085 & 0.214 \\
$[10,20)$ & 2,467 & 0.094 & 0.054 & 0.583 & 0.173 \\
$[20,40)$ & 4,144 & 0.100 & 0.063 & 0.348 & 0.200 \\
$[40,\infty)$ & 6,590 & 0.146 & 0.083 & 0.396 & 0.342 \\
\bottomrule
\end{tabular}
}

\begin{table*}[!b]
\centering
\captionsetup{skip=6pt}
\caption{Availability and success on the fixed M2Gaze populations (single-run benchmark). All rates are percentages. Unavailable outputs count as failures. Bold and underline mark the best and second-best predictive results. Gray denotes Oracle. MVGT (\textit{heatmap}) uses native heatmap peaks for 2D evaluation. MVGT (\textit{projection}) uses 2D projections of valid depth-back-projected 3D targets. Both rows share the same depth-back-projected 3D outputs. M2GTE reaches 99.92\% 3D availability and leads all predictive baselines at every spatial tolerance. Main-paper Table~\ref{tab:main} leaves MVGT's IFR and OR blank because its 2D availability depends on whether valid 3D geometry is required.}
\label{tab:table1_fixed_population}
{\small\renewcommand{\arraystretch}{1.10}\setlength{\tabcolsep}{4pt}
\begin{tabularx}{\textwidth}{Xccccccccc}
\toprule
\multirow{2}{*}{Method} & \multicolumn{4}{c}{2D population ($N=19{,}797$, \%)} & \multicolumn{5}{c}{3D population ($N=19{,}800$, \%)}\\
\cmidrule(lr){2-5}\cmidrule(l){6-10}
 & IFR\,$\uparrow$ & $S_{\mathrm{2D}}(0.05)$\,$\uparrow$ & $S_{\mathrm{2D}}(0.10)$\,$\uparrow$ & $S_{\mathrm{2D}}(0.20)$\,$\uparrow$ & OR\,$\uparrow$ & $S_{\mathrm{3D}}(0.1)$\,$\uparrow$ & $S_{\mathrm{3D}}(0.2)$\,$\uparrow$ & $S_{\mathrm{3D}}(0.5)$\,$\uparrow$ & $S_{\mathrm{3D}}(1.0)$\,$\uparrow$\\
\midrule
GazeTR & 25.83 & 2.33 & 5.94 & 9.17 & 68.89 & 0.25 & 2.24 & 10.29 & 66.07\\
GaT & 51.35 & 6.08 & 16.00 & 32.52 & 67.87 & 3.07 & 8.21 & 20.29 & 59.70\\
3DGazeNet & 53.10 & 4.56 & 11.72 & 29.72 & 79.41 & 1.91 & 6.99 & 18.63 & 73.06\\
UG-X & 43.39 & 2.49 & 6.66 & 13.38 & 81.81 & 0.18 & 3.43 & 15.84 & 78.17\\
UG-J & 64.39 & 7.46 & 16.23 & 40.68 & 82.91 & 4.17 & 10.85 & 23.40 & 76.79\\
UG-J + MinAng & 77.94 & 9.15 & 20.03 & 48.77 & \textbf{99.92} & 4.83 & 12.55 & 28.39 & \underline{90.10}\\
\midrule
MVGT (heatmap) & \textbf{99.32} & \textbf{60.95} & \textbf{84.26} & \textbf{93.50} & \multirow{2}{*}{\underline{86.52}} & \multirow{2}{*}{\underline{13.92}} & \multirow{2}{*}{\underline{26.86}} & \multirow{2}{*}{\underline{46.38}} & \multirow{2}{*}{62.17}\\
MVGT (projection) & 86.46 & \underline{56.46} & 75.97 & 83.56 &  &  &  &  & \\
\rowcolor{oursrow}
M2GTE & \underline{95.06} & 55.53 & \underline{79.92} & \underline{90.46} & \textbf{99.92} & \textbf{32.39} & \textbf{50.41} & \textbf{72.97} & \textbf{92.89}\\
\midrule
\textcolor{black!55}{Oracle} & {\oracle 97.21} & {\oracle 70.81} & {\oracle 87.40} & {\oracle 93.77} & {\oracle 99.92} & {\oracle 67.72} & {\oracle 86.69} & {\oracle 94.97} & {\oracle 99.56}\\
\bottomrule
\end{tabularx}
}
\par\vspace{8pt}
\centering
\captionsetup{skip=6pt,width=0.85\textwidth}
\caption{Paired errors on common events. Native uses MVGT heatmaps. Projected and Joint require both points in frame. Valid uses common 3D outputs. Mean and median occupy separate columns. M2GTE more than \mbox{halves median relative 3D error and lowers mean absolute error by over 9\,m.}}
\label{tab:table1_paired_population}
{\small\setlength{\tabcolsep}{4pt}\renewcommand{\arraystretch}{1.10}\begin{tabular*}{0.78\linewidth}{@{\extracolsep{\fill}}lc cccc@{}}
\toprule
\multirow{2}{*}{Metric\,$\downarrow$} & \multirow{2}{*}{$n$} & \multicolumn{2}{c}{MVGT} & \multicolumn{2}{c}{M2GTE} \\
\cmidrule(lr){3-4}\cmidrule(l){5-6}
 & & Mean & Median & Mean & Median \\
\midrule
Native Rel. 2D & 18,703 & 0.064 & \textbf{0.037} & \textbf{0.061} & 0.040 \\
Projected Rel. 2D & 16,294 & \textbf{0.056} & \textbf{0.034} & 0.062 & 0.040 \\
Joint Rel. 3D & 16,294 & 1.120 & 0.433 & \textbf{0.804} & \textbf{0.188} \\
Valid Rel. 3D & 17,130 & 1.116 & 0.435 & \textbf{0.820} & \textbf{0.202} \\
Valid Abs. 3D (m) & 17,130 & 21.380 & 4.911 & \textbf{12.281} & \textbf{4.687} \\
\bottomrule\end{tabular*}
}
\end{table*}

\subsection{Full-Benchmark Availability and Stratified Comparisons}\label{sec:fixed_population_results}

Table~\ref{tab:table1_fixed_population} expands main-paper Table~\ref{tab:main} to the complete fixed populations, reporting availability and cumulative 2D/3D success. MVGT predicts a native 2D heatmap. Its 3D target is obtained by depth back-projection. Its 2D availability therefore depends on whether valid 3D geometry is required. Main-paper Table~\ref{tab:main} leaves MVGT's IFR and OR blank, and Table~\ref{tab:table1_fixed_population} separates the native \textit{heatmap} and depth-lifted \textit{projection} regimes. M2GTE maintains near-complete 3D availability and leads every predictive baseline at every spatial tolerance. Native MVGT leads pure 2D heatmap success, but requiring geometrically valid 3D projections places both its IFR and 2D success below M2GTE.

\paragraph{Paired-event and stratified evaluation.}
On the 17,130 common valid 3D events, M2GTE lowers mean relative 3D error by 0.296 (95\% capture-resampling CI [$-0.436$, $-0.138$]) and mean absolute error by over 9\,m (Table~\ref{tab:table1_paired_population}). On the 16,294 common in-frame events, depth-lifted MVGT has lower 2D projection error yet more than twice \mbox{M2GTE's median relative 3D error.}

Table~\ref{tab:table1_stratified} shows higher $S_{\mathrm{3D}}(0.2)$ for M2GTE across every seat, visibility stratum, and range band, with gains on occupants, cabin components, and traffic participants. MVGT leads on pooled road and surroundings. Landscape references account for 70.2\% of this group and drive the gap (46.1\% vs.\ 35.3\%). Their median range is 53.1\,m, where depth uncertainty can shift first-hit points along the rays. M2GTE leads on the remaining road \mbox{categories pooled (24.1\% vs.\ 14.0\%).}

The visibility strata differ in target composition and range: occupant-face references account for 81.7\% of no-visible-view events, whose median range is 1.11\,m, compared with 30.08\,m for complementary-view-only events. Visibility concerns the designated point. Surrounding face or cabin structure can remain observable under local occlusion (Figure~\ref{fig:qualitative_visibility}b). This near-range composition helps explain the higher absolute accuracy of the no-visible-view stratum.

\begin{table*}[!b]
\centering
\captionsetup{skip=6pt}
\caption{Localization by seat, visibility, range, and semantic group. Success uses all $N$ events. Relative errors use each method's valid outputs. Median absolute errors use common outputs. MVGT uses native 2D heatmaps. Bold marks the better result. M2GTE improves spatial success across all seats, visibility strata, and ranges.}
\label{tab:table1_stratified}
{\small\setlength{\tabcolsep}{4pt}\renewcommand{\arraystretch}{1.12}\setlength{\tabcolsep}{3.4pt}\renewcommand{\arraystretch}{1.0}
\begin{tabular*}{\linewidth}{@{\extracolsep{\fill}}l*{9}{c}@{}}
\toprule
\multirow{2}{*}{Stratum} & \multirow{2}{*}{$N$}
 & \multicolumn{2}{c}{Median Rel. 2D\,$\downarrow$}
 & \multicolumn{2}{c}{Median Rel. 3D\,$\downarrow$}
 & \multicolumn{2}{c}{$S_{\mathrm{3D}}(0.2)$ (\%)\,$\uparrow$}
 & \multicolumn{2}{c}{Median Abs. 3D (m)\,$\downarrow$} \\
\cmidrule(lr){3-4}\cmidrule(lr){5-6}\cmidrule(lr){7-8}\cmidrule(l){9-10}
 & & MVGT & M2GTE & MVGT & M2GTE & MVGT & M2GTE & MVGT & M2GTE \\
\midrule
\multicolumn{10}{@{}l}{\textit{Seat}} \\
Driver & 6,000 & \textbf{0.029} & 0.037 & 0.675 & \textbf{0.265} & 17.95 & \textbf{42.18} & 4.285 & \textbf{3.106} \\
Front passenger & 4,600 & \textbf{0.024} & 0.045 & 0.546 & \textbf{0.219} & 25.91 & \textbf{47.63} & 8.417 & \textbf{7.756} \\
Rear left & 4,600 & 0.065 & \textbf{0.045} & 0.245 & \textbf{0.155} & 33.85 & \textbf{55.04} & \textbf{2.974} & 4.031 \\
Rear right & 4,600 & 0.046 & \textbf{0.036} & 0.248 & \textbf{0.144} & 32.46 & \textbf{59.28} & 5.571 & \textbf{5.034} \\
\midrule
\multicolumn{10}{@{}l}{\textit{Reference visibility}} \\
Complementary view only & 16,045 & \textbf{0.030} & 0.045 & 0.417 & \textbf{0.243} & 30.87 & \textbf{44.56} & 7.271 & \textbf{6.234} \\
No visible view & 3,755 & 0.111 & \textbf{0.025} & 0.554 & \textbf{0.078} & 9.75 & \textbf{75.42} & 0.854 & \textbf{0.095} \\
\midrule
\multicolumn{10}{@{}l}{\textit{Reference range (m)}} \\
$[0,5)$ & 5,635 & 0.063 & \textbf{0.022} & 1.164 & \textbf{0.076} & 5.52 & \textbf{71.68} & 1.050 & \textbf{0.079} \\
$[5,10)$ & 950 & \textbf{0.032} & 0.060 & 0.260 & \textbf{0.214} & 29.47 & \textbf{44.63} & 1.913 & \textbf{1.576} \\
$[10,20)$ & 2,474 & \textbf{0.038} & 0.048 & \textbf{0.161} & 0.173 & 51.90 & \textbf{53.11} & \textbf{2.260} & 2.507 \\
$[20,40)$ & 4,145 & \textbf{0.034} & 0.036 & 0.346 & \textbf{0.200} & 36.79 & \textbf{50.06} & 9.945 & \textbf{5.753} \\
$[40,\infty)$ & 6,596 & \textbf{0.035} & 0.054 & 0.357 & \textbf{0.342} & 29.09 & \textbf{32.28} & 22.028 & \textbf{19.339} \\
\midrule
\multicolumn{10}{@{}l}{\textit{Target semantic group}} \\
Traffic participants & 7,722 & \textbf{0.032} & 0.035 & 0.316 & \textbf{0.198} & 34.32 & \textbf{50.35} & 11.504 & \textbf{6.803} \\
Road \& surroundings & 6,532 & \textbf{0.039} & 0.066 & \textbf{0.282} & 0.344 & \textbf{36.56} & 31.98 & \textbf{11.053} & 11.295 \\
Occupants & 3,069 & 0.124 & \textbf{0.022} & 0.460 & \textbf{0.066} & 8.60 & \textbf{85.40} & 0.464 & \textbf{0.074} \\
Cabin components & 2,477 & \textbf{0.019} & \textbf{0.019} & 2.607 & \textbf{0.124} & 0.69 & \textbf{55.83} & 1.713 & \textbf{0.091} \\
\bottomrule\end{tabular*}
}
\end{table*}

\section{Real-Scene Cross-View Evaluation and Driving Transfer}\label{sec:real_data}

To demonstrate that both the M2GTE framework and M2Gaze training data transfer reliably beyond simulation, this section extends the real-scene experiments of main-paper Sections 5.4 and 5.5 with per-scene and full-population MVGT metrics, as well as multi-seed fine-tuning and balanced joint-training evaluations on LBW.

\subsection{Per-Scene and Full-Population Evaluation on MVGT}\label{sec:mvgt_breakdown}

\begin{table}[!t]
\centering
\caption{MVGT evaluation sample counts by scene. Entries report pairs / primary views, and Retained gives the fraction of GT-visible pairs in the common in-frame subset. Over 70\% of visible pairs support paired error evaluation, complemented by full-population scoring across all 1,917 visible pairs.}
\label{tab:mvgt_populations}
{\small\setlength{\tabcolsep}{3pt}\renewcommand{\arraystretch}{1.10}\setlength{\tabcolsep}{2.2pt}\begin{tabular*}{\columnwidth}{@{\extracolsep{\fill}}lcccc@{}}
\toprule
Scene & \shortstack{Common\\pairs / views} & \shortstack{GT-visible\\pairs / views} & \shortstack{Retained\\(\%)\,$\uparrow$} & \shortstack{All\\pairs / views} \\\midrule
Commons & 328/116 & 437/127 & 75.06 & 729/213 \\
Kitchen & 264/78 & 376/79 & 70.21 & 1,886/388 \\
Lab & 154/39 & 187/39 & 82.35 & 383/83 \\
Shop & 608/401 & 917/486 & 66.30 & 4,183/1,787 \\\midrule
Total & 1,354/634 & 1,917/731 & 70.63 & 7,181/2,471 \\\bottomrule
\end{tabular*}
}
\end{table}

\suppTable[!p]{tab:mvgt_scene_breakdown}{Per-scene and macro cross-view localization on MVGT. Dist. uses common in-frame pairs (Table~\ref{tab:mvgt_populations}). Success covers all GT-visible pairs, and in/out AP uses all Crossview pairs. Macro weights the four scenes equally. Bold and underline mark the best and second-best results within each scene or macro block. M2GTE achieves the lowest macro mean and median distance, outperforms MVGT-C at tight tolerances (0.05 and 0.10), and ties for the highest in/out AP.}{\fontsize{10}{11.5}\selectfont
\setlength{\extrarowheight}{1pt}
\renewcommand{\arraystretch}{1.12}
\begin{tabularx}{\linewidth}{ll*{6}{>{\centering\arraybackslash}X}}
\toprule
Scene & Method & \multicolumn{2}{c}{Common in-frame Dist.\,$\downarrow$}
& \multicolumn{3}{c}{Success@$\tau$ (\%)\,$\uparrow$} & In/out AP\,$\uparrow$ \\
\cmidrule(lr){3-4}\cmidrule(lr){5-7}
& & Mean & Med. & $0.05$ & $0.10$ & $0.20$ & \\
\midrule
\multirow{3}{*}{Commons} & MVGT-C & 0.213 & 0.192 & \textbf{11.65} & \underline{23.36} & \underline{53.14} & 0.8997\\
 & Ray & \underline{0.191} & \textbf{0.162} & 7.34 & 23.25 & 51.40 & \underline{0.9461}\\
 & M2GTE & \textbf{0.178} & \underline{0.163} & \underline{8.99} & \textbf{24.91} & \textbf{55.20} & \textbf{0.9520}\\
\midrule
\multirow{3}{*}{Kitchen} & MVGT-C & \textbf{0.157} & \textbf{0.142} & \underline{14.68} & \textbf{35.13} & \textbf{70.25} & \underline{0.9061}\\
 & Ray & \underline{0.177} & 0.155 & \textbf{15.44} & \underline{32.72} & 52.85 & 0.8943\\
 & M2GTE & 0.180 & \underline{0.154} & 9.24 & 24.30 & \underline{54.11} & \textbf{0.9147}\\
\midrule
\multirow{3}{*}{Lab} & MVGT-C & \underline{0.139} & 0.124 & 16.58 & 37.05 & \textbf{77.99} & 0.7882\\
 & Ray & 0.155 & \underline{0.122} & \underline{28.21} & \underline{49.23} & 67.05 & \textbf{0.8573}\\
 & M2GTE & \textbf{0.135} & \textbf{0.100} & \textbf{39.02} & \textbf{57.31} & \underline{70.98} & \underline{0.8094}\\
\midrule
\multirow{3}{*}{Shop} & MVGT-C & 0.213 & 0.183 & 6.58 & 24.71 & \underline{56.08} & \textbf{0.6772}\\
 & Ray & \textbf{0.152} & \textbf{0.121} & \underline{12.15} & \textbf{33.72} & \textbf{56.65} & 0.5760\\
 & M2GTE & \underline{0.156} & \underline{0.134} & \textbf{13.58} & \underline{31.34} & 55.56 & \underline{0.5976}\\
\midrule
\multirow{3}{*}{Macro} & MVGT-C & 0.180 & 0.160 & 12.38 & 30.06 & \textbf{64.36} & \underline{0.8178}\\
 & Ray & \underline{0.169} & \underline{0.140} & \underline{15.78} & \textbf{34.73} & 56.99 & \textbf{0.8184}\\
\rowcolor{oursrow}
 & M2GTE & \textbf{0.162} & \textbf{0.138} & \textbf{17.71} & \underline{34.47} & \underline{58.96} & \textbf{0.8184}\\
\bottomrule
\end{tabularx}
}

\begin{figure}[!htbp]
\centering
\includegraphics[width=\columnwidth]{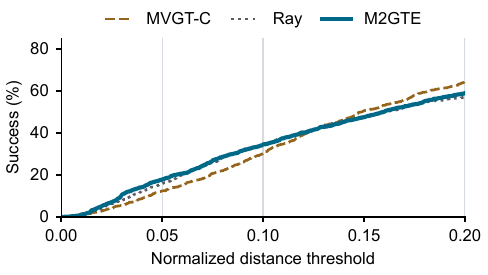}
\caption{Full-population MVGT localization success curve. Macro success over all 1,917 GT-visible pairs (731 primary views) up to threshold 0.20. M2GTE outperforms MVGT-C at 0.05 and 0.10. At 0.20, full 2D heatmap \mbox{coverage contributes to MVGT-C's higher success.}}
\label{fig:mvgt_success_curve}
\end{figure}

Following the leave-one-scene-out protocol of main-paper Section~\ref{sec:main-mvgt}, M2GTE trains for 30 epochs (batch size 1, learning rate $3 \times  10^{-4}$) on Multiview pairs from three scenes using the released triangulated targets and eye positions (2,292 events~\cite{Miao2025}), and evaluates on Crossview pairs of the held-out scene against Ray (UniGaze Joint first intersections) and the authors' Crossview-fine-tuned MVGT-C model. Main-paper Table~\ref{tab:mvgt} evaluates normalized $64 \times  64$ heatmap-peak distance (Dist.) on the 1,354 common in-frame pairs covering 70.6\% of all 1,917 GT-visible pairs (Table~\ref{tab:mvgt_populations}). Table~\ref{tab:mvgt_scene_breakdown} reports per-scene and macro-averaged success over all 1,917 GT-visible pairs and official primary-view in/out AP. Figure~\ref{fig:mvgt_success_curve} shows macro success across thresholds. Success uses unclipped normalized coordinates and counts unavailable or behind-camera outputs as failures. M2GTE computes its in-frame score by summing candidate probabilities over positive-depth in-frame projections. Distance, success, and projectability average pairs within each primary view, then primary views within each scene, and then weight the four scenes equally.

On the macro average, M2GTE achieves the lowest mean and median distance, ties Ray for the highest in/out AP, and outperforms MVGT-C at 0.05 and 0.10 (Table~\ref{tab:mvgt_scene_breakdown}, Figure~\ref{fig:mvgt_success_curve}). At 0.20, MVGT-C leads by 5.40 percentage points. Availability contributes to this difference: its native heatmap yields a pixel on every pair (100\% projectable), while M2GTE requires valid observer recovery and a projectable selected point. Occlusion can prevent observer recovery, giving a macro projectable rate of 94.5\% (88.7\% in Shop). Pairs where MVGT-C succeeds while M2GTE has no projectable output account for 2.46 percentage points of the lead under identical macro weighting.

Per-scene rankings vary under leave-one-scene-out training: Ray achieves higher success at 0.10 in Kitchen and lower distance in Shop. On the four-scene macro average, M2GTE improves over Ray in mean/median distance and success at 0.05/0.20, with closely matched success at 0.10.

\subsection{Driving Transfer and Radial--Tangential Error Decomposition on LBW}\label{sec:lbw_transfer}

Main-paper Table~\ref{tab:lbw} reports one FP32/TF32 run. Table~\ref{tab:lbw_seed_transfer} follows the mixed-precision three-seed protocol of Section~S3.3 (seeds 17, 29, 43). Driver folds, evaluation definitions, and frozen inputs are fixed across repetitions. All runs use three driver-disjoint folds (18 training and nine held-out drivers), frozen scene-surface inputs (Section~\ref{sec:geometry_adaptation}), and 44,455 evaluation events (44,295 with candidates). We compare M2Gaze Driver fine-tuning ($\mathrm L\!\to\!\mathrm D$) against LBW-only continuation ($\mathrm L\!\to\!\mathrm L$), and balanced joint training ($\mathrm{L{+}D}$) against matched $\mathrm{L{+}L}$. Joint batches pair 32 LBW samples with 32 M2Gaze Driver or additional LBW samples under the same initialization, update budget, and cosine schedule starting at $3\times10^{-4}$.

To diagnose where spatial improvements arise, let $v=y-o^{\mathrm{gt}}$, $\hat v=\hat y-o^{\mathrm{gt}}$, $r=\|v\|_2$, and $u=v/r$. In addition to Rel. 3D ($\|\hat y-y\|_2/r$) and Abs. 3D ($\|\hat y-y\|_2$), we decompose 3D displacement into normalized radial (range) and tangential (lateral) components:

\begin{equation}
e_{\rm rad}=\frac{|\|\hat v\|_2-r|}{r},\qquad
e_{\rm tan}=\frac{\|\hat v-(\hat v^\top u)u\|_2}{r}.
\label{eq:lbw_decomposition}
\end{equation}

\begin{table*}[!p]
\centering
\caption{Multi-seed LBW localization and M2Gaze Driver transfer with frozen scene-surface inputs. Learned rows pool the three held-out driver folds per seed and report mean $\pm$ sample SD over seeds 17, 29, and 43, extending single-run main-paper Table~\ref{tab:lbw}. $S_{\mathrm{3D}}(\tau)$ covers all 44,455 3D evaluation events, with the best and second-best learned means in bold and underlined (ranked before rounding). Parenthesized $(<0.001)$ entries denote SD bounds. Both fine-tuning ($\mathrm L\!\to\!\mathrm D$) and balanced joint training ($\mathrm{L{+}D}$) consistently improve 3D localization and distance accuracy over saturated LBW-only controls.}
\label{tab:lbw_seed_transfer}
{\small\setlength{\tabcolsep}{2.4pt}\renewcommand{\arraystretch}{1.18}
\setlength{\tabcolsep}{2.6pt}
\begin{tabularx}{\textwidth}{l*{8}{>{\centering\arraybackslash}X}}
\toprule
Method & Rel. 2D\,$\downarrow$ & Rel. 3D\,$\downarrow$ & Radial\,$\downarrow$ & Tangential\,$\downarrow$ & \shortstack{Abs. 3D\\(m)\,$\downarrow$} & Ang. ($^\circ$)\,$\downarrow$ & \shortstack{$S_{\mathrm{3D}}(0.2)$\\(\%)\,$\uparrow$} & \shortstack{$S_{\mathrm{3D}}(0.5)$\\(\%)\,$\uparrow$}\\
\midrule
\textcolor{black!55}{Oracle} & \textcolor{black!55}{0.100} & \textcolor{black!55}{0.119} & \textcolor{black!55}{0.052} & \textcolor{black!55}{0.094} & \textcolor{black!55}{1.312} & \textcolor{black!55}{5.290} & \textcolor{black!55}{90.38} & \textcolor{black!55}{98.55}\\
\midrule
MinAng & 0.088 & 3.376 & 3.358 & 0.494 & 37.415 & 6.019 & 4.48 & 15.32\\
\midrule
$\mathrm L$ (30 epochs) & \meanSDlimit{0.129}{0.001} & \meanSD{0.399}{0.005} & \meanSD{0.358}{0.005} & \meanSD{0.129}{0.001} & \meanSD{4.389}{0.036} & \meanSD{7.743}{0.030} & \meanSD{27.40}{0.21} & \meanSD{77.32}{0.69}\\
\addlinespace[3pt]
$\mathrm L\!\to\!\mathrm L$ & \meanSDlimit{0.129}{0.001} & \meanSD{0.399}{0.005} & \meanSD{0.358}{0.005} & \meanSD{0.129}{0.001} & \meanSD{4.391}{0.038} & \meanSD{7.746}{0.024} & \meanSD{27.40}{0.24} & \meanSD{77.32}{0.78}\\
\addlinespace[3pt]
$\mathrm L\!\to\!\mathrm L$ ($3\times10^{-5}$) & \meanSDlimit{0.129}{0.001} & \meanSD{0.400}{0.005} & \meanSD{0.359}{0.005} & \meanSD{0.129}{0.001} & \meanSD{4.400}{0.040} & \meanSD{7.754}{0.025} & \meanSD{27.35}{0.19} & \meanSD{77.18}{0.80}\\
\addlinespace[3pt]
$\mathrm{L{+}L}$ (matched) & \meanSDlimit{0.129}{0.001} & \meanSD{0.405}{0.005} & \meanSD{0.364}{0.005} & \meanSD{0.130}{0.002} & \meanSD{4.421}{0.034} & \meanSD{7.756}{0.012} & \meanSD{27.19}{0.16} & \meanSD{76.89}{0.47}\\
\midrule
\rowcolor{oursrow}
$\mathrm{L{+}D}$ (1:1) & \meanSD{\underline{0.127}}{0.001} & \meanSD{\textbf{0.388}}{0.004} & \meanSD{\textbf{0.347}}{0.004} & \meanSD{\underline{0.127}}{0.001} & \meanSD{\textbf{4.283}}{0.017} & \meanSD{\underline{7.648}}{0.017} & \meanSD{\underline{28.15}}{0.35} & \meanSD{\textbf{78.96}}{0.39}\\
\addlinespace[3pt]
\rowcolor{oursrow}
$\mathrm L\!\to\!\mathrm D$ & \meanSD{\textbf{0.097}}{0.003} & \meanSD{\underline{0.388}}{0.005} & \meanSD{\underline{0.356}}{0.005} & \meanSD{\textbf{0.113}}{0.002} & \meanSD{\underline{4.295}}{0.037} & \meanSD{\textbf{6.420}}{0.102} & \meanSD{\textbf{29.66}}{0.41} & \meanSD{\underline{77.72}}{0.77}\\
\bottomrule
\end{tabularx}
}
\end{table*}

Table~\ref{tab:lbw_seed_transfer} reveals complementary direction and range gains under Eq.~\eqref{eq:lbw_decomposition}. Fine-tuning ($\mathrm L\!\to\!\mathrm D$) primarily reduces tangential, angular, and 2D errors, achieving the highest learned-model $S_{\mathrm{3D}}(0.2)$ with little radial change. Balanced $\mathrm{L{+}D}$ retains stereo-derived LBW supervision while adding M2Gaze Driver examples. It reduces radial error and achieves the lowest learned-model absolute 3D error and highest $S_{\mathrm{3D}}(0.5)$, also improving over the initial 30-epoch $\mathrm L$ baseline. Against matched $\mathrm{L{+}L}$, paired Rel.~3D and Abs.~3D reductions are $0.0168\pm0.0034$ and $0.138\pm0.017$\,m, with lower Rel.~3D for 26 of 27 drivers after averaging seeds.

LBW-only continuation saturates under both tested rates. Increasing the rate from $3\times10^{-6}$ to $3\times10^{-5}$ across 2,820 cosine updates changes 7.84--9.06\% and 19.99--20.57\% of held-out selections, respectively, while Rel.~3D stays near the epoch-30 baseline. These controls support the contribution of M2Gaze supervision beyond a step-size change. On identical candidates, MinAng achieves lower 2D and angular errors than learned selectors but large radial and meter-level 3D errors, reinforcing joint 2D/3D evaluation.

\section{Complementary-View Appearance and Evaluation-View Controls}\label{sec:input_controls}

Two foundational design choices underpin M2Gaze: capturing synchronized complementary cameras spanning cabin and road views, and evaluating predictions jointly in 2D and metric 3D rather than relying on 2D projection alone. This section directly tests both pillars through tightly controlled ablations that keep candidate geometry and predictions fixed.

\subsection{Contribution of Complementary-View Appearance}\label{sec:complementary_features}

{\setlength{\intextsep}{3pt}
\begin{figure}[!htbp]
\captionsetup{skip=4pt}
\centering
\includegraphics[width=\columnwidth]{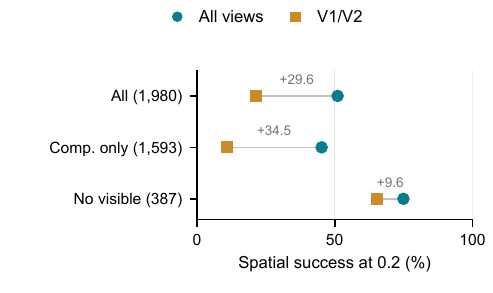}
\caption{Complementary-view appearance on matched candidates. Markers show spatial success at relative error 0.2 with descriptors from all views or from V1/V2 only. Candidate points, geometry, gaze, and selector weights \mbox{are fixed. Parentheses give event counts.}}
\label{fig:camera_appearance_visual}
\end{figure}}

Because 81.04\% of M2Gaze references are visible only in complementary views (Figure~\ref{fig:qualitative_visibility}), we compare frozen DINOv3 descriptor pooling from all ten views with pooling from V1/V2 alone on a 1,980-event subset (Figure~\ref{fig:camera_appearance_visual}). Candidate points, eye-centered geometry, gaze cues, and selector weights are fixed, with 1,978 valid outputs per condition. Missing descriptors are set to zero.

All-view pooling raises spatial success at 0.2 by 29.6 percentage points (95\% capture-resampling CI [26.5, 32.6], Figure~\ref{fig:camera_appearance_visual}). Gains are 34.5 points [31.4, 37.7] on the 1,593 complementary-view-only references and 9.6 points [3.0, 16.1] on references with no unobstructed view. Holding candidates fixed isolates the contribution of synchronized complementary cabin and exterior \mbox{appearance to cross-view 3D localization.}

\subsection{Viewpoint Sensitivity of 2D vs. 3D Evaluation}\label{sec:eval_view_sensitivity}

To test whether 2D evaluation rankings depend on the choice of projection camera, we hold the exact same 3D predictions from depth-lifted MVGT and M2GTE fixed and reproject them onto three reference-view populations: the single fixed evaluation view (main-paper Table~\ref{tab:main}), all in-frame reference views, and visually unobstructed views only. Within each population, 2D and 3D metrics share the identical event set (16,294, 16,964, and 14,267 events, respectively).

\begin{figure}[!htbp]
\centering
\includegraphics[width=\columnwidth]{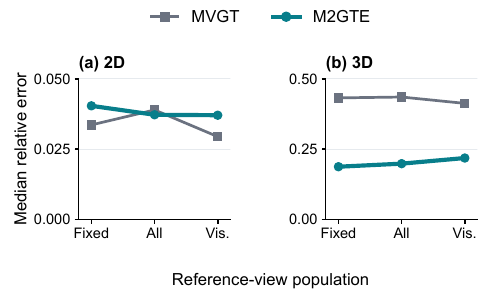}
\caption{Reprojection sensitivity across reference-view populations. Median relative errors in (a) 2D and (b) 3D for the same depth-lifted MVGT and M2GTE predictions evaluated on shared Fixed (16,294), All in-frame (16,964), and Visible-only (14,267) sets. Switching projection views reverses the 2D ranking, whereas 3D evaluation preserves a consistent advantage for M2GTE.}
\label{fig:reprojection_visual}
\end{figure}

Figure~\ref{fig:reprojection_visual} shows that switching from the fixed view to all in-frame reference views reverses the median 2D ranking for the same underlying 3D predictions. Median 3D error preserves a consistent advantage for M2GTE across all three populations. Across all eligible in-frame-reference event--view pairs, M2GTE achieves 82.2\% projection success at 0.10 versus 73.5\% for depth-lifted MVGT, counting missing or out-of-frame outputs as failures. These controls support M2Gaze's joint 2D/3D evaluation protocol.

\section{CabinSI Gaze-Assisted Disambiguation}\label{sec:cabinsi_details}
Main-paper Figure~\ref{fig:cabinsi} presents a qualitative case study of zero-shot referring disambiguation in real multi-occupant cabins using frozen M2GTE trained solely on M2Gaze. CabinSI~\cite{Qu2026CabinSI} annotates referred objects and spatial relations for spatial reasoning, rather than 3D gaze ground truth. Its timestamped utterance--video alignment does not establish that the occupant fixates the referent at the selected frame. These annotations do not support full-dataset quantitative 3D gaze evaluation, which we conduct on MVGT and LBW (Section~\ref{sec:real_data}). We examine four cases with multiple spatially separated road objects matching the same description, using annotated referents to illustrate gaze-assisted box selection.

\noindent\textbf{Gaze prediction.}
We apply frozen M2GTE, trained on M2Gaze, to predict the front passenger's 3D gaze target. We average candidate probabilities across the three epoch-30 identity-fold selectors and project the highest-scoring point into the exterior view. Static landmark tracks and vehicle motion align the cabin and exterior cameras.

\begingroup
\clubpenalties 3 10000 10000 0
\noindent\textbf{Box selection.}
Both conditions rank the same ten boxes, shortlisted from category-guided Grounding DINO detections~\cite{Liu2023GroundingDINO} in exterior views. Frozen Qwen3.5-4B (Q4\_K\_M)~\cite{Qwen2026Qwen35} selects this semantic shortlist and supplies its scores $s_i$. For each box, the gaze-assisted score takes the form
\[
\tilde{s}_i=s_i+\lambda\,\exp\!\left(-\frac{d_i^2}{2\sigma^2}\right),\qquad \sigma=0.05,
\]
where $d_i$ is the point-to-box distance in width- and height-normalized image coordinates. Boxes without a valid projection receive zero gaze affinity. Main-paper Figure~\ref{fig:cabinsi} gates the gaze weight by semantic ambiguity and changes the selection only to a semantically plausible box near a valid gaze projection. On the four displayed cases, ranking the ten boxes directly by $\tilde{s}_i$ with $\lambda=20$ yields the same selections.
\par
\endgroup

\begin{table}[!t]
\centering
\caption{Stage-wise runtime and peak GPU allocation of M2GTE. Mean wall times use 9 initial and 27 subsequent synchronized ten-view ($1920\times1080$) frames after warm-up, with models loaded and stage inputs available. Memory is peak PyTorch allocation per stage, including resident stage weights. Serial estimates sum the stage means. The learned selector accounts for 0.25\% (10\,ms) of the per-frame estimate. Front-end perception and geometry account for the remainder.}
\label{tab:m2gte_runtime}
{\small\setlength{\tabcolsep}{5pt}\renewcommand{\arraystretch}{1.10}
\begin{tabularx}{\linewidth}{@{}>{\raggedright\arraybackslash}Xcc@{}}
\toprule
Stage & Time (s) & GPU (GiB) \\
\midrule
\multicolumn{3}{@{}p{\linewidth}@{}}{\textit{One-time static cabin initialization (per sequence)}} \\
Person exclusion (SAM2) & 0.560 & 0.55 \\
Plane sweeping and LoFTR & 2.649 & 0.96 \\
Depth fit and cabin mesh/index build & 3.173 & -- \\
\textit{Initialization subtotal} & \textit{6.382} & -- \\
\midrule
\multicolumn{3}{@{}p{\linewidth}@{}}{\textit{Per synchronized ten-view frame: front end and geometry}} \\
Face and gaze front end & 0.384 & 1.62 \\
Cabin masks (S3FD and SAM2) & 1.283 & 0.71 \\
MoGe-3 depth (10 views) & 0.477 & 4.79 \\
Parallel SIFT depth calibration & 0.403 & 0.28 \\
DINOv3 image features (10 views) & 0.049 & 0.22 \\
CPU surfaces, first hits, \& pooling & 1.355 & -- \\
\textit{Front-end \& geometry subtotal} & \textit{3.951} & -- \\
\midrule
\multicolumn{3}{@{}p{\linewidth}@{}}{\textit{Per synchronized ten-view frame: learned selector (all occupants)}} \\
\rowcolor{oursrow}
\textbf{M2GTE Transformer selector (0.25\%)} & \textbf{0.010} & \textbf{0.15} \\
\midrule
Per-frame serial estimate & 3.961 & -- \\
\bottomrule
\end{tabularx}
}
\end{table}

\section{Computational Cost of M2GTE}\label{sec:m2gte_runtime}

Table~\ref{tab:m2gte_runtime} reports stage-wise wall times and peak GPU allocation for the ten-view M2GTE pipeline with $1920\times1080$ source images. Measurements use one RTX 4090 GPU and a Xeon Silver 4314 CPU. The learned Transformer selector evaluates all inferred occupants jointly in one batch, averaging 10\,ms per frame with 0.15\,GiB peak GPU allocation. It accounts for 0.25\% of the 3.961\,s per-frame serial estimate.

\paragraph{Shared computation across frames and occupants.}
The 6.382\,s static cabin mesh and query index are built once per sequence and reused across subsequent frames. Within each synchronized frame, cabin masks, depth maps, DINOv3 descriptors, and scene surfaces are shared across occupants. First-hit ray queries and feature pooling execute per occupant. Depth calibration overlaps 16-worker CPU SIFT extraction with GPU INT8 matching and batched two-view triangulation (0.403\,s).

\paragraph{Runtime breakdown and modular deployment.}
Cabin masking (1.283\,s) and CPU surface construction, first-hit queries, and pooling (1.355\,s) account for 66.6\% of the serial per-frame estimate. The 10\,ms selector interfaces with upstream perception through metric candidates. Deployment-oriented implementations can run independent perception streams concurrently, replace MoGe-3 and SIFT calibration with onboard stereo or \mbox{LiDAR} depth, and substitute lightweight cabin segmentation for SAM2. Ray--surface queries can use GPU-parallel BVH kernels while retaining the candidate interface and selector.

\phantomsection
\pdfbookmark[1]{Scope, Limitations, and Ethics}{supp-scope}
\section*{Scope, Limitations, and Ethics}
Synthetic occupants protect passenger biometric privacy and avoid road-capture risks. The benchmark covers one virtual city and cabin with synchronized frozen frames. Extensions include diverse interiors and continuous gaze, with consent and privacy safeguards for real-occupant studies.


\begin{thebibliography}{53}
\providecommand{\natexlab}[1]{#1}
\providecommand{\url}[1]{\texttt{#1}}
\expandafter\ifx\csname urlstyle\endcsname\relax
  \providecommand{\doi}[1]{doi: #1}\else
  \providecommand{\doi}{doi: \begingroup \urlstyle{rm}\Url}\fi

\bibitem[Ba et~al.(2016)Ba, Kiros, and Hinton]{Ba2016LN}
Jimmy~Lei Ba, Jamie~Ryan Kiros, and Geoffrey~E. Hinton.
\newblock Layer normalization.
\newblock \emph{arXiv preprint arXiv:1607.06450}, 2016.

\bibitem[Bao et~al.(2022)Bao, Liu, and Yu]{Bao2022ESCNet}
Jun Bao, Buyu Liu, and Jun Yu.
\newblock {ESCNet}: Gaze target detection with the understanding of {3D} scenes.
\newblock In \emph{Proceedings of the IEEE/CVF Conference on Computer Vision and Pattern Recognition (CVPR)}, pages 14126--14135, 2022.

\bibitem[Bao et~al.(2025)Bao, Wang, and Lu]{Bao2025}
Yiwei Bao, Zhiming Wang, and Feng Lu.
\newblock {GazeGene}: Large-scale synthetic gaze dataset with {3D} eyeball annotations.
\newblock In \emph{Proceedings of the IEEE/CVF Conference on Computer Vision and Pattern Recognition (CVPR)}, pages 18749--18759, 2025.

\bibitem[Bulat and Tzimiropoulos(2017)]{Bulat2017FAN}
Adrian Bulat and Georgios Tzimiropoulos.
\newblock How far are we from solving the {2D} \& {3D} face alignment problem? ({And} a dataset of 230,000 {3D} facial landmarks).
\newblock In \emph{Proceedings of the IEEE International Conference on Computer Vision (ICCV)}, pages 1021--1030, 2017.

\bibitem[Burges et~al.(2005)Burges, Shaked, Renshaw, Lazier, Deeds, Hamilton, and Hullender]{Burges2005RankNet}
Chris Burges, Tal Shaked, Erin Renshaw, Ari Lazier, Matt Deeds, Nicole Hamilton, and Greg Hullender.
\newblock Learning to rank using gradient descent.
\newblock In \emph{Proceedings of the 22nd International Conference on Machine Learning}, pages 89--96, 2005.

\bibitem[Cai et~al.(2026)Cai, Sun, and Lu]{Cai2026}
Zhuojiang Cai, Zhenghui Sun, and Feng Lu.
\newblock {GazeOnce360}: Fisheye-based 360$^{\circ}$ multi-person gaze estimation with global-local feature fusion.
\newblock In \emph{Proceedings of the IEEE/CVF Conference on Computer Vision and Pattern Recognition (CVPR)}, pages 12312--12321, 2026.

\bibitem[Chen et~al.(2026)Chen, Srivastav, and Padoy]{Chen2026SelfMVGTE}
Keqi Chen, Vinkle Srivastav, and Nicolas Padoy.
\newblock Self-supervised multi-view {3D} gaze target estimation via probabilistic ray marching.
\newblock \emph{arXiv preprint arXiv:2609.07415}, 2026.

\bibitem[Cheng and Lu(2022)]{Cheng2022GazeTR}
Yihua Cheng and Feng Lu.
\newblock Gaze estimation using transformer.
\newblock In \emph{2022 26th International Conference on Pattern Recognition (ICPR)}, pages 3341--3347, 2022.

\bibitem[Cheng et~al.(2024)Cheng, Zhu, Wang, Hao, Liu, Cheng, Wang, and Chang]{Cheng2024}
Yihua Cheng, Yaning Zhu, Zongji Wang, Hongquan Hao, Yongwei Liu, Shiqing Cheng, Xi Wang, and Hyung~Jin Chang.
\newblock What do you see in vehicle? {Comprehensive} vision solution for in-vehicle gaze estimation.
\newblock In \emph{Proceedings of the IEEE/CVF Conference on Computer Vision and Pattern Recognition (CVPR)}, pages 1556--1565, 2024.

\bibitem[Collins(1996)]{Collins1996SpaceSweep}
Robert~T. Collins.
\newblock A space-sweep approach to true multi-image matching.
\newblock In \emph{Proceedings CVPR IEEE Computer Society Conference on Computer Vision and Pattern Recognition}, pages 358--363. IEEE, 1996.

\bibitem[{Epic Games}(n.d{\natexlab{a}})]{EpicCitySample}
{Epic Games}.
\newblock {City Sample}.
\newblock \url{https://dev.epicgames.com/documentation/en-us/unreal-engine/city-sample-project-unreal-engine-demonstration}, n.d{\natexlab{a}}.
\newblock Accessed November 17, 2026.

\bibitem[{Epic Games}(n.d{\natexlab{b}})]{EpicMetaHuman}
{Epic Games}.
\newblock {MetaHuman} documentation.
\newblock \url{https://dev.epicgames.com/documentation/en-us/metahuman/metahuman-documentation}, n.d{\natexlab{b}}.
\newblock Accessed November 17, 2026.

\bibitem[{Epic Games}(n.d{\natexlab{c}})]{EpicUnreal58}
{Epic Games}.
\newblock {Unreal Engine 5.8} documentation.
\newblock \url{https://dev.epicgames.com/documentation/en-us/unreal-engine/unreal-engine-5-8-documentation?application_version=5.8}, n.d{\natexlab{c}}.
\newblock Accessed November 17, 2026.

\bibitem[Fang et~al.(2019)Fang, Yan, Qiao, Xue, Wang, and Li]{Fang2019}
Jianwu Fang, Dingxin Yan, Jiahuan Qiao, Jianru Xue, He Wang, and Sen Li.
\newblock {DADA-2000}: Can driving accident be predicted by driver attention? {Analyzed} by a benchmark.
\newblock In \emph{2019 IEEE Intelligent Transportation Systems Conference (ITSC)}, pages 4303--4309, 2019.

\bibitem[Govil et~al.(2026)Govil, Stricker, and Rambach]{Govil2026DriverGaze360}
Shreedhar Govil, Didier Stricker, and Jason Rambach.
\newblock {DriverGaze360}: Omnidirectional driver attention with object-level guidance.
\newblock In \emph{Proceedings of the IEEE/CVF Conference on Computer Vision and Pattern Recognition (CVPR)}, pages 39786--39795, 2026.

\bibitem[Hartley and Zisserman(2004)]{Hartley2004}
Richard Hartley and Andrew Zisserman.
\newblock \emph{Multiple View Geometry in Computer Vision}.
\newblock Cambridge University Press, 2nd edition, 2004.

\bibitem[Hendrycks and Gimpel(2023)]{Hendrycks2016GELU}
Dan Hendrycks and Kevin Gimpel.
\newblock Gaussian error linear units ({GELUs}).
\newblock \emph{arXiv preprint arXiv:1606.08415}, 2023.

\bibitem[Hu et~al.(2023)Hu, Yang, Zhai, Yang, Zhou, and Liu]{Hu2023GFIE}
Zhengxi Hu, Yuxue Yang, Xiaolin Zhai, Dingye Yang, Bohan Zhou, and Jingtai Liu.
\newblock {GFIE}: A dataset and baseline for gaze-following from {2D} to {3D} in indoor environments.
\newblock In \emph{Proceedings of the IEEE/CVF Conference on Computer Vision and Pattern Recognition (CVPR)}, pages 8907--8916, 2023.

\bibitem[Kasahara et~al.(2022)Kasahara, Stent, and Park]{Kasahara2022}
Isaac Kasahara, Simon Stent, and Hyun~Soo Park.
\newblock Look both ways: Self-supervising driver gaze estimation and road scene saliency.
\newblock In \emph{Computer Vision -- ECCV 2022}, pages 126--142, 2022.

\bibitem[Kellnhofer et~al.(2019)Kellnhofer, Recasens, Stent, Matusik, and Torralba]{Kellnhofer2019}
Petr Kellnhofer, Adria Recasens, Simon Stent, Wojciech Matusik, and Antonio Torralba.
\newblock {Gaze360}: Physically unconstrained gaze estimation in the wild.
\newblock In \emph{Proceedings of the IEEE/CVF International Conference on Computer Vision (ICCV)}, pages 6912--6921, 2019.

\bibitem[Kong et~al.(2026)Kong, Li, Wang, Xu, Yao, Xiang, and Yang]{Kong2026MoGe3}
Lingyu Kong, Ruicheng Li, Ruicheng Wang, Sicheng Xu, Chengtang Yao, Jianfeng Xiang, and Jiaolong Yang.
\newblock {MoGe-3}: Fine-detail monocular geometry estimation with self-guided sparse volumetric refinement.
\newblock In \emph{Advances in Neural Information Processing Systems}, 2026.
\newblock Accepted, forthcoming.

\bibitem[Krafka et~al.(2016)Krafka, Khosla, Kellnhofer, Kannan, Bhandarkar, Matusik, and Torralba]{Krafka2016}
Kyle Krafka, Aditya Khosla, Petr Kellnhofer, Harini Kannan, Suchendra Bhandarkar, Wojciech Matusik, and Antonio Torralba.
\newblock Eye tracking for everyone.
\newblock In \emph{Proceedings of the IEEE Conference on Computer Vision and Pattern Recognition (CVPR)}, pages 2176--2184, 2016.

\bibitem[Lian et~al.(2019)Lian, Yu, and Gao]{Lian2018}
Dongze Lian, Zehao Yu, and Shenghua Gao.
\newblock Believe it or not, we know what you are looking at!
\newblock In \emph{Computer Vision -- ACCV 2018}, pages 35--50, 2019.

\bibitem[Lipson et~al.(2021)Lipson, Teed, and Deng]{Lipson2021RAFTStereo}
Lahav Lipson, Zachary Teed, and Jia Deng.
\newblock {RAFT-Stereo}: Multilevel recurrent field transforms for stereo matching.
\newblock In \emph{2021 International Conference on 3D Vision (3DV)}, pages 218--227. IEEE, 2021.

\bibitem[Liu et~al.(2025)Liu, Zeng, Ren, Li, Zhang, Yang, Jiang, Li, Yang, Su, Zhu, and Zhang]{Liu2023GroundingDINO}
Shilong Liu, Zhaoyang Zeng, Tianhe Ren, Feng Li, Hao Zhang, Jie Yang, Qing Jiang, Chunyuan Li, Jianwei Yang, Hang Su, Jun Zhu, and Lei Zhang.
\newblock Grounding {DINO}: Marrying {DINO} with grounded pre-training for open-set object detection.
\newblock In \emph{Computer Vision -- ECCV 2024}, pages 38--55. Springer Nature Switzerland, 2025.

\bibitem[Loshchilov and Hutter(2019)]{Loshchilov2019AdamW}
Ilya Loshchilov and Frank Hutter.
\newblock Decoupled weight decay regularization.
\newblock In \emph{International Conference on Learning Representations}, 2019.

\bibitem[Lowe(2004)]{Lowe2004}
David~G. Lowe.
\newblock Distinctive image features from scale-invariant keypoints.
\newblock \emph{International Journal of Computer Vision}, 60\penalty0 (2):\penalty0 91--110, 2004.

\bibitem[Miao et~al.(2025)Miao, Golani, Xu, Dutta, Hoai, and Samaras]{Miao2025}
Qiaomu Miao, Vivek~Raju Golani, Jingyi Xu, Progga~Paromita Dutta, Minh Hoai, and Dimitris Samaras.
\newblock Multi-view gaze target estimation.
\newblock In \emph{Proceedings of the IEEE/CVF International Conference on Computer Vision (ICCV)}, pages 5371--5381, 2025.

\bibitem[Palazzi et~al.(2019)Palazzi, Abati, Calderara, Solera, and Cucchiara]{Palazzi2019}
Andrea Palazzi, Davide Abati, Simone Calderara, Francesco Solera, and Rita Cucchiara.
\newblock Predicting the driver's focus of attention: The {DR(eye)VE} project.
\newblock \emph{IEEE Transactions on Pattern Analysis and Machine Intelligence}, 41\penalty0 (7):\penalty0 1720--1733, 2019.

\bibitem[Qin et~al.(2026)Qin, Zhang, and Sugano]{Qin2026UniGaze}
Jiawei Qin, Xucong Zhang, and Yusuke Sugano.
\newblock {UniGaze}: Towards universal gaze estimation via large-scale pre-training.
\newblock In \emph{Proceedings of the IEEE/CVF Winter Conference on Applications of Computer Vision (WACV)}, pages 5809--5820, 2026.

\bibitem[Qu et~al.(2026)Qu, Hu, Ma, Lei, Gao, Ding, Zhao, Wu, and Wei]{Qu2026CabinSI}
Mengxue Qu, Hengrui Hu, Mingming Ma, Ming Lei, Jie Gao, Henghui Ding, Yao Zhao, Kenn Wu, and Yunchao Wei.
\newblock {CabinSI}: Omni-cabin spatial reasoning through explicit visual cognitive maps.
\newblock In \emph{Computer Vision -- ECCV 2026}, pages 76--94, 2026.

\bibitem[{Qwen Team}(2026)]{Qwen2026Qwen35}
{Qwen Team}.
\newblock {Qwen3.5}: Towards native multimodal agents.
\newblock \url{https://qwen.ai/blog?id=qwen3.5}, 2026.

\bibitem[Ravi et~al.(2025)Ravi, Gabeur, Hu, Hu, Ryali, Ma, Khedr, R{\"a}dle, Rolland, Gustafson, Mintun, Pan, Alwala, Carion, Wu, Girshick, Doll{\'a}r, and Feichtenhofer]{Ravi2024SAM2}
Nikhila Ravi, Valentin Gabeur, Yuan-Ting Hu, Ronghang Hu, Chaitanya Ryali, Tengyu Ma, Haitham Khedr, Roman R{\"a}dle, Chloe Rolland, Laura Gustafson, Eric Mintun, Junting Pan, Kalyan~Vasudev Alwala, Nicolas Carion, Chao-Yuan Wu, Ross Girshick, Piotr Doll{\'a}r, and Christoph Feichtenhofer.
\newblock {SAM 2}: Segment anything in images and videos.
\newblock In \emph{International Conference on Learning Representations}, pages 28085--28128, 2025.

\bibitem[Recasens et~al.(2015)Recasens, Khosla, Vondrick, and Torralba]{Recasens2015}
Adri{\`a} Recasens, Aditya Khosla, Carl Vondrick, and Antonio Torralba.
\newblock Where are they looking?
\newblock In \emph{Advances in Neural Information Processing Systems}, pages 199--207, 2015.

\bibitem[Ryan et~al.(2025)Ryan, Bati, Lee, Bolya, Hoffman, and Rehg]{Ryan2025}
Fiona Ryan, Ajay Bati, Sangmin Lee, Daniel Bolya, Judy Hoffman, and James~M. Rehg.
\newblock {Gaze-LLE}: Gaze target estimation via large-scale learned encoders.
\newblock In \emph{Proceedings of the IEEE/CVF Conference on Computer Vision and Pattern Recognition (CVPR)}, pages 28874--28884, 2025.

\bibitem[Schramm et~al.(2025)Schramm, Fedrizzi, Sasalovici, Freiwald, and Schwanecke]{Schramm2025AugmentedJourneys}
Robin~Connor Schramm, Ginevra Fedrizzi, Markus Sasalovici, Jann~Philipp Freiwald, and Ulrich Schwanecke.
\newblock Augmented journeys: Interactive points of interest for in-car augmented reality.
\newblock In \emph{Proceedings of the 2025 CHI Conference on Human Factors in Computing Systems}, pages 1--19, 2025.

\bibitem[Sharma et~al.(2026)Sharma, Pande, and Chakraborty]{Sharma2026TransGaze}
Pavan~Kumar Sharma, Ayush Pande, and Pranamesh Chakraborty.
\newblock {TransGaze-Object}: Transformer based driver gaze object prediction framework in real driving.
\newblock \emph{arXiv preprint arXiv:2609.10139}, 2026.

\bibitem[Sim{\'e}oni et~al.(2026)Sim{\'e}oni, Vo, Seitzer, Baldassarre, Oquab, Jose, Khalidov, Szafraniec, Yi, Ramamonjisoa, Massa, Haziza, Wehrstedt, Wang, Darcet, Moutakanni, Sentana, Roberts, Vedaldi, Tolan, Brandt, Couprie, Mairal, Jegou, Labatut, and Bojanowski]{Simeoni2025DINOv3}
Oriane Sim{\'e}oni, Huy~V. Vo, Maximilian Seitzer, Federico Baldassarre, Maxime Oquab, Cijo Jose, Vasil Khalidov, Marc Szafraniec, Seung~Eun Yi, Michael Ramamonjisoa, Francisco Massa, Daniel Haziza, Luca Wehrstedt, Jianyuan Wang, Timoth{\'e}e Darcet, Th{\'e}o Moutakanni, Leonel Sentana, Claire Roberts, Andrea Vedaldi, Jamie Tolan, John Brandt, Camille Couprie, Julien Mairal, Herve Jegou, Patrick Labatut, and Piotr Bojanowski.
\newblock {DINOv3}.
\newblock \emph{Transactions on Machine Learning Research}, 2026.

\bibitem[Sun et~al.(2021)Sun, Shen, Wang, Bao, and Zhou]{Sun2021LoFTR}
Jiaming Sun, Zehong Shen, Yuang Wang, Hujun Bao, and Xiaowei Zhou.
\newblock {LoFTR}: Detector-free local feature matching with transformers.
\newblock In \emph{Proceedings of the IEEE/CVF Conference on Computer Vision and Pattern Recognition (CVPR)}, pages 8922--8931, 2021.

\bibitem[Tafasca et~al.(2024)Tafasca, Gupta, Bros, and Odobez]{Tafasca2024Semantic}
Samy Tafasca, Anshul Gupta, Victor Bros, and Jean-Marc Odobez.
\newblock Toward semantic gaze target detection.
\newblock In \emph{Advances in Neural Information Processing Systems}, pages 121422--121448, 2024.

\bibitem[Vaswani et~al.(2017)Vaswani, Shazeer, Parmar, Uszkoreit, Jones, Gomez, Kaiser, and Polosukhin]{Vaswani2017}
Ashish Vaswani, Noam Shazeer, Niki Parmar, Jakob Uszkoreit, Llion Jones, Aidan~N. Gomez, {\L}ukasz Kaiser, and Illia Polosukhin.
\newblock Attention is all you need.
\newblock In \emph{Advances in Neural Information Processing Systems}, pages 5998--6008, 2017.

\bibitem[Ververas et~al.(2025)Ververas, Gkagkos, Deng, Doukas, Guo, and Zafeiriou]{Ververas2024}
Evangelos Ververas, Polydefkis Gkagkos, Jiankang Deng, Michail~Christos Doukas, Jia Guo, and Stefanos Zafeiriou.
\newblock {3DGazeNet}: Generalizing {3D} gaze estimation with weak-supervision from synthetic views.
\newblock In \emph{Computer Vision -- ECCV 2024}, pages 387--404. Springer Nature Switzerland, 2025.

\bibitem[Vuillecard and Odobez(2025)]{Vuillecard2025}
Pierre Vuillecard and Jean-Marc Odobez.
\newblock Enhancing {3D} gaze estimation in the wild using weak supervision with gaze following labels.
\newblock In \emph{Proceedings of the IEEE/CVF Conference on Computer Vision and Pattern Recognition (CVPR)}, pages 13508--13518, 2025.

\bibitem[Wang et~al.(2022)Wang, Hu, Li, Chen, and Zhang]{Wang2022GaTector}
Binglu Wang, Tao Hu, Baoshan Li, Xiaojuan Chen, and Zhijie Zhang.
\newblock {GaTector}: A unified framework for gaze object prediction.
\newblock In \emph{Proceedings of the IEEE/CVF Conference on Computer Vision and Pattern Recognition (CVPR)}, pages 19588--19597, 2022.

\bibitem[Wood et~al.(2015)Wood, Baltrusaitis, Zhang, Sugano, Robinson, and Bulling]{Wood2015}
Erroll Wood, Tadas Baltrusaitis, Xucong Zhang, Yusuke Sugano, Peter Robinson, and Andreas Bulling.
\newblock Rendering of eyes for eye-shape registration and gaze estimation.
\newblock In \emph{Proceedings of the IEEE International Conference on Computer Vision (ICCV)}, pages 3756--3764, 2015.

\bibitem[Wood et~al.(2016)Wood, Baltru{\v{s}}aitis, Morency, Robinson, and Bulling]{Wood2016}
Erroll Wood, Tadas Baltru{\v{s}}aitis, Louis-Philippe Morency, Peter Robinson, and Andreas Bulling.
\newblock Learning an appearance-based gaze estimator from one million synthesised images.
\newblock In \emph{Proceedings of the Ninth Biennial ACM Symposium on Eye Tracking Research \& Applications}, pages 131--138, 2016.

\bibitem[Xia et~al.(2019)Xia, Zhang, Kim, Nakayama, Zipser, and Whitney]{Xia2018}
Ye Xia, Danqing Zhang, Jinkyu Kim, Ken Nakayama, Karl Zipser, and David Whitney.
\newblock Predicting driver attention in critical situations.
\newblock In \emph{Computer Vision -- ACCV 2018}, pages 658--674, 2019.

\bibitem[Xiong et~al.(2020)Xiong, Yang, He, Zheng, Zheng, Xing, Zhang, Lan, Wang, and Liu]{Xiong2020}
Ruibin Xiong, Yunchang Yang, Di He, Kai Zheng, Shuxin Zheng, Chen Xing, Huishuai Zhang, Yanyan Lan, Liwei Wang, and Tie-Yan Liu.
\newblock On layer normalization in the transformer architecture.
\newblock In \emph{Proceedings of the 37th International Conference on Machine Learning}, pages 10524--10533. PMLR, 2020.

\bibitem[Zhang et~al.(2022)Zhang, Liu, and Lu]{Zhang2022Once}
Mingfang Zhang, Yunfei Liu, and Feng Lu.
\newblock {GazeOnce}: Real-time multi-person gaze estimation.
\newblock In \emph{Proceedings of the IEEE/CVF Conference on Computer Vision and Pattern Recognition (CVPR)}, pages 4197--4206, 2022.

\bibitem[Zhang et~al.(2017)Zhang, Zhu, Lei, Shi, Wang, and Li]{Zhang2017SFD}
Shifeng Zhang, Xiangyu Zhu, Zhen Lei, Hailin Shi, Xiaobo Wang, and Stan~Z. Li.
\newblock {S3FD}: Single shot scale-invariant face detector.
\newblock In \emph{Proceedings of the IEEE International Conference on Computer Vision (ICCV)}, pages 192--201, 2017.

\bibitem[Zhang et~al.(2015)Zhang, Sugano, Fritz, and Bulling]{Zhang2015MPII}
Xucong Zhang, Yusuke Sugano, Mario Fritz, and Andreas Bulling.
\newblock Appearance-based gaze estimation in the wild.
\newblock In \emph{Proceedings of the IEEE Conference on Computer Vision and Pattern Recognition (CVPR)}, pages 4511--4520, 2015.

\bibitem[Zhang et~al.(2018)Zhang, Sugano, and Bulling]{Zhang2018Norm}
Xucong Zhang, Yusuke Sugano, and Andreas Bulling.
\newblock Revisiting data normalization for appearance-based gaze estimation.
\newblock In \emph{Proceedings of the 2018 ACM Symposium on Eye Tracking Research \& Applications}, pages 12:1--12:9, 2018.

\bibitem[Zhang et~al.(2020)Zhang, Park, Beeler, Bradley, Tang, and Hilliges]{Zhang2020XGaze}
Xucong Zhang, Seonwook Park, Thabo Beeler, Derek Bradley, Siyu Tang, and Otmar Hilliges.
\newblock {ETH-XGaze}: A large scale dataset for gaze estimation under extreme head pose and gaze variation.
\newblock In \emph{Computer Vision -- ECCV 2020}, pages 365--381, 2020.

\end{thebibliography}
\end{document}